\pdfoutput=1
\documentclass[10pt,letterpaper]{article}
\usepackage{laminar}

\newcommand{\siteaddr}{elihei2.github.io/laminar}                          %
\newcommand{\codeaddr}{github.com/gerstung-lab/laminar}                    %
\newcommand{\docsaddr}{elihei2.github.io/laminar/docs}                     %
\newcommand{\weightsaddr}{huggingface.co/Elihei/laminar-b}                 %
\newcommand{\dataaddr}{huggingface.co/datasets/Elihei/laminar-data}        %
\newcommand{\preprintdate}{December 2026}

\hypersetup{pdftitle={Laminar: Querying Biology at Any Scale with Tissue Embedding Fields},
  pdfsubject={Preprint, \preprintdate},
  pdfauthor={Elyas Heidari, Mohammad Tinati, Darui Jin, Vahid Balazadeh-Meresht, Domenico Calafato, Oliver Stegle, Moritz Gerstung}}

\papertitle{Laminar:\ Querying Biology at Any Scale\\ with Tissue Embedding Fields}
\papermark{\includegraphics[height=0.74in]{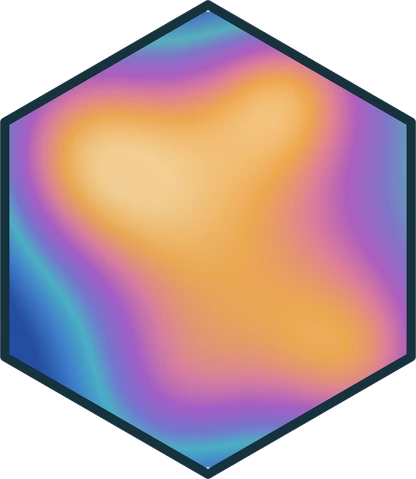}}
\paperauthors{%
Elyas Heidari\textsuperscript{1,2,\ddag}, Mohammad Tinati\textsuperscript{3},
Darui Jin\textsuperscript{1}, Vahid Balazadeh-Meresht\textsuperscript{4,\ddag},\\
Domenico Calafato\textsuperscript{1}, Oliver Stegle\textsuperscript{2,5,*}, Moritz Gerstung\textsuperscript{1,*}}
\paperaffiliations{%
\mbox{\textsuperscript{1}Division of AI in Oncology, German Cancer Research Center (DKFZ), Heidelberg}\quad
\mbox{\textsuperscript{2}Division of Computational Genomics and Systems Genetics, DKFZ, Heidelberg}\quad
\mbox{\textsuperscript{3}University of Southern California}\quad
\mbox{\textsuperscript{4}University of Toronto}\quad
\mbox{\textsuperscript{5}European Molecular Biology Laboratory (EMBL), Heidelberg}\\
\mbox{\textsuperscript{\smash{*}}These authors jointly supervised this work.}\quad
\mbox{\textsuperscript{\ddag}Now at Prior Labs. Work done while at the listed affiliations.}}
\papermeta{%
\metaline{Date}{\preprintdate}\\
\addrline{Code}{\codeaddr}}{%
\addrline{Website}{\siteaddr}\\
\addrline{Weights}{\weightsaddr}}{%
\metaline{Correspondence}{\mailaddr{elyas.heidari@dkfz.de}, \mailaddr{oliver.stegle@embl.de}, \mailaddr{moritz.gerstung@dkfz.de}}}

\begin{document}
\makepapertitle
\tightenmaindisplays

\begin{abstract}
Biology is organized at nested spatial scales, from molecules to cells to multicellular neighborhoods. Imaging-based spatial transcriptomics (iST) captures all these scales in a single experiment, measuring up to billions of transcripts, each with its gene identity and sub-micrometer position. Existing foundation models typically pool transcripts into predefined units such as cells, patches, or bins before learning, tying the representation to the scale of those units and obscuring the molecular organization within them. We introduce \textit{tissue embedding fields}, which encode local and broader tissue context in a unit vector at each measured transcript. A region of any size or shape is represented by summing and normalizing the vectors of its transcripts. \textbf{The tissue is therefore encoded once, and the spatial unit of analysis is chosen at query time.} To compute such fields at billion-transcript scale, we introduce Laminar, a local-to-global encoder whose interaction cost grows linearly with transcript count. Self-supervised training combines multi-scale joint-embedding prediction with a second objective that predicts relative transcript abundances in local and enclosing regions. We pretrain Laminar on 22.2 billion transcripts from 632 public iST sections (96.8 million cells). We evaluate the frozen encoder alongside 14 other methods (foundation models, in-domain methods and baselines) on seven transfer tasks spanning cell, multicellular and tissue-core scales. Tissue embedding fields learned with attention blocks from three other spatial Transformer architectures are each rated above every published method by Elo, and Laminar is rated highest. Models pretrained on cells or cell neighborhoods typically perform best at their own scale, and each ranks 12th or lower on at least one task. Laminar has the best mean rank and is the only method in the top three on all seven.

\end{abstract}

\coverfigure{\includegraphics[width=\linewidth,height=\coverroom,keepaspectratio,trim=10bp 8bp 8bp 10bp,clip]{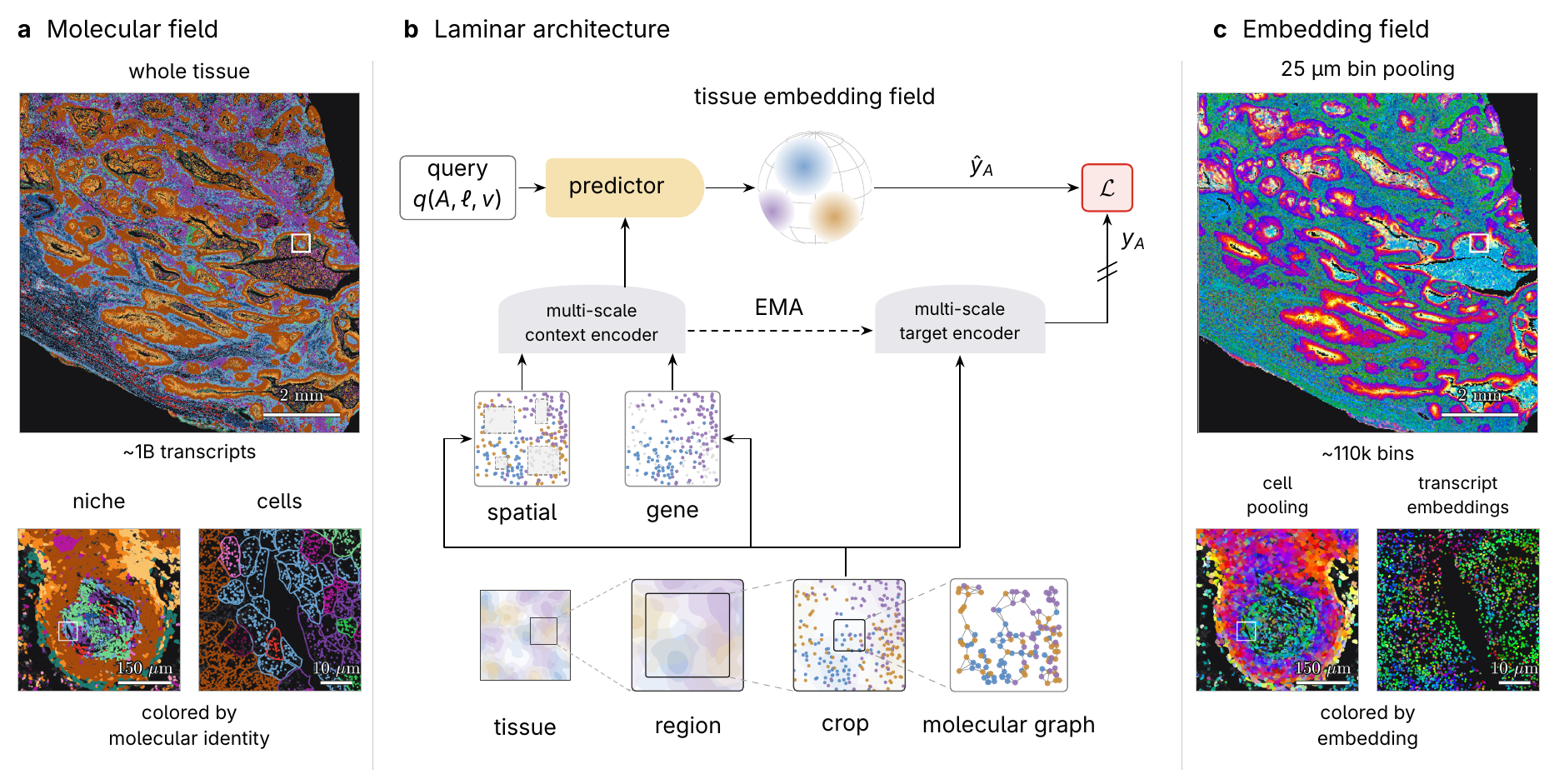}}{\textbf{Tissue embedding fields and Laminar architecture.}
\textbf{(a)} iST represents tissue as a gene-labeled molecular point field spanning transcripts, cells, niches, and whole tissue.
\textbf{(b)} Laminar is trained with a multi-scale JEPA objective. The online encoder receives spatially or gene-corrupted views, while an EMA target encoder computes the complete tissue field. A predictor recovers regional target embeddings across physical scales.
\textbf{(c)} The resulting tissue embedding field assigns a contextual unit embedding to each transcript coordinate. Cells, bins, niches, and other spatial regions are represented by pooling the same field without re-encoding the tissue.\hyphenpenalty=10000\label{fig:concept}}
\clearpage

\section{Introduction}
\label{sec:introduction}

A general-purpose representation of tissue must capture molecular organization across spatial scales~\citep{adler2023tissue,palla2022spatial}. RNA molecules occupy subcellular locations
at submicrometer scale~\citep{xia2019subcellular,mah2024bento}. Cells of ${\sim}10\,\mu$m form multicellular neighborhoods of ${\sim}100\,\mu$m~\citep{schurch2020neighborhoods,bhate2022schematics}. These scales are not independent~\citep{adler2023tissue}. Capturing this organization therefore requires resolving molecular context at its native
resolution, retaining the dependencies between scales, and supporting queries over arbitrary
regions at any of them (Fig.~\ref{fig:concept}a)~\citep{bommasani2021foundation,bunne2024}.

Imaging-based spatial transcriptomics (iST) allows profiling tissues across all of these spatial scales in a single experiment. By measuring billions of individual RNA molecules, hereafter denoted transcripts, through gene identity and their spatial coordinates, iST resolves tissue architecture at sub-$\mu$m resolution~\citep{chen2015merfish,moffitt2022spatialprofiling,zhuang2021spatially}. Existing iST corpora now exceed 100 million cells~\citep{zhang2023wholebrain,plummer2026touchstone,nicheformer2025,terra2026}, with a single spatial dataset containing up to a billion transcript measurements. This motivates training high-capacity foundation models, requiring architectures that can operate on massive molecular datasets~\citep{jiang2026landscape}.

\begin{compactlaminarbox}
\boxhead{Biological terminology.}
A \textbf{transcript} is an RNA molecule with a gene identity and spatial coordinate, measured as a point at sub-$\mu$m resolution. Within a region, we count the detected transcripts of each gene; dividing these counts by the total transcript count gives their relative abundances. A \textbf{cell} is the basic functional unit of tissue and can span around $10\,\mu\mathrm m$ in diameter. A \textbf{niche} is a local group of interacting cells and can extend over tens to hundreds of micrometers. A \textbf{tissue region} contains many cells and niches and extends from hundreds of micrometers to millimeters. A \textbf{tissue section} is the imaged slice from which these measurements are obtained.
\end{compactlaminarbox}

A model operating on iST data must propagate information across spatial scales.
Short-range molecular organization carries subcellular and cellular structure~\citep{xia2019subcellular,mah2024bento}, while multicellular and tissue-scale patterns extend
over distances orders of magnitude larger~\citep{schurch2020neighborhoods}.
Sections can contain $10^{7}$--$10^{9}$ transcripts~\citep{moffitt2022spatialprofiling,ren2025benchmarking}, resulting in
$10^{14}$--$10^{18}$ pairwise direct interactions on a single section, far beyond what is
computationally feasible. A scalable architecture must therefore couple local molecular
interactions with long-range spatial context without attending over all pairs of transcripts.
 
Beyond scalability, there is a representation choice that precedes architecture design:
\textbf{what should be the  intrinsic spatial unit of tissue representation?}
Existing iST-based models typically pool transcripts into predefined cells, spots,
neighborhoods, or larger spatial units before encoding~\citep{nicheformer2025,novae2025,terra2026,stofm2025}.
Such naive pooling discards the molecular geometry within those units and, for cell-based models, also inherits
transcript-to-cell assignments from segmentation~\citep{ishaque2026segmentation}.
Yet tissue has no single intrinsic unit of analysis. Depending on the downstream biological question, the same section may be studied at the level of cells, multicellular niches, tissue regions, or the whole section~\citep{palla2022spatial,adler2023tissue}. 
Fixing the spatial unit before the question is known rules out finer queries and allows regions
that cut across units to be represented only approximately. A tissue foundation model should
therefore learn context across scales while deferring the choice of scale to query time~\citep{bommasani2021foundation,bunne2024}.

\rwpara{Our contributions.}
To address these challenges, we introduce the concept of \emph{tissue embedding fields}. The core idea is to assign a contextual embedding on a shared unit hypersphere to every measured transcript in the tissue section. Any spatial region (a cell, a niche, a tissue compartment, or an entire tissue section) can then be represented by summing the embeddings of the transcripts it contains and normalizing the result. We ensure these sums compose additively across disjoint regions, so \textbf{the spatial unit of analysis is deferred to query time rather than committed during training}. Once a tissue section is encoded, a single cached field supports downstream analyses at all scales without re-encoding the tissue (Fig.~\ref{fig:concept}c).

Computing such fields for iST data, where tissue sections can contain billions of transcripts, requires an encoder whose cost does not grow quadratically with transcript count. We introduce \textsc{Laminar}, a local-to-global encoder that separates short-range molecular interactions from long-range tissue context. A graph neural network exchanges information among nearby transcripts. A quadtree spatial Transformer~\citep{vaswani2017attention} then compresses progressively larger physical regions into fixed-size summaries while exchanging information between neighboring regions at each level of the hierarchy. Each transcript retrieves this multi-scale context through cross-attention to produce its final embedding. For a fixed architecture, the total number of interactions grows linearly with the number of transcripts.

We train Laminar with a joint-embedding predictive architecture (JEPA)~\citep{lecun2022path,assran2023ijepa} matched to the compositional structure of the field. A target encoder, maintained as an exponential moving average of the online weights~\citep{tarvainen2017mean,grill2020byol}, computes the embedding field of the complete tissue. Its regional embeddings, formed by the same sum-and-normalize readout used downstream, serve as prediction targets at multiple physical scales. The online encoder receives a spatially or gene-masked view and must recover these targets from the remaining context (Fig.~\ref{fig:concept}b). We complement JEPA by training local field summaries to predict the relative abundance of each gene's transcripts within their regions and in the enclosing tissue, providing direct supervision from the measured molecular composition.

We pretrain Laminar on 632 iST sections containing 22.2 billion transcripts. We then freeze the encoder and evaluate it against existing models~\citep{jiang2026landscape} on seven transfer tasks spanning cell, multicellular and tissue-core scales. Each task's target region (a cell, a niche or a tissue core) is read from the field by summing its transcript embeddings and normalizing once. Methods are compared by their rank on each task and by an Elo rating estimated from paired fold-level comparisons~\citep{bradley1952,elo1978}. To attribute performance to the design, we remove or replace components of the encoder, the input and the training objective one at a time, each against an identically trained control. We further hold the objectives, training data and number of steps fixed and replace Laminar's neighborhood attention with three alternative spatial Transformers, which tests tissue embedding fields independently of our architecture.

\section{Method}
\label{sec:method}

\begingroup
\setlength{\abovedisplayskip}{5pt}
\setlength{\belowdisplayskip}{5pt}
\setlength{\abovedisplayshortskip}{3pt}
\setlength{\belowdisplayshortskip}{3pt}

An iST tissue section measures individual RNA transcripts, each
recorded as a gene identity and a spatial coordinate. We represent a
section as a set of $N_{\mathcal X}$ such measurements,
\begin{equation}
\mathcal X = \{(p_i, g_i)\}_{i=1}^{N_{\mathcal X}},
\qquad p_i \in \Omega_{\mathcal{X}}\subset\mathbb{R}^2,
\quad g_i \in \{1,\dots,G\},
\label{eq:ist-point-field}
\end{equation}
where $p_i$ is the spatial coordinate of transcript $i$ in micrometers
and $g_i$ is its gene identity within a vocabulary of $G$ genes.
Typical sections span $10^2$--$10^4\,\mu\mathrm{m}$ at submicrometer
transcript resolution, profile $10^2$--$10^4$ genes, and can contain
up to $10^9$ detected transcripts~\citep{moffitt2022spatialprofiling}.

Our goal is to compute a contextual representation at every observed transcript such that
spatial regions can later be represented by pooling the embeddings they contain, without
re-encoding the tissue. Section~\ref{sec:field} formalizes this representation,
Section~\ref{sec:arch} introduces the Laminar encoder, and
Section~\ref{sec:jepa} describes its self-supervised training objective.

\subsection{Tissue embedding fields}
\label{sec:field}

Let $d$ be the embedding dimension, and
$\mathbb S^{d-1}=\{z\in\mathbb R^d:\|z\|_2=1\}$ be the unit sphere.
We aim to construct a permutation-equivariant encoder $E_\theta$ that assigns each transcript an embedding on the unit sphere:
\begin{equation}\label{eq:tissue-encoder}
E_\theta(\mathcal X)
=
\bigl(z_i(\mathcal X;\theta)\bigr)_{i=1}^{N_{\mathcal X}}
\in
(\mathbb S^{d-1})^{N_{\mathcal X}}.
\end{equation}
Each $z_i(\mathcal X;\theta)$ may depend on the surrounding tissue at coordinate $p_i$. We abbreviate
$z_i=z_i(\mathcal X;\theta)$.

\begin{wrapfigure}{r}{2.78in}
\vspace{-9pt}
\centering
\includegraphics[width=2.72in,trim=5bp 9bp 7bp 9bp,clip]{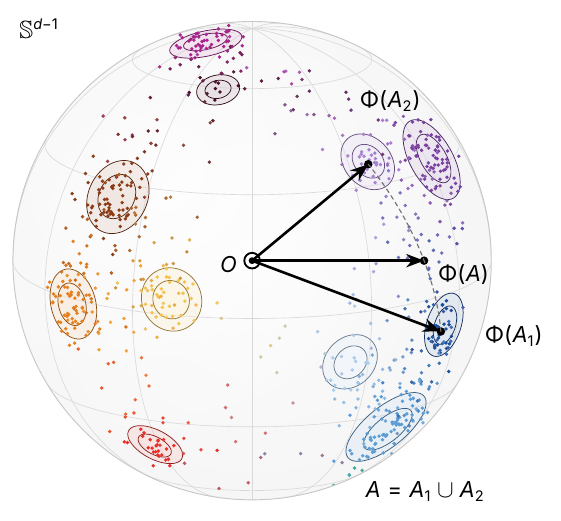}
\caption{\textbf{Compositional hyperspherical readout.}}
\label{fig:field}
\vspace{-6pt}
\end{wrapfigure}
For any measurable region $A\subseteq\Omega_{\mathcal X}$, define its
\emph{regional state}
$S_{\mathcal X}(A)=\sum_{i:p_i\in A}z_i$ as the summed embedding state, and its number of transcripts
$n_{\mathcal X}(A)=|\{p_i: p_i \in A\}|$. For $S_{\mathcal X}(A)\neq0$, the corresponding
\emph{regional embedding} is the (normalized) direction
\begin{equation}
\Phi_{\mathcal X}(A)
=
\frac{S_{\mathcal X}(A)}
     {\|S_{\mathcal X}(A)\|_2}
\in\mathbb S^{d-1}.
\label{eq:regional-direction}
\end{equation}
The same definitions apply to any set of transcripts, such as those assigned to one cell $c$, for which we write $S(c)$ and $\Phi(c)$. For $n_{\mathcal X}(A)>0$, the \emph{directional coherence}
$R_{\mathcal X}(A)=
\|S_{\mathcal X}(A)\|_2/n_{\mathcal X}(A)\in[0,1]$
measures alignment among the transcript embeddings in $A$. We define the \emph{tissue embedding field} as $\mathcal F_\theta[\mathcal X](A)=(\Phi_{\mathcal{X}}(A),R_\mathcal{X}(A),n_\mathcal{X}(A))$. The regional state composes additively. For disjoint regions $A$ and $B$,
$S_{\mathcal X}(A\cup B)=S_{\mathcal X}(A)+S_{\mathcal X}(B)$ and
$n_{\mathcal X}(A\cup B)=n_{\mathcal X}(A)+n_{\mathcal X}(B)$ (Fig.~\ref{fig:field}).
Thus $\mathcal F_\theta[\mathcal X]$ is a single query-independent representation
of the tissue. Cells, niches, or larger regions are obtained by summing the same
transcript field and normalizing only at readout. No further encoder computation
is required. Appendix~\ref{app:m-field} gives the complete readout definition and
edge cases.

\subsection{Laminar encoder}
\label{sec:arch}

We introduce Laminar to realize the encoder defined in Equation~\ref{eq:tissue-encoder}. Laminar exchanges information over distances ranging from neighboring molecules to
hundreds of micrometers without applying dense attention to all transcripts.
We separate this computation into three stages. A radius-capped $k$-NN molecular
graph captures short-range context. A bottom-up quadtree then compresses information
across spatial scales while allowing lateral exchange within each scale. Finally,
a top-down readout returns this multi-scale context to each transcript.

\begin{figure}[t]
\centering
\includegraphics[width=\linewidth]{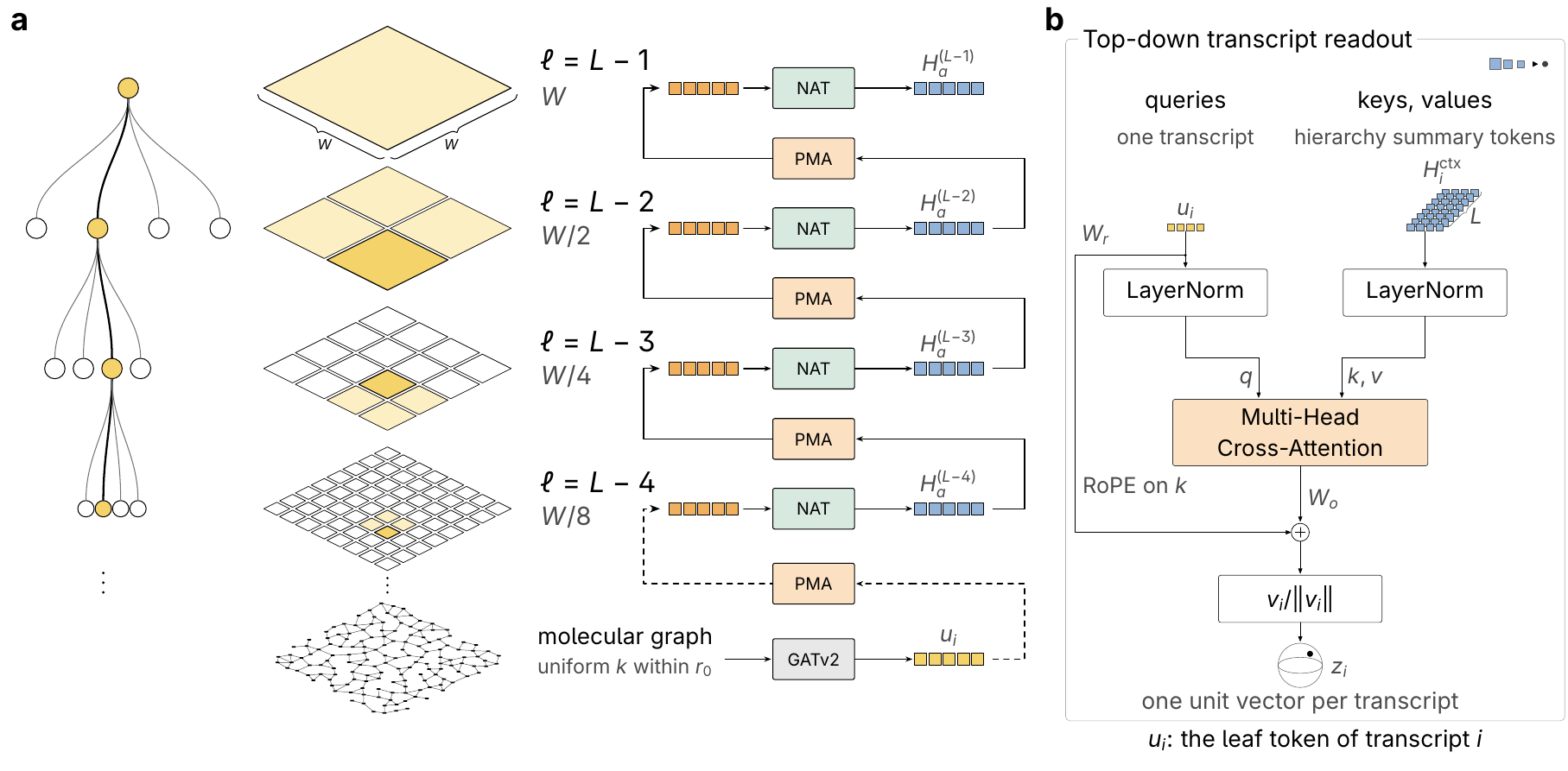}
\caption{\textbf{Laminar encoder.}
\textbf{(a)} A radius-capped $k$-NN molecular graph captures short-range transcript context with GATv2. A bottom-up quadtree then compresses information across progressively larger spatial scales with Pooling by Multihead Attention (PMA), while Neighborhood Attention (NAT) exchanges information laterally between neighboring tiles at each level.
\textbf{(b)} A top-down transcript readout cross-attends from each transcript to the selected hierarchy levels and combines this multi-scale context with its local molecular state to produce the final unit embedding~$z_i$.}
\label{fig:laminar-architecture}
\end{figure}

\rwpara{Short-range molecular context.}
Let $G$ be the size of the model's global gene vocabulary and
$M_{\rm gene}\in\mathbb R^{G\times d_g}$ its learned embedding table, where $d_g$
is the gene-embedding dimension. Transcript $i$ is initialized as
$x_i=M_{\rm gene}[g_i]\in\mathbb R^{d_g}$. We construct a radius-capped $k$-nearest-neighbor graph in physical space. For
transcript $i$, let
\begin{equation}
\mathcal B_i(r_0)
=
\{j\neq i:\|p_j-p_i\|_2\le r_0\},
\qquad
\mathcal N_i^{\rm mol}
=
\operatorname{kNN}_{k_{\rm nn}}
\!\left(i\mid\mathcal B_i(r_0)\right).
\label{eq:local-neighborhood}
\end{equation}
Here $r_0>0$ is the maximum physical edge length and
$\operatorname{kNN}_{k_{\rm nn}}(i\mid\mathcal B_i)$ returns the
$\min(k_{\rm nn},|\mathcal B_i|)$ transcripts in $\mathcal B_i$ closest to
$i$ in Euclidean distance. Each transcript therefore exchanges information with
at most $k_{\rm nn}$ nearby molecules and no graph edge exceeds $r_0$.

Applying $L_{\rm loc}$ residual GATv2 layers~\citep{brody2022} gives a contextual
state $h_i\in\mathbb R^{d_h}$ (Fig.~\ref{fig:laminar-architecture}a). We retain a direct path from the original gene
embedding and form
$u_i=\bigl[W_h^{\rm loc}h_i\,\|\,W_x^{\rm loc}x_i\bigr]
\in\mathbb R^{d_{\rm tile}}$,
where $\|$ denotes concatenation and
$W_h^{\rm loc}$ and $W_x^{\rm loc}$ are learned projections.
Appendix~\ref{app:m-local} gives the exact graph construction and local~attention.

\begin{figure}[t]
\centering
\includegraphics[width=0.60\linewidth,trim=2bp 8bp 2bp 3bp,clip]{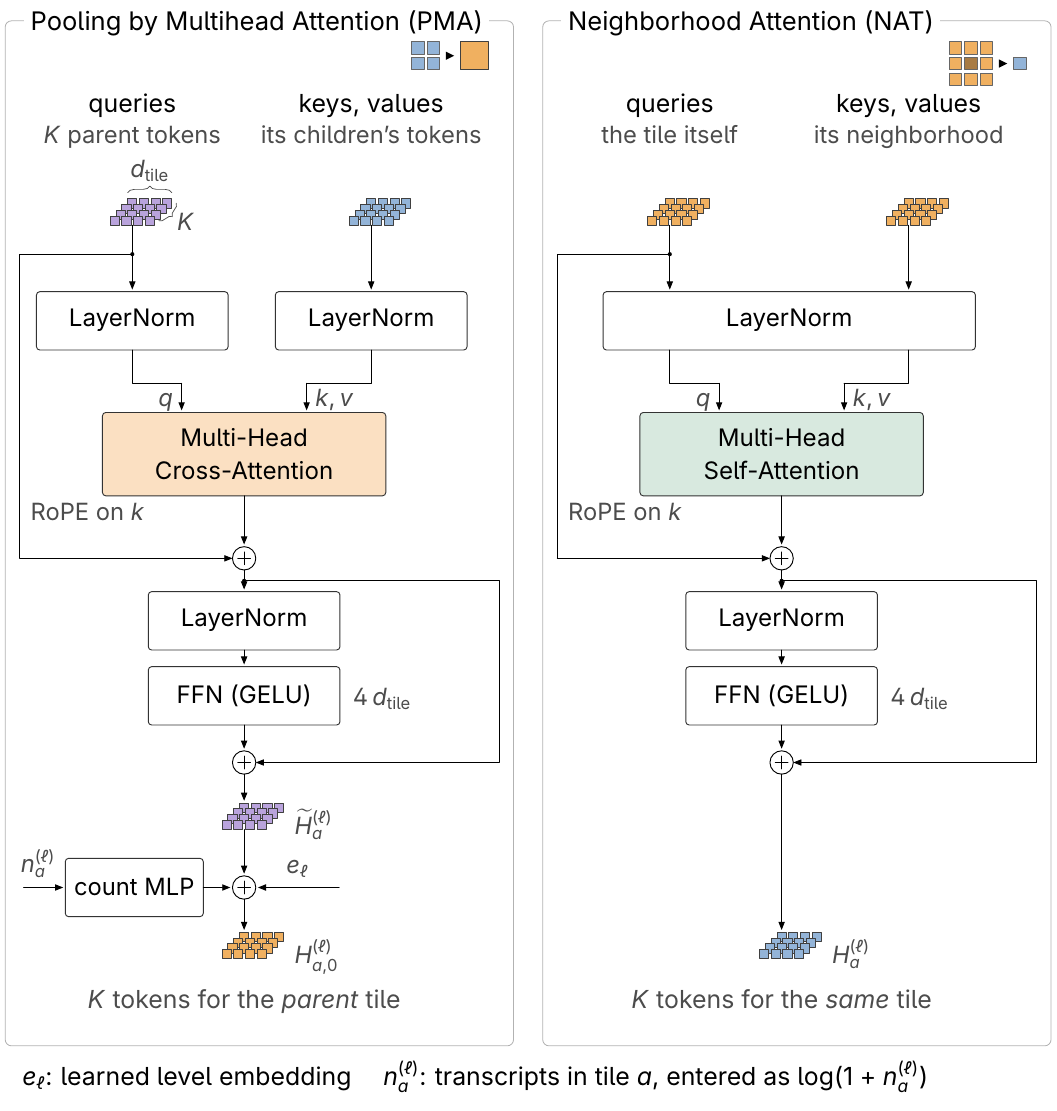}
\caption{\textbf{Attention-block detail.} Pooling by Multihead Attention (PMA) and Neighborhood Attention (NAT). Arrows show how queries, keys, and values are formed.}
\label{fig:blocks}
\end{figure}

\rwpara{Bottom-up multi-scale hierarchy.}
The molecular graph captures short-range context. We process long-range information limited to square crops $C\subseteq\mathbb R^2$ of fixed width
$W_{\rm crop}$ to set the physical context range and control
per-pass computational cost. To propagate information over
larger physical distances, we partition each crop into a quadtree~\citep{finkel1974quad} with tile widths
$s_\ell=2^\ell s_0$ for $\ell\in\{0,\ldots,L-1\}$, where $s_\ell$ is the tile
width at hierarchy level $\ell$, $s_0$ is the finest width, and $L$ is the number
of levels (Fig.~\ref{fig:laminar-architecture}a). Each tile $a$ is represented by
$K$ tokens $H_a^{(\ell)}\in\mathbb R^{K\times d_{\rm tile}}$. Information propagates upward by repeated cross-attention pooling. At the finest level,
$K$ learned queries summarize the transcript features inside a tile. At every
higher level, the same operation summarizes the tokens of its children
\begin{equation}
X_a^{(\ell)}
=
\begin{cases}
(u_i)_{p_i\in a}, & \ell=0,\\[2pt]
\operatorname{cat}_{b\in\operatorname{ch}(a)}
H_b^{(\ell-1)}, & \ell>0,
\end{cases}
\qquad
\widetilde H_a^{(\ell)}
=
\PMA_K\!\left(X_a^{(\ell)}\right).
\label{eq:hierarchical-pooling}
\end{equation}
Here $\operatorname{ch}(a)$ denotes the child tiles,
$\operatorname{cat}$ concatenates their token sequences, and
$\PMA_K$ denotes cross-attention from $K$ learned pooling queries to the input
sequence~\citep{lee2019} (Fig.~\ref{fig:blocks}). This recursively compresses increasingly large physical
regions into a fixed number of tokens.

The quadtree imposes rigid partitions that are favored computationally but lack biological meaning. We therefore follow each pooling stage with Neighborhood Attention~\citep{hassani2023} over the $3\times3$ tile neighborhood at the same
level. This lets information propagate laterally across tile boundaries before the next
compression step and reduces sensitivity to the particular quadtree partition.
The resulting state $H_a^{(\ell)}$ is retained for readout and, unless
$\ell=L-1$, passed upward to the parent. The hierarchy therefore alternates
cross-scale compression with same-scale spatial exchange. Count and level
embeddings, attention blocks, and spatial positional encoding are given in
Appendix~\ref{app:m-block}--\ref{app:m-hierarchy}.

\rwpara{Top-down transcript readout.} Finally, to produce the contextual transcript embedding, we read information back from the spatial hierarchy to each transcript via cross-attention (Fig.~\ref{fig:laminar-architecture}b). Let
$\mathcal J_{\rm out}\subseteq\{0,\ldots,L-1\}$ be the hierarchy levels exposed
to the transcript readout. For transcript $i$, let $H_i^{\rm ctx}$ collect the
hierarchy tokens from the four-tile neighborhood around $p_i$ at every
$\ell\in\mathcal J_{\rm out}$, and let $w_i$ denote the associated spatial
weights. We return the selected context to the transcript by cross-attention
\begin{equation}
c_i
=
\operatorname{Attn}
\!\left(W_q u_i,H_i^{\rm ctx};w_i\right),
\qquad
v_i
=
W_r u_i+W_o c_i,
\qquad
z_i
=
\frac{v_i}{\|v_i\|_2}.
\label{eq:laminar-readout}
\end{equation}
Here $W_q$ projects the transcript query, $W_r$ maps its local state directly to
the field space, and $W_o$ projects the attended hierarchy context.
The direct term preserves short-range molecular information, while $c_i$ returns
context from multiple physical scales. Appendix~\ref{app:m-readout} gives the exact
readout, attention logits, and positional terms. In Appendix~\ref{app:laminar-routing}, we demonstrate that the number of neural
interactions grows linearly with the number of transcripts in a crop.

\subsection{Training tissue embedding fields with JEPA}
\label{sec:jepa}

The hierarchy exposes representations at several physical scales. We train those
representations to describe the same compositional field that is queried after
pretraining. Every hierarchy level predicts complete regional state
at its own scale, while the final transcript field is required to produce the same
regional directions under corruption.  From the mean transcript embedding of a local region, we additionally predict the measured relative abundance of each gene's transcripts within the region and its enclosing tissue. The training objective~is
\begingroup
\newcommand{\lbl}[1]{\text{\vphantom{(}#1}}
\begin{equation}
\mathcal L =
\underbrace{\mathcal L_{\rm pred}}_{\mathclap{\substack{\lbl{multi-scale JEPA}\\ \lbl{prediction}}}}
\;{}+\lambda_{\rm field}
\underbrace{\mathcal L_{\rm field}\vphantom{\mathcal L_{\rm pred}}}_{\mathclap{\substack{\lbl{field}\\ \lbl{composition}}}}
\;{}+\lambda_{\rm iso}
\underbrace{\mathcal L_{\rm iso}\vphantom{\mathcal L_{\rm pred}}}_{\mathclap{\substack{\lbl{anti-collapse}\\ \lbl{}}}}
\;{}+\lambda_{\rm counts}
\underbrace{\mathcal L_{\rm counts}\vphantom{\mathcal L_{\rm pred}}}_{\mathclap{\substack{\lbl{local relative}\\ \lbl{abundances}}}}
\;{}+\lambda_{\rm ctx}
\underbrace{\mathcal L_{\rm ctx}\vphantom{\mathcal L_{\rm pred}}}_{\mathclap{\substack{\lbl{enclosing relative}\\ \lbl{abundances}}}}
\;{}+\mathcal L_{\rm aux}.
\label{eq:jepa-total-loss}
\end{equation}
\endgroup
Here the $\lambda$ coefficients are nonnegative loss weights, and
$\mathcal L_{\rm aux}$ collects two auxiliary regularizers.
Full loss definitions, weights and schedules are given in
Appendix~\ref{app:objective} and Table~\ref{tab:recipe}.

\rwpara{Online and target fields.} 
For each crop, an online encoder $E_\theta$ receives a corrupted view
$\mathcal X^v$, while a target encoder $E_\xi$ receives the complete crop.
We use $v\in\mathcal V=\{\mathrm{spatial},\mathrm{gene}\}$.
Spatial corruption removes transcripts inside sampled rectangles. Gene corruption
removes complete gene identities. Each corrupted view rebuilds its molecular graph, tiles, and tile counts from the transcripts that remain. The target encoder is updated only by exponential moving average
$\xi\leftarrow m_t\xi+(1-m_t)\theta$,
where $\theta$ and $\xi$ denote the online and target parameters and
$m_t\in[0,1)$ is the EMA momentum at optimization step $t$.

For a query region $A$, let
$\mathcal I_A=\{i:p_i\in A\}$ be its transcripts in the complete crop.
If $z_i^\xi\in\mathbb S^{d-1}$ is the target embedding of transcript $i$, the
regional target is $y_A
=
\sg(
S_A^\xi/\|S_A^\xi\|_2
)
\in\mathbb S^{d-1}$ where $S_A^\xi
=
\sum_{i\in\mathcal I_A}z_i^\xi$ and $\sg$ denotes stop-gradient. The target is therefore exactly the regional
readout of the complete target field.

We assign each target a nonnegative stop-gradient weight $\omega_A$ derived
from its directional coherence. For any query set $\mathcal Q$, write $\langle f_A\rangle_{\mathcal Q,\omega}
=(\sum_{A\in\mathcal Q}\omega_A f_A)/
\max\{\sum_{A\in\mathcal Q}\omega_A,\epsilon\}$, where $\epsilon>0$ is a numerical stabilizer. The exact coherence correction,
weight schedule, and query sampling distributions are given in
Appendix~\ref{app:objective}.

\rwpara{Multi-scale prediction.}
For each view $v$ and hierarchy level $\ell$, we sample regional
queries $\mathcal Q^{\rm pred}_{v,\ell}$ at the physical scale
represented by that level.
For each region $A\in\mathcal Q^{\rm pred}_{v,\ell}$, a
predictor $P_\phi$ takes a query token $q(A,\ell,v)$
and the online hierarchy tokens $H_{\theta,v}^{(\ell)}$.
The query encodes the region's center, side lengths, level,
and masking type, and cross-attends to the hierarchy tokens
as keys and values.
We normalize $P_\phi(q(A,\ell,v),H_{\theta,v}^{(\ell)})$,
apply a stochastic angular perturbation, and decode the
perturbed vector with a two-layer perceptron $h_\psi$.
Normalizing the decoder output gives the regional prediction
$\widehat y_{A,v,\ell}\in\mathbb S^{d-1}$. We compare these predictions with the complete-crop targets $y_A$
using
$\mathcal L_{\rm pred}
=
\sum_{\ell=0}^{L-1}\sum_{v\in\mathcal V}
\left\langle
1-\widehat y_{A,v,\ell}^{\top}y_A
\right\rangle_{\mathcal Q^{\rm pred}_{v,\ell},\omega}$.
Thus, each hierarchy level is trained to predict regional
embeddings at its own physical scale.
Predictor queries, the stochastic prediction channel, and the
training-only decoder are specified in Appendix~\ref{app:objective}.

\rwpara{Field composition.}
The predictor supervises hierarchy tokens before the final transcript
readout. We therefore impose the same regional target directly on the
deployed field.
Let $\mathcal I_{A,v}\subseteq\mathcal I_A$ index the transcripts in
region $A$ that survive view $v$, with online embeddings
$z_{i,v}^{\theta}$.
Their regional sum is
$S_v^\theta(A)=\sum_{i\in\mathcal I_{A,v}}z_{i,v}^{\theta}$,
and their regional direction is
$\Phi_v^\theta(A)=S_v^\theta(A)/\|S_v^\theta(A)\|_2$.
For the valid composition-query set $\mathcal Q_v^{\rm comp}$,
we define
$\mathcal L_{\rm field}
=
\sum_{v\in\mathcal V}
\left\langle
1-\Phi_v^\theta(A)^\top y_A
\right\rangle_{\mathcal Q_v^{\rm comp},\omega}$.
This ties the internal multi-scale hierarchy to the representation actually used
downstream. Regional sums of corrupted transcript embeddings must recover the same
direction as the corresponding region in the complete target field.

\rwpara{Anti-collapse.}
Finally, regional embeddings should use the representation space rather than converge
to a common direction. For view $v$, let
$\{\phi_b\}_{b=1}^{B_v}\subset\mathbb S^{d-1}$
be the online regional directions of the $B_v$ valid composition queries in the
global training step. Define their mean
$\bar\phi_v=B_v^{-1}\sum_{b=1}^{B_v}\phi_b$
and second moment
$M_v=B_v^{-1}\sum_{b=1}^{B_v}\phi_b\phi_b^\top$.
We penalize departures from zero mean and an isotropic second moment
\begin{equation}
\mathcal L_{\rm iso}
=
\sum_{v\in\mathcal V}
\left(
\|\bar\phi_v\|_2^2
+
\lambda_{\rm mom}
\left\|
M_v-\frac1dI_d
\right\|_F^2
\right).
\label{eq:jepa-iso-loss}
\end{equation}
Here $\lambda_{\rm mom}\ge0$ weights the second-moment term,
$I_d\in\mathbb R^{d\times d}$ is the identity matrix, and
$\|\cdot\|_F$ is the Frobenius~norm.

Together, $\mathcal L_{\rm pred}$ trains Laminar to capture efficient scale embeddings at each hierarchy level, $\mathcal L_{\rm field}$ guarantees that the tissue embedding field described in Equation~\ref{eq:regional-direction} is realized, and $\mathcal L_{\rm iso}$ prevents
a degenerate collapsed solution. Downstream readout requires only the online encoder $E_\theta$.
Corruption distributions, region sampling, target weighting, predictor architecture,
stochastic prediction, validity rules, distributed moments, and all objective
hyperparameters are given in Appendix~\ref{app:objective}.

\rwpara{Predicting relative transcript abundances.}
We also train the model to reconstruct the measured relative abundance of each gene's transcripts within a region
from pooled transcript embeddings. Each target abundance is the number of transcripts of a gene divided by the total number of transcripts in the region. The reference is a simple tissue
embedding field that represents each transcript $i$ by $e_{g_i}$,
the one-hot vector of its gene identity $g_i$. Its regional sums give
gene counts, and its regional means give the target relative abundances.
The encoder processes a masked crop, while target relative abundances are
computed before masking. Prediction heads use the mean embedding of
the transcripts remaining in each tile. At the two finest hierarchy
levels, we predict each tile's own relative transcript abundances
($\mathcal L_{\rm counts}$). We also use the mean embedding of a
finest-level tile to predict the relative transcript abundances of its enclosing regions
at two coarser scales ($\mathcal L_{\rm ctx}$). Both losses use
normalized cross entropy,
$\mathrm{CE}(p,\widehat p)=-\sum_g p(g)\log\widehat p(g)/\log G$,
where $p$ and $\widehat p$ are the observed and predicted relative transcript abundances, and $G$ is the vocabulary size.
The heads are used only during training. Full loss definitions,
physical scales and sampling details are given in
Appendix~\ref{app:objective}.

\endgroup

\section{Experiments}
\label{sec:experiments}

\setlength{\tabcolsep}{3pt}
\renewcommand{\arraystretch}{0.90}

We evaluate one frozen Laminar encoder across seven transfer tasks, from individual cells to multicellular niches and tissue cores.

\rwpara{Field readout.}
Laminar encodes each section once, producing one contextual vector per measured transcript. Each task unit $U$ (a cell, a niche or a tissue core) is represented by its regional embedding $\Phi(U)$ (Eq.~\ref{eq:regional-direction}), the normalized sum of its transcript vectors. In the benchmark, task units are assembled from annotated cells. Readout details are in Appendix~\ref{app:eval}.

\rwpara{Pretraining.}
The evaluated encoder (95.1M parameters, 1,024-dimensional field) is
pretrained on 632 iST sections from 76 public studies spanning 13
organs, totaling 22.2 billion transcripts and 96.8 million
cells (Appendix~\ref{app:corpus}). Cell counts describe the corpus but
segmentations are not encoder inputs. The encoder receives only each
transcript's gene identity and spatial coordinate. H\&E images and all
pathology, clinical, or molecular labels are withheld. The $90$k-step checkpoint completes one pass over the public pretraining corpus. The objective, checkpoint selection, and complete training configuration are given in Appendix~\ref{app:recipe-revised} and~Table~\ref{tab:recipe}.

\rwpara{Tasks.}
The benchmark spans four held-out cohorts (59, 20 and 4 sections and 11
tissue-microarray slides) and seven tasks at three physical scales. None of these cohorts appear in
the pretraining manifest. At cell scale, \textit{cell type} classifies six
broad identities for 1.1M cells across 59 sections from 13 organs~\citep{hest2024}, and \textit{gene imputation} recovers the expression of
149--158 genes withheld from the encoder input for 146,056 cells in five lung
sections. At multicellular scale, \textit{pathology region} classifies
expert-annotated tissue compartments~\citep{vannan2025} for 231,546 cells
across 20 lung-fibrosis sections, \textit{breast niche} classifies annotated
spatial niches for 11,579 cells from four breast-cancer sections~\citep{janesick2023,cameobreast2026}, and
\textit{region composition} recovers the expression profile (339 genes) of
935 held-out $200\,\mu$m tiles from the surrounding tissue. At tissue-core
scale, meningioma tissue-microarray cores (cylindrical biopsies of ${\sim}1\,$mm punched from larger tumors and arrayed on common slides for parallel profiling) are classified by expert-assigned
\textit{WHO grade} (300 cores, 3 classes) and by \textit{methylation subclass}
(298 cores, 5 classes). Both endpoints are clinically defined tumor classifications
assigned by neuropathologists, and the methylation labels are confirmed by an
independent DNA methylation array. The evaluation therefore covers a wide
range of tissues, cohort sizes, label sources, and physical scales, all under
a single frozen encoder and a uniform protocol. Full cohort descriptions and
fold construction are given in Appendix~\ref{app:evaluation-details}.

\rwpara{Comparison methods.}
The primary comparison is with frozen pretrained models (Nicheformer~\citep{nicheformer2025}, scGPT-spatial~\citep{scgptspatial2025}, TERRA~\citep{terra2026}, UCE~\citep{uce2026}, Novae~\citep{novae2025}, and SToFM~\citep{stofm2025}), each used with its released checkpoint and encoder
frozen. All produce one embedding per cell. It is used directly on the four tasks scored per cell and averaged over the unit's cells on region composition and the tissue cores. Laminar read this way also ranks first (Appendix~\ref{app:readout-controls}). AnyGraph~\citep{xia2024anygraph}, a graph foundation model, is applied zero-shot to the benchmark's cell graphs. We
separately report unsupervised in-domain methods (scVI~\citep{lopez2018},
BANKSY~\citep{banksy2024}, and CellCharter~\citep{cellcharter2024}), which
learn representations from the evaluation cohort without task labels and
therefore do not perform frozen transfer. Normalized raw counts and their
64-component PCA serve as non-learned baselines. Comparator checkpoints, pretraining data and
preprocessing are in Appendices~\ref{app:evaluation-details}~and~\ref{app:data}.

\rwpara{Probe protocol.}
Every method is assessed with the same single-hidden-layer probe,
\[
\mathrm{Linear}(d,256)\rightarrow\mathrm{GELU}\rightarrow
\mathrm{Linear}(256,d_{\rm out}),
\]
trained for 2,000 AdamW~\citep{loshchilov2019adamw} steps from three independent initializations.
Standardization is fitted on the training fold only. Representations wider
than 4,096 dimensions are passed through a fixed random projection~\citep{achlioptas2003database} before
probing, which applies only to BANKSY and the raw-counts baseline.
Cross-validation folds hold out entire tissue sections, or entire slides for
the meningioma microarray
(Appendix~\ref{app:evaluation-details}).

\begin{table}[t]
\caption{\textbf{Frozen transfer across biological scales.} Each entry is the median score over held-out folds, followed by the standard deviation across folds. In each column the three highest-ranked methods are shaded ({\setlength{\fboxsep}{1.5pt}\colorbox[HTML]{8FB9FF}{\textbf{1st}}, \colorbox[HTML]{C7DCFF}{\textbf{2nd}}, \colorbox[HTML]{E6EEFF}{\textbf{3rd}}}), and the superscripts on Laminar's scores give its rank.}\label{tab:results}
\centering
\begingroup\scriptsize\setlength{\tabcolsep}{2.35pt}\renewcommand{\arraystretch}{1.0}\definecolor{rankfirst}{HTML}{8FB9FF}\definecolor{ranksecond}{HTML}{C7DCFF}\definecolor{rankthird}{HTML}{E6EEFF}\definecolor{lam}{HTML}{0072B2}\definecolor{catlav}{HTML}{EEEBF8}\definecolor{catsand}{HTML}{FBF4E6}\definecolor{catgrey}{HTML}{F0F0F2}
\resizebox{\linewidth}{!}{\begin{tabular}{@{}ll@{\hspace{5pt}}ccccccc@{\hspace{7pt}}c@{\hspace{5pt}}c}
\toprule
 &  & HEST-1k, 13 organs & \multicolumn{3}{c}{lung fibrosis} & breast cancer & \multicolumn{2}{c}{meningioma TMA} &  &  \\
\addlinespace[-1pt]
 &  & {\tiny\color{black!62}59 sections} & \multicolumn{3}{c}{{\tiny\color{black!62}20 sections}} & {\tiny\color{black!62}4 sections} & \multicolumn{2}{c}{{\tiny\color{black!62}11 slides}} &  &  \\
\cmidrule(lr){3-3}\cmidrule(lr){4-6}\cmidrule(lr){7-7}\cmidrule(lr){8-9}
\textbf{method} & \textbf{unit} & \textbf{cell} & \textbf{gene} & \textbf{pathology} & \textbf{region} & \textbf{breast} & \textbf{WHO} & \textbf{methylation} & \textbf{mean} & \textbf{Elo} \\
\addlinespace[-1pt]
 &  & \textbf{type} & \textbf{imputation} & \textbf{region} & \textbf{composition} & \textbf{niche} & \textbf{grade} & \textbf{subclass} & \textbf{rank {\tiny\color{black!62}$\downarrow$}} & {\tiny\color{black!62}$\uparrow$} \\
\midrule
\multicolumn{11}{@{}l}{\textit{pretrained on a tissue embedding field}}\\
\textcolor{lam}{\textbf{Laminar}} & transcript & \cellcolor{ranksecond}\textbf{.701}\textsuperscript{2}{\tiny\color{black!62}$\pm$.09} & \cellcolor{rankthird}\textbf{.684}\textsuperscript{3}{\tiny\color{black!62}$\pm$.08} & \cellcolor{ranksecond}\textbf{.405}\textsuperscript{2}{\tiny\color{black!62}$\pm$.21} & \cellcolor{rankfirst}\textbf{.897}\textsuperscript{1}{\tiny\color{black!62}$\pm$.03} & \cellcolor{rankthird}\textbf{.708}\textsuperscript{3}{\tiny\color{black!62}$\pm$.18} & \cellcolor{rankfirst}\textbf{.454}\textsuperscript{1}{\tiny\color{black!62}$\pm$.23} & \cellcolor{rankfirst}\textbf{.541}\textsuperscript{1}{\tiny\color{black!62}$\pm$.23} & \cellcolor{rankfirst}\textbf{1.86}\textsuperscript{1} & \cellcolor{rankfirst}\textbf{1674}\textsuperscript{1} \\
\multicolumn{11}{@{}l}{\textit{pretrained on cells}}\\
scGPT-spatial & \textcolor{black!62}{cell} & \cellcolor{rankfirst}\textbf{.733}{\tiny\color{black!62}$\pm$.09} & \cellcolor{rankfirst}\textbf{.721}{\tiny\color{black!62}$\pm$.07} & .369{\tiny\color{black!62}$\pm$.20} & .824{\tiny\color{black!62}$\pm$.08} & .696{\tiny\color{black!62}$\pm$.19} & .314{\tiny\color{black!62}$\pm$.22} & .431{\tiny\color{black!62}$\pm$.23} & \cellcolor{ranksecond}\textbf{5.43} & \cellcolor{ranksecond}\textbf{1631} \\
SToFM-CE & \textcolor{black!62}{cell} & .697{\tiny\color{black!62}$\pm$.09} & .669{\tiny\color{black!62}$\pm$.09} & .392{\tiny\color{black!62}$\pm$.19} & .821{\tiny\color{black!62}$\pm$.06} & .566{\tiny\color{black!62}$\pm$.18} & .193{\tiny\color{black!62}$\pm$.16} & .477{\tiny\color{black!62}$\pm$.22} & \cellcolor{rankthird}\textbf{7.14} & 1506 \\
Nicheformer & \textcolor{black!62}{cell} & .688{\tiny\color{black!62}$\pm$.08} & .664{\tiny\color{black!62}$\pm$.08} & .373{\tiny\color{black!62}$\pm$.19} & .811{\tiny\color{black!62}$\pm$.05} & .660{\tiny\color{black!62}$\pm$.21} & .133{\tiny\color{black!62}$\pm$.20} & .507{\tiny\color{black!62}$\pm$.21} & 8.07 & 1514 \\
UCE-4L & \textcolor{black!62}{cell} & .694{\tiny\color{black!62}$\pm$.09} & \cellcolor{ranksecond}\textbf{.686}{\tiny\color{black!62}$\pm$.07} & .350{\tiny\color{black!62}$\pm$.19} & .802{\tiny\color{black!62}$\pm$.05} & .609{\tiny\color{black!62}$\pm$.19} & .308{\tiny\color{black!62}$\pm$.22} & .391{\tiny\color{black!62}$\pm$.20} & 8.43 & 1485 \\
\multicolumn{11}{@{}l}{\textit{pretrained on cell neighborhoods}}\\
TERRA-96 & \textcolor{black!62}{cell + neighbors} & .679{\tiny\color{black!62}$\pm$.11} & .632{\tiny\color{black!62}$\pm$.08} & .343{\tiny\color{black!62}$\pm$.21} & .810{\tiny\color{black!62}$\pm$.06} & \cellcolor{ranksecond}\textbf{.729}{\tiny\color{black!62}$\pm$.29} & .248{\tiny\color{black!62}$\pm$.21} & .438{\tiny\color{black!62}$\pm$.23} & 8.00 & 1505 \\
TERRA-112 & \textcolor{black!62}{cell + neighbors} & .677{\tiny\color{black!62}$\pm$.10} & .606{\tiny\color{black!62}$\pm$.08} & .384{\tiny\color{black!62}$\pm$.21} & \cellcolor{rankthird}\textbf{.834}{\tiny\color{black!62}$\pm$.05} & .703{\tiny\color{black!62}$\pm$.23} & .128{\tiny\color{black!62}$\pm$.27} & .460{\tiny\color{black!62}$\pm$.23} & 8.07 & \cellcolor{rankthird}\textbf{1525} \\
Novae & \textcolor{black!62}{cell graph} & .373{\tiny\color{black!62}$\pm$.08} & .611{\tiny\color{black!62}$\pm$.09} & .305{\tiny\color{black!62}$\pm$.22} & \cellcolor{ranksecond}\textbf{.862}{\tiny\color{black!62}$\pm$.04} & \cellcolor{rankfirst}\textbf{.794}{\tiny\color{black!62}$\pm$.13} & .154{\tiny\color{black!62}$\pm$.24} & .460{\tiny\color{black!62}$\pm$.15} & 8.79 & 1470 \\
SToFM & \textcolor{black!62}{cell + context} & .640{\tiny\color{black!62}$\pm$.10} & .658{\tiny\color{black!62}$\pm$.09} & .316{\tiny\color{black!62}$\pm$.22} & .801{\tiny\color{black!62}$\pm$.04} & .542{\tiny\color{black!62}$\pm$.19} & .194{\tiny\color{black!62}$\pm$.14} & .471{\tiny\color{black!62}$\pm$.22} & 10.43 & 1430 \\
\multicolumn{11}{@{}l}{\textit{graph foundation model, zero-shot}}\\
AnyGraph & \textcolor{black!62}{graph} & .390{\tiny\color{black!62}$\pm$.10} & .591{\tiny\color{black!62}$\pm$.10} & .320{\tiny\color{black!62}$\pm$.21} & .766{\tiny\color{black!62}$\pm$.06} & .669{\tiny\color{black!62}$\pm$.17} & .350{\tiny\color{black!62}$\pm$.16} & \cellcolor{ranksecond}\textbf{.540}{\tiny\color{black!62}$\pm$.18} & 8.93 & 1435 \\
\multicolumn{11}{@{}l}{\textit{fitted on the evaluation sections}}\\
scVI & \textcolor{black!62}{all cells} & .674{\tiny\color{black!62}$\pm$.09} & .521{\tiny\color{black!62}$\pm$.11} & \cellcolor{rankfirst}\textbf{.432}{\tiny\color{black!62}$\pm$.20} & .779{\tiny\color{black!62}$\pm$.05} & .694{\tiny\color{black!62}$\pm$.13} & .327{\tiny\color{black!62}$\pm$.19} & .518{\tiny\color{black!62}$\pm$.20} & 7.43 & 1473 \\
BANKSY & \textcolor{black!62}{per section} & .688{\tiny\color{black!62}$\pm$.12} & {\color{soft}--} & .299{\tiny\color{black!62}$\pm$.23} & .733{\tiny\color{black!62}$\pm$.05} & .686{\tiny\color{black!62}$\pm$.12} & .239{\tiny\color{black!62}$\pm$.17} & .529{\tiny\color{black!62}$\pm$.21} & 9.42 & 1461 \\
CellCharter & \textcolor{black!62}{per section} & .152{\tiny\color{black!62}$\pm$.07} & .509{\tiny\color{black!62}$\pm$.11} & .105{\tiny\color{black!62}$\pm$.26} & .820{\tiny\color{black!62}$\pm$.05} & .029{\tiny\color{black!62}$\pm$.05} & .165{\tiny\color{black!62}$\pm$.16} & .300{\tiny\color{black!62}$\pm$.19} & 12.86 & 1228 \\
\multicolumn{11}{@{}l}{\textit{no model}}\\
Raw counts & \textcolor{black!62}{none} & \cellcolor{rankthird}\textbf{.698}{\tiny\color{black!62}$\pm$.10} & .208{\tiny\color{black!62}$\pm$.04} & .371{\tiny\color{black!62}$\pm$.19} & .780{\tiny\color{black!62}$\pm$.07} & .663{\tiny\color{black!62}$\pm$.20} & \cellcolor{ranksecond}\textbf{.450}{\tiny\color{black!62}$\pm$.19} & \cellcolor{ranksecond}\textbf{.540}{\tiny\color{black!62}$\pm$.23} & \cellcolor{rankthird}\textbf{7.14} & 1500 \\
Counts PCA-64 & \textcolor{black!62}{none} & \cellcolor{rankthird}\textbf{.698}{\tiny\color{black!62}$\pm$.10} & .208{\tiny\color{black!62}$\pm$.04} & \cellcolor{rankthird}\textbf{.398}{\tiny\color{black!62}$\pm$.19} & .780{\tiny\color{black!62}$\pm$.07} & .665{\tiny\color{black!62}$\pm$.19} & \cellcolor{rankthird}\textbf{.448}{\tiny\color{black!62}$\pm$.16} & .480{\tiny\color{black!62}$\pm$.20} & 7.21 & 1464 \\
\bottomrule
\end{tabular}}
\endgroup

\end{table}

\begin{figure}[t]
\centering
\includegraphics[width=\linewidth]{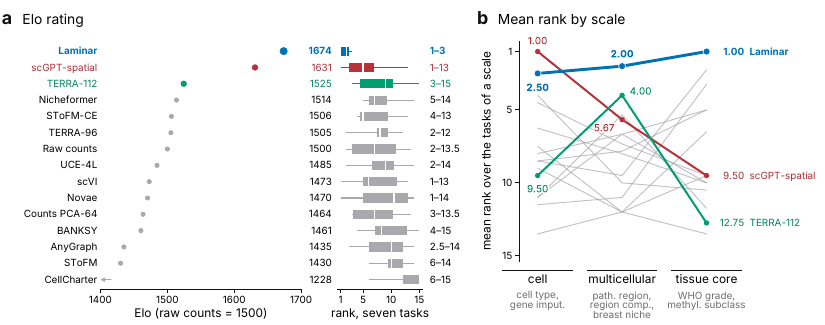}\par
\caption{\textbf{Laminar ranks first by Elo and mean rank and is the only method in the top three on every task.} \textbf{(a)} Estimated Elo ratings from one Bradley--Terry fit over paired fold games on the seven tasks, with raw counts fixed at 1500 (Laminar blue, scGPT-spatial red, TERRA-112 green, and an arrow for a rating below 1400). Beside each rating, a box shows the method's rank over the seven tasks, with the range (line and numbers), the interquartile range (box) and the median (tick). \textbf{(b)} Mean rank of each method over the tasks of each scale, with the other 12 methods in gray. scGPT-spatial is pretrained on cells and TERRA-112 on cell~neighborhoods.}\label{fig:benchmark-main}
\end{figure}

\rwpara{Evaluation and reporting.}
Accuracy for classification tasks is quantified as chance-corrected balanced
accuracy~\citep{brodersen2010balanced}, which is 0 for random guessing and 1 for perfect classification.
The two expression-recovery tasks are evaluated by cosine similarity between
predicted and measured profiles (gene imputation per cell, region composition
per tile). Within each fold, scores of the three probe initializations are
first averaged. Table entries are then the median of fold scores, and values
after $\pm$ give the sample standard deviation of fold scores, describing
between-section variability rather than a confidence interval. Full metric
definitions appear in Appendix~\ref{app:evaluation-details}. A method's mean rank is its rank by median score among the 15 methods, averaged over the seven tasks, and its Elo is fitted to paired fold-level comparisons with raw counts set to 1500. Differences between methods are tested on paired folds and called significant at a Benjamini--Hochberg-adjusted $p<.05$~\citep{benjamini1995controlling} (Appendix~\ref{app:metrics}).

\rwpara{Results.}
Laminar achieves the highest estimated Elo and the best mean rank, 1.86 against 5.43 for \mbox{scGPT-spatial}, the highest-ranked published model (Table~\ref{tab:results}, Fig.~\ref{fig:benchmark-main}a). It is the only method in the top three on every task, and every other method ranks 12th or lower on at least one task. Seven of the eight models pretrained on cells or cell neighborhoods have their best mean rank at the scale of their pretraining unit (Fig.~\ref{fig:benchmark-main}b). By mean rank, scGPT-spatial, pretrained on cells, places first at the cell scale and seventh on the tissue cores, and TERRA-112, pretrained on cell neighborhoods, places second at the multicellular scale and 14th on the tissue cores. Laminar places second, first and first, and every other method places seventh or lower at one of the three scales.

\looseness=-1 In a paired permutation test that combines the seven tasks, Laminar is significantly above 12 of 13 comparators (adjusted $p<.01$), and none is significantly above it (Appendix~\ref{app:global-test}). Over the five tasks at the multicellular and tissue-core scales it is also significantly above scGPT-spatial (adjusted $p<.001$, Appendix~\ref{app:global-test}). Laminar keeps the best mean rank without region composition, in all 64 subsets of four or more tasks, under a linear probe and an early-stopped MLP probe, and with donors held out (Appendices~\ref{app:benchmark-stats} and~\ref{app:donor}). Region composition remains a diagnostic of spatial smoothness because copying the surrounding ring achieves .963. The masked-center control and six input transformations give no significant change in score (Appendices~\ref{app:evaluation-details} and~\ref{app:robustness}).

\begin{figure}[t]
\centering
\includegraphics[width=\linewidth]{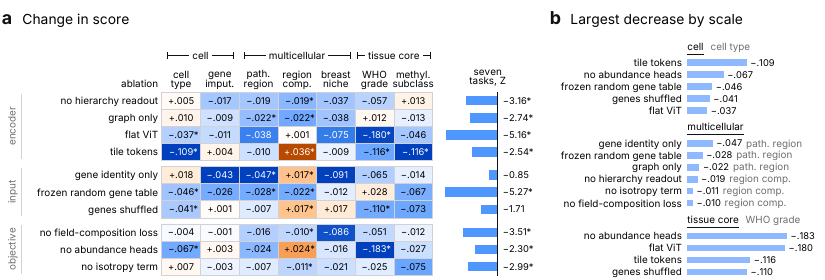}\par
\caption{\textbf{Each component of Laminar contributes to transfer performance.} \textbf{(a)} Change in score on each task for each ablation (rows, with the interventions in Table~\ref{tab:ablation-arms}), against a control trained with the same recipe, seed and number of steps (10k). Blue marks a lower score than the control and orange a higher one, shaded within each task. Bars give the seven tasks combined in one $Z$, and an asterisk marks a significant change (Appendix~\ref{app:ablations}). \textbf{(b)} The largest significant decrease of each ablation on a task of each scale, with the task named where a scale has several.}\label{fig:summary}
\end{figure}

\rwpara{Ablations.}
We ablate the encoder, the input and the training objective in the full 95.1M-parameter model with multi-section pretraining (Fig.~\ref{fig:summary}, Appendix~\ref{app:ablations}). Each ablation removes or replaces one component and is compared with a control trained with the same recipe, seed and number of steps (10k, at which the controls already rank first). All ten ablations lower the combined seven-task score, and each lowers at least one task significantly (Fig.~\ref{fig:summary}b). At the cell scale, cell-type accuracy falls by .109 when tile tokens replace the transcript readout and by .067 without the heads that predict relative transcript abundances. At the multicellular scale, removing the hierarchy (graph only) lowers pathology region and region composition by .022 each, and pathology region is lower without it in each of three seed pairs (Appendix~\ref{app:ablations}). On the tissue cores, WHO grade falls by .183 without the abundance heads, by .180 with a flat ViT~\citep{dosovitskiy2021vit} in place of the hierarchy and by .116 with tile tokens.

\needroom{2.5in}%
\begin{wrapfigure}{r}{0.43\linewidth}
\vspace{-1.0\baselineskip}
\centering
\includegraphics[width=\linewidth]{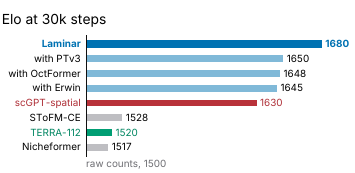}\par
\caption{\textbf{All four architectures have a higher Elo than every published method.} Elo at 30k steps, beside the four highest-rated published methods.}\label{fig:backbone-elo}
\vspace{-1.0\baselineskip}
\end{wrapfigure}

\rwpara{Tissue embedding fields with other architectures.}
To test the representation independently of our architecture, we held the molecular graph, the rest of the hierarchy, the transcript readout, the objectives, the training data and the 30k-step budget fixed and replaced Laminar's neighborhood-attention block with \textbf{OctFormer}~\citep{wang2023octformer}, \textbf{PTv3}~\citep{wu2024ptv3} or \textbf{Erwin}~\citep{zhdanov2025}, each in its authors' implementation and within 3\% of Laminar's parameter count. Every replacement produces a field that is rated above every published method by Elo. \textbf{Laminar's local-to-global encoder achieves the highest estimated Elo among the matched-step variants} (Fig.~\ref{fig:backbone-elo}, Appendix~\ref{app:backbones}).

\section{Discussion and conclusion}

The core advance of the proposed tissue embedding fields is to move the choice of representational  support from pretraining to query time.
The representation of any region, from a single cell to a whole section, is simply the normalized sum of its cached transcript embeddings. The encoder is neither re-run nor retrained. Read this way, one frozen field ranks in the top three on every task, from single cells to tissue cores, whereas models pretrained on cells or cell neighborhoods typically perform best at the scale of their own unit.
Laminar makes computing such fields tractable at iST scale with billions of transcripts. A local transcript graph and a
quadtree hierarchy that compresses progressively larger regions into a fixed number of summary
tokens keep the cost linear in the number of transcripts, and a cross-attention readout then
returns this multi-scale context to every transcript. The advantage also carries over when Laminar's neighborhood attention is replaced by other spatial Transformers.
Self-supervised training with JEPA is matched to the same interface. One complete target field
provides regional targets at many locations and physical scales, while masked views require those
query-defined representations to be predicted from context. Predicting relative transcript abundances complements regional prediction by keeping local molecular content in the field, at the transcript resolution from which larger tissue states are assembled. The field is therefore the reusable
model output, while the downstream representations are instantiated by the query. This carries the embedding-field concept of AlphaEarth Foundations~\citep{brown2025} from Earth
observation to tissue biology, where the field is defined at measured molecules and equipped with
an explicit compositional readout.

\paragraph{Limitations and future directions.}
Laminar is a first step toward tissue embedding fields, and several limitations remain. We
introduce the representation and a scalable self-supervised framework for learning it, but how
encoders of such fields are best trained and adapted is still an open question. The current model operates on two-dimensional transcript point fields,
its context is bounded by the encoded crop, and long-range information is compressed through the
hierarchy. Longer pretraining over more diverse tissues, biological states, cohorts, and measurement
technologies is an immediate direction, following evidence that broad self-supervised pretraining
improves transfer across biological settings~\citep{uce2026,wenckstern2026}. More fundamentally,
the input side should become as flexible as the query side through a
cross-modal tissue representation. Different spatial measurements, such as transcripts, proteins, and morphology, could be encoded
into a common field that retains the same query-defined regional readout. A natural next step is
to model how tissue responds to perturbation. Because the field represents each cell in its
spatial context, it could serve as a substrate for predicting how genetic, chemical, or
environmental perturbations affect cells and propagate across niches, a central goal of AI
virtual cells~\citep{bunne2024,chen2025}. Finally, we
evaluate frozen transfer only. Task-specific post-training can unlock substantial
additional information from pretrained biological representations~\citep{theodoris2023}.

\label{mainend}
\clearpage
\begin{closingmatter}

\statement{Code availability}

Laminar is distributed as the Python package \texttt{laminar-bio}. The package encodes a section
into its tissue embedding field and reads any region from the field without running the model
again. The source code, the documentation with six tutorials, and the weights of the pretrained
encoder (95.1M parameters) with its gene vocabulary are available at the addresses below. The
pretraining code is not part of this release. The copyright holder is the German Cancer Research
Center (DKFZ). Laminar is intended for research use and not for medical purposes.

{\setlength{\parskip}{1pt}\noindent
\addrline{Code}{\codeaddr} (Apache License 2.0)\par\noindent
\addrline{Docs}{\docsaddr}\par\noindent
\addrline{Weights}{\weightsaddr} (CC BY-NC 4.0)\par}

\statement{Data availability}

Laminar is pretrained on public data only. Table~\ref{tab:corpus-studies} lists every study of the
pretraining corpus with its accession, and the same list accompanies the model weights. The 59
evaluation sections of the cell-scale and multicellular-scale tasks are public sections of HEST-1k~\citep{hest2024}. The meningioma tissue microarrays of the tissue-core tasks are an in-house cohort
and are not released (see the Ethics statement). Example windows of public sections, used in the
tutorials, are available at the address below.

{\setlength{\parskip}{1pt}\noindent
\addrline{Data}{\dataaddr}\par}

\statement{Reproducibility statement}

Appendix~\ref{app:methods} provides the complete encoder, field readout, training objective,
crop sampling procedure, and whole-section inference pipeline.
Appendix~\ref{app:corpus} details the public pretraining corpus, including the source,
accession, and licence of each study, along with cohorts excluded from pretraining
for downstream evaluation.
Appendices~\ref{app:model} and~\ref{app:pretraining} specify model configuration,
training schedule, hardware, and checkpoint used in experiments.
Appendix~\ref{app:evaluation-details} fully describes the evaluation pipeline, including
comparator checkpoints, section encoding, task definitions, fold construction, probes,
metrics, and software versions.
Appendix~\ref{app:ablations} gives the ablation protocol.

Our release will link reported results with the corresponding checkpoint hash,
resolved configuration, data manifest, and scorer version. When permitted by source
data licences, we will also release out-of-fold predictions.

\statement{Ethics statement}

This study uses publicly available spatial transcriptomics datasets together with an
anonymized in-house cohort for downstream evaluation. Public datasets were used under the
access conditions and licences specified by their source repositories. The in-house data
were anonymized before analysis and were used only for benchmarking within this study.
We do not release patient-level labels or molecular measurements from that cohort.

Clinical and pathological annotations are used only as downstream evaluation targets.
The experiments do not establish clinical validity or suitability for diagnostic use.
Differences in acquisition protocols, cohort composition, and available metadata may
also limit generalization beyond the evaluated datasets.

\statement{AI use statement}

We used generative AI tools as research assistants at several stages of this work.
Claude was used mainly for literature retrieval, implementation support, organizing
public datasets, and assisting with execution and debugging of the benchmark pipeline.
ChatGPT, Claude, and Gemini were used to help express research ideas in precise mathematical
form, examine alternative formulations, and check mathematical statements and derivations.
ChatGPT was also used extensively to draft, restructure, and edit the manuscript.

The research questions, Laminar architecture and training design, benchmark construction,
and scientific interpretation of the results were determined by the authors. AI-assisted code and mathematical formulations were reviewed and tested by the
authors, and AI-assisted text was revised before inclusion in the manuscript. All numerical
results reported in the paper were obtained from executed experiments rather than
generated by an AI system.

\statement{Acknowledgements}

We thank Daniel Dimitrov for feedback on the model and the manuscript, and Luca Marconato for
feedback in the early stages of this work, when the concepts behind the Laminar encoder were
developed. We thank the members of the Gerstung lab and the Stegle lab at DKFZ for discussions.
We thank Kevin Domanegg and Gleb Rukhovich for their support with the computing infrastructure,
and Ivo Buchhalter, Ralf Omar Floca, Frank Thommen, Dimitri, and the Omics IT and Data
Management Core Facility (ODCF) at DKFZ for providing the computing cluster and for their
help whenever we needed it. Development, training, and evaluation used about 25,000 GPU hours
on the DKFZ cluster.

\end{closingmatter}
\bibliographystyle{laminar}
\bibliography{refs}
\clearpage
\restoremaindisplays

\clearpage

\clearpage
\appendix
\makeatletter\setlength{\@fptop}{0pt}\setlength{\@fpsep}{10pt plus 2pt}\setlength{\@fpbot}{0pt plus 1fil}\makeatother
\hypersetup{bookmarksopen=true,bookmarksnumbered=true}

\providecommand{\um}{\,\ensuremath{\mu\mathrm{m}}}

\providecommand{\sg}{\operatorname{sg}}
\providecommand{\PMA}{\operatorname{PMA}}
\providecommand{\Unif}{\operatorname{Unif}}
\providecommand{\rwpara}[1]{\par\noindent\textbf{#1}\hspace{0.2em}}
\providecommand{\na}{\textcolor{soft}{--}}
\newcolumntype{J}{>{\raggedright\arraybackslash}X}
\newcommand{\supptablefont}{\footnotesize\setlength{\tabcolsep}{4pt}\renewcommand{\arraystretch}{1.08}}

\providecolor{holdEval}{HTML}{E6F2ED}
\providecolor{holdSelect}{HTML}{E8EEF8}
\providecolor{holdVisual}{HTML}{F7EEDB}
\providecolor{holdMonitor}{HTML}{EEEEEE}
\newcommand{\evaltag}{{\setlength{\fboxsep}{1.8pt}\colorbox{holdEval}{\scriptsize\strut\hspace{1.2pt}transfer evaluation\hspace{1.2pt}}}}
\newcommand{\selecttag}{{\setlength{\fboxsep}{1.8pt}\colorbox{holdSelect}{\scriptsize\strut\hspace{1.2pt}checkpoint selection\hspace{1.2pt}}}}
\newcommand{\visualtag}{{\setlength{\fboxsep}{1.8pt}\colorbox{holdVisual}{\scriptsize\strut\hspace{1.2pt}visualization\hspace{1.2pt}}}}
\newcommand{\monitortag}{{\setlength{\fboxsep}{1.8pt}\colorbox{holdMonitor}{\scriptsize\strut\hspace{1.2pt}monitoring\hspace{1.2pt}}}}

\pdfbookmark[0]{Appendix}{appendix-root}
\label{app:toc}
{\sffamily\bfseries\fontsize{19.5}{23}\selectfont Appendix\par}
\vspace{9pt}
\newcommand{\lamtocline}[3]{\noindent\hyperref[#1]{\makebox[1.8em][l]{\sffamily\bfseries\fontsize{10}{12}\selectfont\color{black}#2}\color{black}#3}%
  \nobreak\hspace{0.6em}{\color{lamhair}\leaders\hbox to 0.5em{\hss.\hss}\hfill}\nobreak\hspace{0.6em}\pageref*{#1}\par}
\begingroup
\setlength{\parskip}{1.6pt}
\lamtocline{app:related-work}{A}{Related work}
\lamtocline{app:tissue-field-visualizations}{B}{Tissue embedding fields across spatial scales}
\lamtocline{app:methods}{C}{Extended methods}
\lamtocline{app:corpus}{D}{Public pretraining corpus}
\lamtocline{app:model}{E}{Baseline model configuration}
\lamtocline{app:pretraining}{F}{Pretraining}
\lamtocline{app:evaluation-details}{G}{Transfer evaluation}
\lamtocline{app:ablations}{H}{Ablations}
\lamtocline{app:readout-controls}{I}{Readout controls}
\lamtocline{app:benchmark-stats}{J}{Benchmark statistics}
\lamtocline{app:robustness}{K}{Robustness to rotations, reflection and grid shifts}
\lamtocline{app:donor}{L}{Donor-held-out evaluation}
\lamtocline{app:backbones}{M}{Tissue embedding fields with other architectures}
\lamtocline{app:data}{N}{Pretraining data and the benchmark standing}
\lamtocline{app:shuffle}{O}{Shuffling gene positions at test time}
\lamtocline{app:global-test}{P}{Combined test over the seven tasks}
\endgroup
\vspace{4pt}

\section{Related work}
\label{app:related-work}

\rwpara{Large-scale tissue representation learning.}
Large-scale self-supervised histopathology has shown that tissue can yield transferable representations from local morphology to whole-slide context~\citep{chen2024uni,xu2024gigapath}. iST provides a finer molecular view, but raises a different question of what should remain individually represented after encoding. Existing spatial foundation models fix this unit in advance. Nicheformer represents segmented cells~\citep{nicheformer2025}, Novae uses cell- or spot-level graphs~\citep{novae2025}, TERRA encodes cells within predefined neighborhoods~\citep{terra2026}, and SToFM uses multi-scale sub-slices~\citep{stofm2025}. These choices aggregate transcripts and remove within-unit molecular geometry, while cell-based models also inherit segmentation uncertainty~\citep{ishaque2026segmentation}. Laminar instead holds transcripts as the canonical support of a transferable representation, leaving cells, niches, and larger regions to be defined when the field is queried.

\rwpara{Multi-scale spatial encoders.}
Hierarchical representations are effective across vision, histopathology, and point-cloud learning, particularly when structural information spans multiple spatial scales. Swin constructs multiscale visual features using shifted-window attention~\citep{liu2021swin}. HIPT~\citep{chen2022scaling} and GigaPath~\citep{xu2024gigapath} link local morphology to broader tissue context. Point Transformer V3~\citep{wu2024ptv3} and Erwin~\citep{zhdanov2025} extend scalable hierarchical modeling to irregular point sets. GraphGPS integrates local graph propagation with global attention~\citep{rampasek2022graphgps}. Laminar explicitly defines these scales in physical space by employing a local transcript graph and a quadtree over progressively larger tissue regions, subsequently returning the aggregated context to each transcript.
 
\rwpara{Self-supervised representation learning.}
The scale of transcript-resolved iST is growing much faster than expert annotation of cellular states,
niches, and tissue phenotypes, making self-supervised pretraining a natural way to exploit these data.
Contrastive objectives require defining which views should be matched and which examples should
be separated, a difficult choice when biological states vary continuously and related samples may
form false negatives~\citep{chen2020simclr,huynh2022false}. Masked reconstruction avoids explicit
negatives but places the learning target on the withheld observations themselves~\citep{he2022mae}.
Joint-embedding predictive learning instead predicts latent targets from visible context~\citep{lecun2022path,assran2023ijepa}. Laminar applies this principle to regional representations,
predicting complete-field targets across physical scales from spatially and gene-masked tissue using
the same readout exposed downstream.

\rwpara{Embedding fields.}
AlphaEarth Foundations introduced \emph{embedding fields} as reusable spatial representations that can be precomputed once and queried across many downstream mapping tasks~\citep{brown2025}. Laminar brings this idea to iST, where the field is supported directly on measured transcript coordinates rather than a fixed raster. Regions are represented by summing their transcript embeddings and normalizing once at readout. These states compose exactly before normalization, so the same encoded tissue can support different boundaries and spatial scales without re-encoding.

\section{Tissue embedding fields across spatial scales}
\label{app:tissue-field-visualizations}

We next examine the tissue embedding field directly. These analyses show how one cached
field can be read at different spatial supports, whether its geometry is stable across training seeds, and how
it relates to expert annotations where available. They are qualitative analyses and are not included in the
benchmark.

Laminar encodes every available transcript in a section or core once. At a chosen support, we form each
regional embedding by summing the cached transcript vectors in that region and normalizing once. PCA is fit to
the regional embeddings at that support. The three leading components with the highest Moran's~$I$ are mapped
to RGB. Within a support, the same basis and contrast are reused across nested windows. For figures containing
multiple tissues, the basis is fit jointly on the stated collection and reused across tissues. PCA is refit when
the support changes unless the caption states that two embedding spaces were aligned. Subsampling is used only
for dense scatter plots and embedding-space summaries. The field itself is always computed from all available
transcripts. Cell boundaries, where shown, are used only after encoding to define a readout or provide spatial
reference. RGB values indicate directions in embedding space, not biological~classes.

\subsection{Querying one encoded field at different spatial supports}
\label{app:tissue-field-cervical-support}

\begin{figure}[!htbp]
\centering
\includegraphics[width=\linewidth]{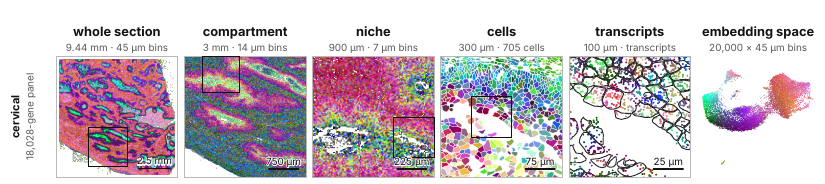}
\caption{\textbf{One field queried across spatial supports.} The same encoded cervical carcinoma section is read from $45\,\mu$m regions to individual transcripts.}
\label{fig:app-field-cervical-support}
\end{figure}

We first use a whole-transcriptome FFPE human cervical carcinoma section to show how one encoded field can be
read at different spatial supports. Laminar encodes all measured transcripts once. The nested windows in
Figure~\ref{fig:app-field-cervical-support} change only the displayed region and the query support.

\subsection{Stability of field geometry across training seeds}
\label{app:tissue-field-cervical-reproducibility}

\begin{figure}[!htbp]
\centering
\includegraphics[width=.88\linewidth]{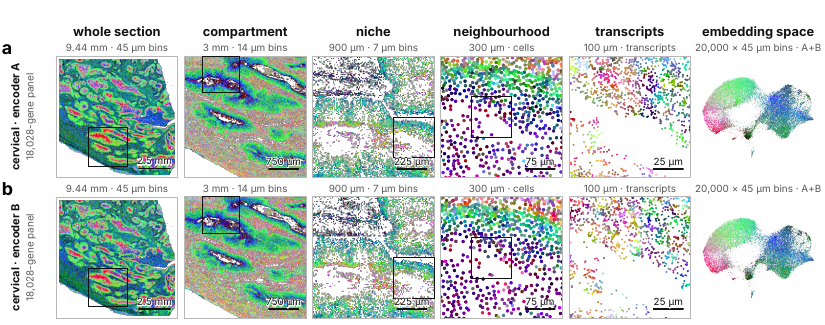}
\caption{\textbf{Field geometry across training seeds.} The same section is encoded by two independently trained Laminar models and aligned at each support with canonical correlation analysis.}
\label{fig:app-field-cervical-reproducibility}
\end{figure}

We next encode the same complete cervical carcinoma section with two Laminar models trained with the same
architecture and training setup and different random seeds. Their embedding coordinates need not be
axis-aligned. We therefore align matched regional units separately at each support with canonical
correlation analysis before comparing the spatial patterns (Figure~\ref{fig:app-field-cervical-reproducibility}).

\subsection{Comparison with expert cell-type annotations}
\label{app:tissue-field-cervical-annotations}

\begin{figure}[!htbp]
\centering
\includegraphics[width=\linewidth]{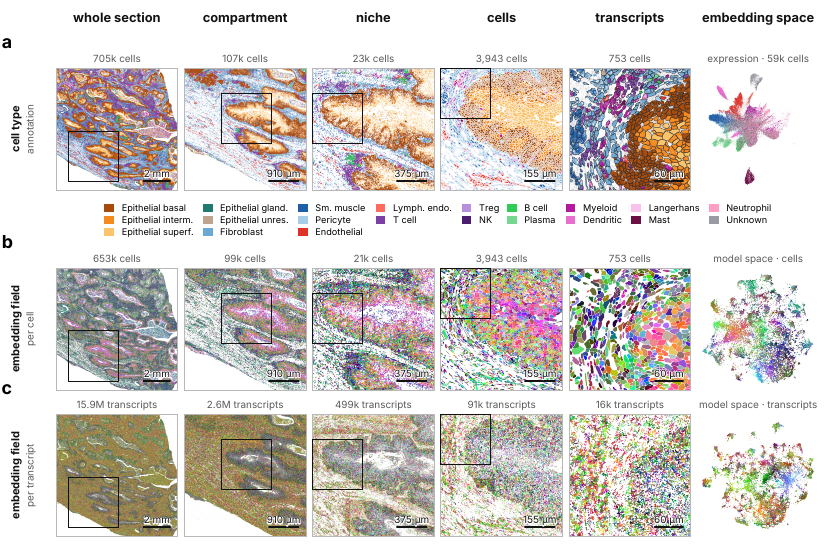}
\captionsetup{justification=raggedright}%
\caption{\textbf{Field readout and expert cell-type annotations.} Annotations are shown only as an external reference \mbox{after encoding}.}
\label{fig:app-field-cervical-annotations}
\end{figure}

The same cervical carcinoma section also has expert cell-type annotations generated for this study. We use
these annotations only as an external reference for the learned field. Laminar first encodes the complete
transcript measurements. Cell-level embeddings are then recomputed from the cached transcript vectors assigned
to each cell, while the transcript view uses the stored transcript embeddings directly (Figure~\ref{fig:app-field-cervical-annotations}).

\subsection{Shared field structure across whole tissue sections}
\label{app:tissue-field-meningioma-sections}

\begin{figure}[p]
\centering
\includegraphics[width=\linewidth]{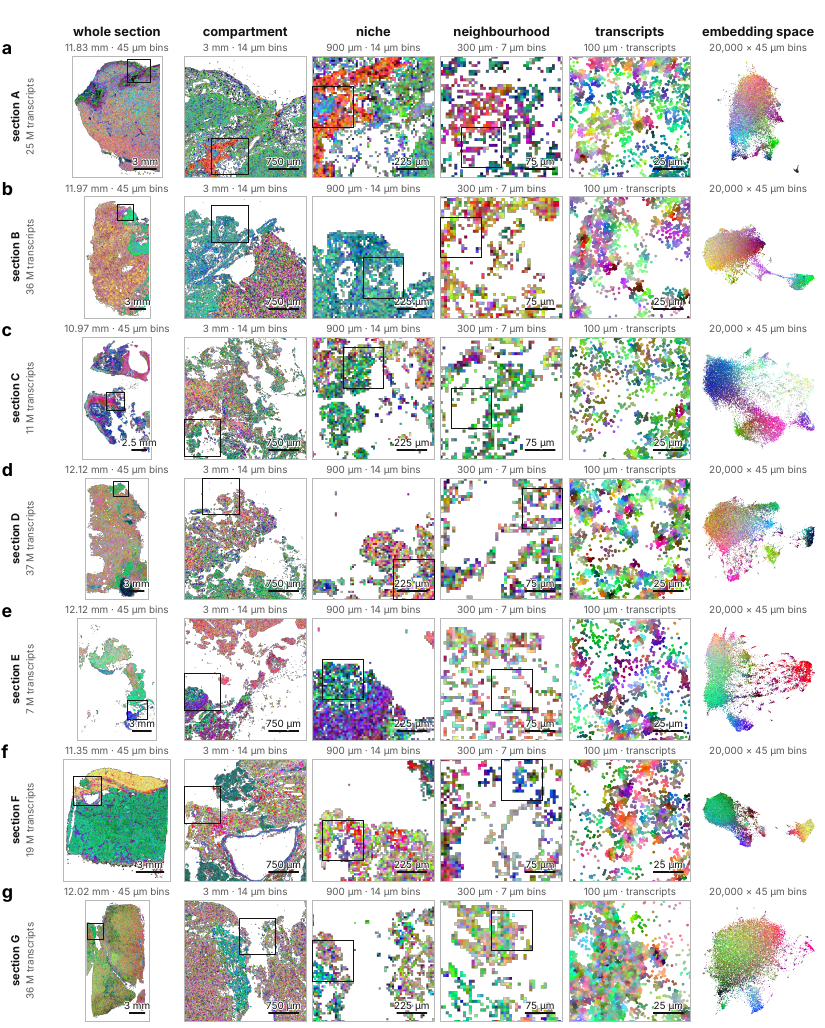}
\caption{\textbf{Shared field structure across tissue sections.} Seven anonymized meningioma sections are encoded with the same Laminar checkpoint and a support-specific visualization basis shared across sections.}
\label{fig:app-field-meningioma-sections}
\end{figure}

We then examine seven anonymized human meningioma sections from an in-house iST cohort. Each row in
Figure~\ref{fig:app-field-meningioma-sections} is a different tissue section. The same Laminar checkpoint is
used throughout, and every available transcript in each section is encoded before any regional readout is
formed. 

\needroom{1.3in}%
\subsection{Shared field across tissue-microarray cores}
\label{app:tissue-field-meningioma-cores}

\begin{figure}[H]
\centering
\includegraphics[width=.86\linewidth]{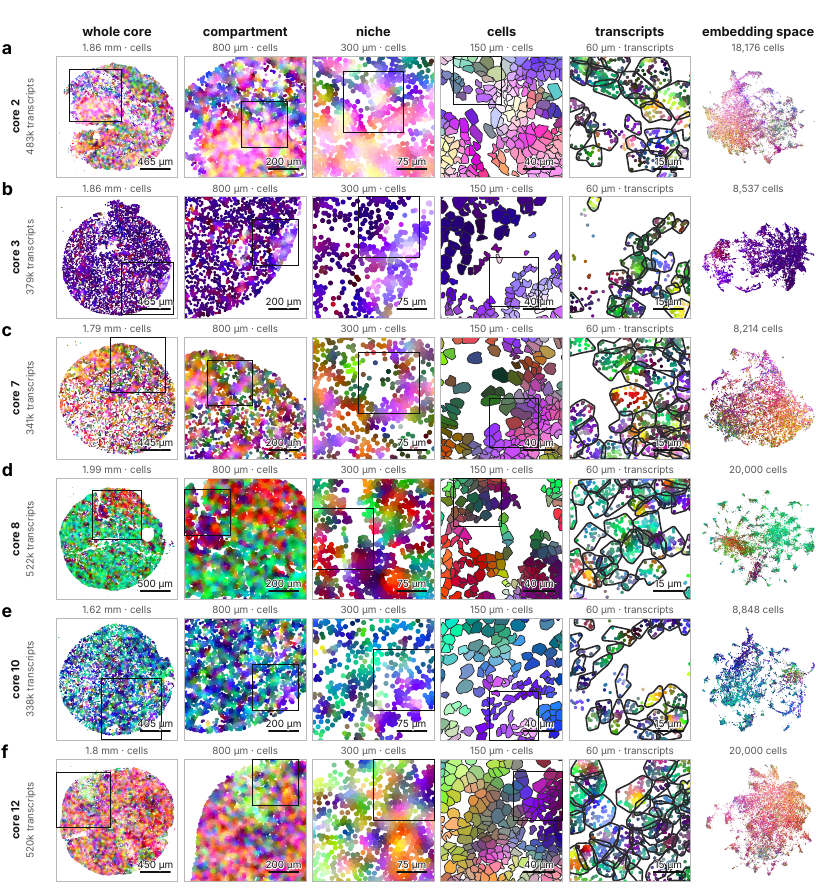}
\caption{\textbf{Shared field structure across tissue-microarray cores.} Six anonymized meningioma cores are encoded with the same checkpoint and shown from core to transcript scale.}
\label{fig:app-field-meningioma-cores}
\end{figure}

Finally, we examine an in-house meningioma tissue microarray. A tissue microarray contains small cores sampled
from larger tumors and arranged on common slides so that multiple specimens can be profiled in parallel. All
available transcripts in each core are encoded with the same Laminar checkpoint. Twelve cores are used to fit
the shared visualization basis and six are shown in Figure~\ref{fig:app-field-meningioma-cores}. The reduction
to six rows and the subsampling in the embedding-space summary are only for visualization.

For the first four spatial views, each cell is drawn at its measured location and colored from a local field
readout around that cell. We sum the cached transcript embeddings within a $30\,\mu$m FWHM neighborhood and
normalize once. The first four columns share one PCA basis fitted on within-core-centered embeddings from all
twelve cores. The transcript view uses a separate basis because the readout support changes.

\section{Extended methods}
\label{app:methods}

We specify the encoder and pretraining procedure used in the experiments in more detail. 
Table~\ref{tab:core-notation} collects the main notation and dimensions. Baseline numerical settings are given
in Tables~\ref{tab:model-arch} and~\ref{tab:model-train}, with stage-dependent sampling values in
Appendix~\ref{app:pretraining}.

\subsection{Input and spatial notation}
\label{app:m-input}

A tissue section contains $N\in\mathbb N$ detected transcripts,
\begin{equation}
\mathcal X=\{(p_i,g_i)\}_{i=1}^{N},\qquad
p_i=(x_i^{\rm pos},y_i^{\rm pos})\in\mathbb R^2,\qquad
g_i\in\{1,\dots,G\}.
\label{eq:m-points}
\end{equation}
Here $p_i$ is the physical position of transcript $i$ in micrometres, $g_i$ is its categorical gene index,
and $G$ is the vocabulary size. The encoder receives no cell identifier, segmentation, image, or expression
count associated with a transcript.

The encoder operates on a square crop $C\subset\mathbb R^2$ of physical width $W$ (in $\mu\mathrm{m}$). Let
$\mathcal I_C=\{i:p_i\in C\}$ and $N_C=|\mathcal I_C|$. A regular quadtree contains
$L\in\mathbb N$ levels with tile widths
\begin{equation}
s_\ell=2^\ell s_0,\qquad \ell\in\{0,\dots,L-1\},\qquad W=2^{L-1}s_0,
\label{eq:m-scales}
\end{equation}
where $s_0$ is the leaf-tile width. Only occupied tiles are materialized. We denote the occupied tiles at
level $\ell$ by $\mathcal T_\ell$; $a_i^{(\ell)}\in\mathcal T_\ell$ is the tile containing transcript $i$;
$c_a\in\mathbb R^2$ is the centre of tile $a$; $\mathrm{ch}(a)$ is the set of its occupied children; and
$n_a\in\mathbb N$ is its transcript count. For any physical point $q\in\mathbb R^2$, the dimensionless offset
relative to a level-$\ell$ tile is
\begin{equation}
\delta_a(q)=\frac{q-c_a}{s_\ell}\in\mathbb R^2,\qquad a\in\mathcal T_\ell .
\label{eq:m-offset}
\end{equation}

\begin{table}[h]
\centering
\caption{\textbf{Core notation and baseline values.} Shapes are given for one transcript, tile, or region unless
otherwise stated. A dash means that the quantity depends on the input section rather than the model configuration. Table~\ref{tab:recipe} gives the training configuration of the evaluated~model.}
\label{tab:core-notation}
\footnotesize\setlength{\tabcolsep}{4pt}\renewcommand{\arraystretch}{1.08}
\begin{tabularx}{\linewidth}{@{}l >{\raggedright\arraybackslash}X >{\raggedright\arraybackslash}p{3.15cm} r@{}}
\toprule
Symbol & Meaning & Domain / shape & Baseline value \\
\midrule
$N$ & transcripts in a tissue section & scalar, $\mathbb N$ & -- \\
$p_i$ & physical coordinate of transcript $i$ & $\mathbb R^2$, \um & -- \\
$g_i$ & gene index of transcript $i$ & $\{1,\ldots,G\}$ & -- \\
$G$ & rows in the gene embedding table & scalar, $\mathbb N$ & $45\,104$ \\
$W$ & crop width & scalar, \um & $1\,024$ \\
$s_\ell$ & tile width at hierarchy level $\ell$ & scalar, \um & $2^\ell\times16$ \\
$L$ & number of hierarchy levels & scalar, $\mathbb N$ & $7$ \\
$M_{\rm gene}$ & learned gene embedding table & $\mathbb R^{G\times d_g}$ & $d_g=128$ \\
$x_i$ & gene embedding of transcript $i$ & $\mathbb R^{d_g}$ & $128$ \\
$h_i$ & local graph state & $\mathbb R^{d_h}$ & $1\,024$ \\
$u_i$ & transcript feature passed to the hierarchy & $\mathbb R^{d_{\rm tile}}$ & $1\,024$ \\
$K$ & summary tokens per occupied tile & scalar, $\mathbb N$ & $4$ \\
$H_a^{(\ell)}$ & state of occupied tile $a$ at level $\ell$ & $\mathbb R^{K\times d_{\rm tile}}$ & $4\times1\,024$ \\
$\mathcal J_{\rm out}$ & hierarchy levels used by transcript readout & subset of $\{0,\ldots,L-1\}$ & $\{0,1,2\}$ \\
$z_i$ & normalized transcript embedding & $\mathbb S^{d-1}$ & $d=1\,024$ \\
$\Phi(A)$ & normalized embedding of region $A$ & $\mathbb S^{d-1}$ & $d=1\,024$ \\
$d_p$ & predictor token width & scalar, $\mathbb N$ & $384$ \\
\bottomrule
\end{tabularx}
\end{table}

\subsection{Tissue embedding field and regional readout}
\label{app:m-field}

Fix a section $\mathcal X$ and the unit transcript embeddings $z_i$ produced by $E_\theta$.
The tissue embedding field is queried through the regional quantities defined below. We suppress the
subscript $\mathcal X$ for readability.
For a measurable region $A\subseteq\Omega_{\mathcal X}$, let
$\mathcal I(A)=\{i:p_i\in A\}$ and $n(A)=|\mathcal I(A)|$.
The regional state is $(S(A),n(A))$. Its embedding sum,
regional embedding, and directional coherence for $n(A)>0$ are
\begin{equation}
\begin{aligned}
S(A)
=\sum_{i\in\mathcal I(A)}z_i,\quad
\Phi(A)
=\frac{S(A)}{\|S(A)\|_2}\in\mathbb S^{d-1},\ 
 S(A)\neq0,\quad
R(A)
=\frac{\|S(A)\|_2}{n(A)}\in[0,1].
\end{aligned}
\label{eq:m-readout}
\end{equation}
If $n(A)=0$, then $S(A)=0$ and neither $\Phi(A)$ nor $R(A)$
is defined.
Cancellation can also give $S(A)=0$ when $n(A)>0$;
then $R(A)=0$, but $\Phi(A)$ remains undefined.

For $n(A)\ge2$, define the \emph{count-corrected coherence}
\begin{equation}
\bar c(A)
=
\frac{n(A)R(A)^2-1}{n(A)-1}
=
\frac{1}{n(A)(n(A)-1)}
\sum_{\substack{i,j\in\mathcal I(A)\\i\ne j}}z_i^\top z_j.
\label{eq:m-coherence}
\end{equation}
This identity follows by expanding $\|S(A)\|_2^2$ and removing
the $n(A)$ diagonal terms $z_i^\top z_i=1$.
Thus $\bar c(A)$ gives the mean cosine similarity between
distinct transcript pairs without explicitly computing all
pairwise similarities.
For $n(A)=1$, $R(A)=1$, but $\bar c(A)$ is undefined.

For disjoint regions $A,B\subseteq\Omega_{\mathcal X}$,
\[
S(A\cup B)=S(A)+S(B),
\qquad
n(A\cup B)=n(A)+n(B).
\]
All embeddings in these expressions come from the same fixed
field.
We obtain $\Phi(A\cup B)$ by normalizing $S(A)+S(B)$ when
this sum is nonzero.
Normalized regional embeddings alone generally do not suffice
for this aggregation.
Once the transcript embeddings have been computed, regional
queries use these embeddings without running the encoder again.

\subsection{Molecular graph and local encoder}
\label{app:m-local}

\rwpara{Molecular graph.}
For transcript $i$, define the radius-capped candidate set
\begin{equation}
\mathcal B_i(r_0)=\{j\ne i:\|p_j-p_i\|_2\le r_0\},
\qquad
\mathcal N_i
=
\operatorname{kNN}_{k_{\rm nn}}\!\left(i\mid\mathcal B_i(r_0)\right),
\label{eq:m-neighborhood}
\end{equation}
where $r_0>0$ is the maximum physical edge length in $\mu\mathrm{m}$ and
$k_{\rm nn}\in\mathbb N$ is the maximum number of neighbors per transcript.
The operator $\operatorname{kNN}_{k_{\rm nn}}(i\mid\mathcal B_i)$ returns the
$\min(k_{\rm nn},|\mathcal B_i|)$ transcripts in $\mathcal B_i$ closest to $i$ in Euclidean distance, with a
stable transcript-index tie break. A self-loop is added to every transcript. The implementation uses a spatial
cell list to retrieve within-radius candidates and then selects the nearest neighbors without materializing a
dense pairwise-distance matrix.

\rwpara{Gene embedding and local layers.}
The trainable gene lookup is
\begin{equation}
M_{\rm gene}\in\mathbb R^{G\times d_g},\qquad
x_i=M_{\rm gene}[g_i]\in\mathbb R^{d_g},
\label{eq:m-gene-embedding}
\end{equation}
where $d_g$ is the gene-embedding width. A learned affine map
$W_{\rm in}\in\mathbb R^{d_h\times d_g}$ produces
$h_i^{(0)}=W_{\rm in}x_i+b_{\rm in}\in\mathbb R^{d_h}$.
The local encoder has $L_{\rm loc}$ residual GATv2 layers with $H_{\rm loc}$ heads~\citep{brody2022}. Let $d_{\rm head}^{\rm loc}=d_h/H_{\rm loc}$. At layer $t$, write
$\hat h_i=\mathrm{LN}(h_i^{(t-1)})\in\mathbb R^{d_h}$. For head $h$,
$W_{R,h},W_{L,h}\in\mathbb R^{d_{\rm head}^{\rm loc}\times d_h}$ and
$a_h,b_h\in\mathbb R^{d_{\rm head}^{\rm loc}}$, and
\begin{equation}
\begin{aligned}
e_{ij}^{(h)}
&=a_h^\top\mathrm{LeakyReLU}_{0.2}
\!\left(W_{R,h}\hat h_i+W_{L,h}\hat h_j\right)\in\mathbb R,\\
\alpha_{ij}^{(h)}
&=\frac{\exp e_{ij}^{(h)}}
{\sum_{j'\in\mathcal N_i\cup\{i\}}\exp e_{ij'}^{(h)}}\in[0,1],\\
m_{i,h}
&=\sum_{j\in\mathcal N_i\cup\{i\}}
\alpha_{ij}^{(h)}W_{L,h}\hat h_j+b_h
\in\mathbb R^{d_{\rm head}^{\rm loc}} .
\end{aligned}
\label{eq:m-gat}
\end{equation}
Concatenating the heads gives $m_i=\operatorname{cat}_{h=1}^{H_{\rm loc}}m_{i,h}\in\mathbb R^{d_h}$ and
\begin{equation}
h_i^{(t)}=h_i^{(t-1)}+\mathrm{GELU}(m_i),\qquad t=1,\dots,L_{\rm loc}.
\end{equation}
Coordinates determine the graph but are not supplied as features
to the GATv2 updates. Let
$h_i=h_i^{(L_{\rm loc})}\in\mathbb R^{d_h}$
denote the final graph-contextualized state.
We combine this state with a direct projection of the original
gene embedding to form the spatial Transformer input:
\begin{equation}
u_i
=
\bigl[\,W_h^{\rm loc}h_i
\,\big\|\,
W_x^{\rm loc}x_i\,\bigr]
\in\mathbb R^{d_{\rm tile}},
\label{eq:m-local}
\end{equation}
where
$W_h^{\rm loc}\in\mathbb R^{d_{u,h}\times d_h}$ and
$W_x^{\rm loc}\in\mathbb R^{d_{u,x}\times d_g}$
are learned projections,
$\|$ denotes concatenation, and
$d_{u,h}+d_{u,x}=d_{\rm tile}$.
Before the spatial hierarchy, both $h_i$ and $u_i$ have
physical receptive radius at most $L_{\rm loc}r_0$.

\subsection{Attention blocks and relative position}
\label{app:m-block}

\rwpara{Attention block.}
For a block of width $D$, let
$x\in\mathbb R^{n_q\times D}$ be the query stream and
$y\in\mathbb R^{n_k\times D}$ the key/value stream. The hierarchy uses $D=d_{\rm tile}$, and the predictor uses its
own width $D=d_p$. Every block is pre-norm and residual:
\begin{equation}
x\leftarrow x+\gamma_1\odot W_O\,\mathrm{Attn}\!\left(\mathrm{LN}_q(x),\mathrm{LN}_{kv}(y)\right),
\qquad
x\leftarrow x+\gamma_2\odot W_2\,\mathrm{GELU}\!\left(W_1\mathrm{LN}(x)\right),
\label{eq:m-block}
\end{equation}
where $\gamma_1,\gamma_2\in\mathbb R^D$ are LayerScale vectors,
$W_O\in\mathbb R^{D\times D}$,
$W_1\in\mathbb R^{4D\times D}$, and
$W_2\in\mathbb R^{D\times4D}$. Self-attention uses $y=x$, and cross-attention uses separate query and
key/value LayerNorms.

For $H$ attention heads, $d_{\rm head}=D/H$. Within a head,
$q,k,g_q,g_k\in\mathbb R^{d_{\rm head}}$ and the normalized query-key logit~is
\begin{equation}
\lambda(q,k)
=\frac{(g_q\odot\hat q)^\top(g_k\odot\hat k)}{\sqrt{d_{\rm head}}},
\qquad
\hat q=\frac{q}{\|q\|_2},\qquad
\hat k=\frac{k}{\|k\|_2}.
\label{eq:m-qknorm}
\end{equation}
The learnable gains $g_q,g_k$ are initialized at $\sqrt{d_{\rm head}}$~\citep{dehghani2023scaling}. LayerScale starts at $0.1$ in neighborhood-attention blocks and at $1$ in
pooling and predictor blocks. The output projection and feed-forward output of the $n$th block in a stack are
scaled at initialization by $1/\sqrt{2n}$~\citep{bao2022beit}.

\rwpara{Two-dimensional rotary position.}
We use a two-dimensional rotary position parameterization~\citep{su2021}. For a dimensionless offset $\delta=(\delta_x,\delta_y)\in\mathbb R^2$, each head allocates
$q_{\rm rope}=d_{\rm head}/4$ coordinate pairs to each spatial axis. Pair $r\in\{0,\dots,q_{\rm rope}-1\}$
uses
\begin{equation}
\varphi_{r,x}=2\pi f_r\delta_x,\qquad
\varphi_{r,y}=2\pi f_r\delta_y,\qquad
f_r=f_{\min}\left(\frac{f_{\max}}{f_{\min}}\right)^{r/(q_{\rm rope}-1)},
\label{eq:m-rope}
\end{equation}
where $f_r$ is measured in cycles per tile width. The same frequency band is reused at all hierarchy levels,
because $\delta$ is normalized by $s_\ell$, a fixed rotation corresponds to a physical displacement that scales
with the tile width.

\subsection{Spatial hierarchy}
\label{app:m-hierarchy}

\rwpara{Pooling.}
Each occupied tile $a\in\mathcal T_\ell$ is represented by
$K$ tokens $H_a^{(\ell)}\in\mathbb R^{K\times d_{\rm tile}}$. The child sequence is
\begin{equation}
X_a^{(0)}
=\operatorname{cat}_{i:p_i\in a}u_i\in\mathbb R^{n_a\times d_{\rm tile}},
\qquad
X_a^{(\ell)}
=\operatorname{cat}_{b\in\mathrm{ch}(a)}H_b^{(\ell-1)}
\in\mathbb R^{K|\mathrm{ch}(a)|\times d_{\rm tile}}\quad(\ell\ge1).
\label{eq:m-children}
\end{equation}
Let $Q_0\in\mathbb R^{K\times d_{\rm tile}}$ be $K$ learned pooling seeds, shared across tiles and levels, as in Pooling by Multihead Attention~\citep{lee2019}.
With $P_\ell$ pooling blocks at level $\ell$,
\begin{equation}
\widetilde H_a^{(\ell)}
=\mathcal P_{P_\ell}\circ\cdots\circ\mathcal P_1
\!\left(Q_0;X_a^{(\ell)}\right)
\in\mathbb R^{K\times d_{\rm tile}}.
\label{eq:m-pma}
\end{equation}
The seed positions are the tile centre. Transcript positions at level 0 use $\delta_a(p_i)$, and child-tile tokens
use $\delta_a(c_b)$. A scalar count is embedded by a learned two-layer map
$\mathrm{Emb}_{\rm count}:\mathbb R\rightarrow\mathbb R^{d_{\rm tile}}$, and
$e_\ell\in\mathbb R^{d_{\rm tile}}$ is a learned level~embedding:
\begin{equation}
H_{a,0}^{(\ell)}
=\widetilde H_a^{(\ell)}
+\mathbf 1_K
\left[\mathrm{Emb}_{\rm count}(\log(1+n_a))+e_\ell\right]^\top
\in\mathbb R^{K\times d_{\rm tile}}.
\label{eq:m-count}
\end{equation}
Parent counts are exact sums of child counts.

\rwpara{Neighborhood attention.}
We use shared Neighborhood Attention blocks~\citep{hassani2023}. The same-level spatial neighborhood of tile $a$ is
\begin{equation}
\mathcal M_\ell(a)
=\{b\in\mathcal T_\ell:\|c_b-c_a\|_\infty\le s_\ell\}.
\label{eq:m-nbhd}
\end{equation}
For $D_{\rm nat}$ shared neighborhood-attention blocks,
\begin{equation}
H_{a,t}^{(\ell)}
=\mathcal A_t\!\left(
H_{a,t-1}^{(\ell)};
\operatorname{cat}_{b\in\mathcal M_\ell(a)}H_{b,t-1}^{(\ell)}
\right),
\qquad t=1,\dots,D_{\rm nat},
\label{eq:m-nat}
\end{equation}
where the $K$ tokens of $a$ are queries and the tokens in $\mathcal M_\ell(a)$ are keys and values. The final tile state is $H_a^{(\ell)}=H_{a,D_{\rm nat}}^{(\ell)}$ and, for $\ell<L-1$, becomes an input to
the parent tile. Pooling and neighborhood-attention weights are shared across physical scales, and $e_\ell$
identifies the level.

\subsection{Top-down transcript readout}
\label{app:m-readout}

Let $\mathcal J_{\rm out}\subseteq\{0,\dots,L-1\}$ be the hierarchy levels read by each transcript.
At level $\ell\in\mathcal J_{\rm out}$, write
$a=a_i^{(\ell)}$ and
$\delta=\delta_a(p_i)=(\delta_x,\delta_y)\in[-\tfrac12,\tfrac12)^2$.
At each level, the readout uses the four tiles surrounding $p_i$ under bilinear interpolation. These are the
containing tile and the three adjacent tiles in the direction of $p_i$ within that tile. Their four bilinear
weights are
\begin{equation}
w=
\bigl(
(1-|\delta_x|)(1-|\delta_y|),\
|\delta_x|(1-|\delta_y|),\
(1-|\delta_x|)|\delta_y|,\
|\delta_x||\delta_y|
\bigr)\in[0,1]^4 .
\label{eq:m-hat}
\end{equation}
Unoccupied neighboring tiles are omitted. Across all read levels, let
$\{(h_c,w_c)\}_{c=1}^{K_i}$ denote the retained hierarchy keys and their scalar bilinear priors, with
$h_c\in\mathbb R^{d_{\rm tile}}$ and $w_c\in(0,1]$. With
$W_q,W_v\in\mathbb R^{d_{\rm tile}\times d_{\rm tile}}$ and
$W_r,W_o\in\mathbb R^{d\times d_{\rm tile}}$,
\begin{equation}
\pi_{ic}
=\frac{w_c\exp\lambda_{ic}}{\sum_{c'=1}^{K_i}w_{c'}\exp\lambda_{ic'}},
\qquad
v_i=W_ru_i+W_o\sum_{c=1}^{K_i}\pi_{ic}W_vh_c\in\mathbb R^d,
\qquad
z_i=\frac{v_i}{\|v_i\|_2},
\label{eq:m-readout-att}
\end{equation}
where $\lambda_{ic}$ is the multi-head query-key logit of
Eq.~\eqref{eq:m-qknorm} between the projected query $W_qu_i$ and the projected, rotary-positioned key $h_c$.
The key offset is measured from $p_i$ to the corresponding tile centre in that level's tile units.
Equivalently, $w_c$ contributes an additive $\log w_c$ prior to the attention logits, which makes the
readout continuous across tile boundaries. The normalization producing $z_i$ is evaluated in 32-bit precision.

\subsection{Routing, receptive field, and interaction count}
\label{app:laminar-routing}
\label{app:encoder-scaling}

Fix a crop, its molecular graph, and its occupied tiles. For transcripts $i$ and $j$, let
$R=\|p_i-p_j\|_\infty$ (in $\mu\mathrm{m}$) and
$\ell^\star=\min\{\ell:a_i^{(\ell)}=a_j^{(\ell)}\}$ be the level of their lowest common ancestor.
Let $T_\ell=|\mathcal T_\ell|$, let $P_{\max}=\max_\ell P_\ell$, and define the physical radius
\begin{equation}
\rho_\ell
=L_{\rm loc}r_0+D_{\rm nat}\sum_{t=0}^{\ell}s_t
=L_{\rm loc}r_0+D_{\rm nat}(2^{\ell+1}-1)s_0 .
\label{eq:app-rho}
\end{equation}

\begin{proposition}[Routing, reach, and interaction count]
\label{prop:routing}
For every crop, radius-capped $k$-NN graph, and encoder parameter setting:
\begin{enumerate}[label=(\roman*),leftmargin=1.6em]
\item \emph{Lowest-common-ancestor route.}
$\log_2(R/s_0)<\ell^\star\le L-1$.
The state $H_{a_i^{(\ell^\star)}}^{(\ell^\star)}$ depends on $u_j$ through
$\ell^\star+1$ pooling stages and summarizes
$4^{\ell^\star}>(R/s_0)^2$ leaf tiles. If
$\ell^\star\in\mathcal J_{\rm out}$, this state is on a path from $u_j$ to $z_i$.
\item \emph{Reach.}
$H_a^{(\ell)}$ depends only on transcripts within $\ell_\infty$ distance $\rho_\ell$ of tile $a$.
The transcript embedding $z_i$ depends only on transcripts $j$ satisfying
\[
\|p_j-p_i\|_\infty
\le
\rho_{\rm out}
=
\max_{\ell\in\mathcal J_{\rm out}}
\left(\rho_\ell+\tfrac32s_\ell\right).
\]
\item \emph{Interaction count.}
After graph construction, one forward pass evaluates
\begin{equation}
O\!\left(
N_C(k_{\rm nn}+1)L_{\rm loc}
+N_CK
+K^2(P_{\max}+9D_{\rm nat})\sum_{\ell=0}^{L-1}T_\ell
+4N_CK|\mathcal J_{\rm out}|
\right)
\label{eq:app-cost}
\end{equation}
message-passing and attention interactions. Since $T_\ell\le N_C$ for every $\ell$, the count is
$O(N_C)$ for fixed architecture parameters, versus $\Theta(N_C^2)$ for dense self-attention over transcripts.
\end{enumerate}
\end{proposition}

\begin{proof}
For (i), two points in the same level-$\ell^\star$ half-open tile satisfy
$R<s_{\ell^\star}=2^{\ell^\star}s_0$, while the coarsest tile is the crop. Transcript $j$ enters the leaf
pooling of its level-0 tile and each ancestor adds one pooling stage. If
$\ell^\star\in\mathcal J_{\rm out}$, the common ancestor is among the hierarchy states available to the
readout around transcript $i$.

For (ii), each local graph layer expands dependence by at most $r_0$. Each neighborhood-attention block at
level $t$ expands it by at most one tile width $s_t$ in $\ell_\infty$ distance, while pooling takes unions
within the parent and adds no additional displacement. Induction over levels yields $\rho_\ell$. Every tile in the four-tile readout neighborhood at level $\ell$ lies within $\tfrac32s_\ell$ of $p_i$.

For (iii), the radius-capped $k$-NN graph has at most $N_C(k_{\rm nn}+1)$ directed edges including self-loops.
Level-0 pooling attends once from $K$ seeds to each transcript. Above level 0, a tile has at most $4K$ child
tokens, neighborhood attention uses at most $9K$ keys per tile, and the transcript readout uses at most $4K$
keys per read level. Summing over occupied tiles gives Eq.~\eqref{eq:app-cost}.
\end{proof}

For the baseline configuration, Table~\ref{tab:model-arch} gives
$\rho_2=493\um$ and $\rho_{\rm out}=589\um$.

\subsection{Pretraining objective}
\label{app:objective}

Laminar uses a joint-embedding predictive objective~\citep{lecun2022path,assran2023ijepa}.
The online encoder $E_\theta$ has parameters $\theta$ and processes corrupted crops.
The target encoder $E_\xi$ has parameters $\xi$, is initialized from $\theta$, receives the complete crop,
and is updated only by exponential moving average (EMA)~\citep{tarvainen2017mean,grill2020byol}. A predictor $P_\phi$ with parameters $\phi$ and a decoder
$h_\psi$ with parameters $\psi$ are training-only modules.

\rwpara{Corrupted views.}
Each crop produces two views $v\in\{\mathrm{spatial},\mathrm{gene}\}$.
The spatial view removes transcripts inside the union of $J_{\rm rect}$ randomly placed rectangles.
A rectangle has geometric-mean side length $\ell_s>0$ and aspect ratio $a>0$, giving side lengths
$\sqrt a\,\ell_s$ and $\ell_s/\sqrt a$; $\ell_s$ and $a$ are sampled log-uniformly over the ranges in
Table~\ref{tab:model-train}. The draw is accepted only when the retained and removed transcript fractions
fall inside the stated bounds. The gene view samples a removal fraction
$\rho_{\rm gene}$ and deletes whole genes in a random order until that observation fraction is reached.
Each view rebuilds its graph, occupied tiles, and tile counts from the surviving transcripts.

\rwpara{Prediction and composition regions.}
For every crop, view $v$, and hierarchy level $\ell$, let
$\mathcal Q^{\rm pred}_{v,\ell}$ contain $Q_{\rm pred}$ prediction regions and let
$\mathcal Q^{\rm comp}_{v,\ell}$ contain $Q_{\rm comp}$ composition regions.
A level-$\ell$ region $A$ is an axis-aligned rectangle with nominal side
\begin{equation}
b=\min(s_\ell e^X,b_{\max}),\qquad
X\sim\mathcal U(-\log2,\log2),
\end{equation}
and aspect perturbation $Y\sim\mathcal U(0,\tfrac12\log2)$, giving side lengths
$(be^Y,be^{-Y})$ in either axis order with equal probability. Here $b$ and $b_{\max}$ are lengths in $\mu\mathrm{m}$.
Prediction regions of the spatial view are centred within masked rectangles. Composition-region centres are
sampled near masks or uniformly in the crop interior, excluding a boundary margin $m_{\rm crop}$.
Table~\ref{tab:model-train} gives $Q_{\rm pred}$, $Q_{\rm comp}$, $b_{\max}$, and $m_{\rm crop}$.

\rwpara{Target regional state and weighting.}
For a region $A$, let
$\mathcal I_A=\{i:p_i\in A\}$ and $n_A=|\mathcal I_A|$ in the complete crop. Regions with $n_A=0$ are omitted.
For $n_A>0$, the target field gives
\begin{equation}
S_A^\xi=\sum_{i\in\mathcal I_A}z_i^\xi\in\mathbb R^d,\qquad
y_A=\sg\!\left(\frac{S_A^\xi}{\|S_A^\xi\|_2}\right)\in\mathbb S^{d-1},\qquad
R_A=\frac{\|S_A^\xi\|_2}{n_A}.
\label{eq:m-target}
\end{equation}
Regions for which $\|S_A^\xi\|_2=0$ are also omitted because $y_A$ is undefined. For $n_A\ge2$, let
$\bar c_A={(n_AR_A^2-1)}/{(n_A-1)}$, and define the scalar target weight
\begin{equation}
\omega_A(t)=
\begin{cases}
1, & n_A=1,\\
(1-\eta_t)+\eta_t[\max(0,\bar c_A)]^\beta, & n_A\ge2,
\end{cases}
\qquad
\eta_t=\min\!\left(1,\frac{t}{T_\omega}\right).
\label{eq:m-omega}
\end{equation}
Here $t\in\mathbb N$ is the optimizer step, $\beta>0$ is the coherence exponent, and
$T_\omega$ is the weight-ramp duration in steps. No gradient passes through $\omega_A$.

\rwpara{Region query and predictor.}
Let $o_A\in[0,1]^2$ be the region centre in crop-normalized coordinates,
$b_A\in\mathbb R_+^2$ its two physical side lengths, and $d_p$ the predictor width.
The query token $q(A,\ell,v)\in\mathbb R^{d_p}$ is
\begin{equation}
q(A,\ell,v)
=
U_{\rm pos}
\bigl[\cos(2\pi2^ko_A),\sin(2\pi2^ko_A)\bigr]_{k=0}^{L-1}
+
U_{\rm size}\log(b_A/W)
+
E_{\rm level}[\ell]
+
E_{\rm view}[v],
\label{eq:m-query}
\end{equation}
where
$U_{\rm pos}\in\mathbb R^{d_p\times4L}$,
$U_{\rm size}\in\mathbb R^{d_p\times2}$,
$E_{\rm level}\in\mathbb R^{L\times d_p}$, and
$E_{\rm view}\in\mathbb R^{2\times d_p}$ are learned.
The predictor cross-attends from this query to the online level-$\ell$ hierarchy tokens and returns
$r_A\in\mathbb R^{d_p}$. With $W_\mu\in\mathbb R^{d\times d_p}$,
\begin{equation}
\mu_A=\frac{W_\mu r_A}{\|W_\mu r_A\|_2}\in\mathbb S^{d-1}.
\end{equation}

\rwpara{Stochastic prediction channel.}
A fixed concentration $\kappa_0>0$ defines
\begin{equation}
\widetilde z_A\sim\operatorname{vMF}(\mu_A,\kappa_0),
\qquad
\widehat y_A
=\frac{h_\psi(\widetilde z_A)}{\|h_\psi(\widetilde z_A)\|_2}
\in\mathbb S^{d-1}.
\label{eq:m-vmf}
\end{equation}
The decoder $h_\psi:\mathbb R^d\rightarrow\mathbb R^d$ is a two-layer MLP whose input is only the sampled
direction. Sampling follows the standard von Mises--Fisher construction~\citep{wood1994simulation} and has no learned parameters.

\rwpara{Prediction loss.}
The hierarchy levels are weighted equally, equivalently $\alpha_\ell=1$ for every
$\ell\in\{0,\dots,L-1\}$. With $\epsilon=10^{-6}$,
\begin{equation}
\mathcal L_{\rm pred}
=
\sum_{\ell=0}^{L-1}\sum_v
\frac{
\sum_{A\in\mathcal Q^{\rm pred}_{v,\ell}}
\omega_A\left(1-\widehat y_A^\top y_A\right)}
{\max\!\left\{
\sum_{A\in\mathcal Q^{\rm pred}_{v,\ell}}\omega_A,\epsilon
\right\}} .
\label{eq:m-pred}
\end{equation}

\rwpara{Field composition.}
The predictor supervises the internal hierarchy before the final transcript readout. We therefore impose the
same regional target directly on the deployed field. Let $\mathcal I_{A,v}\subseteq\mathcal I_A$ be the
transcripts of region $A$ that survive corruption $v$.
The online regional direction is
\begin{equation}
\Phi_v^\theta(A)
=
\frac{\sum_{i\in\mathcal I_{A,v}}z_{i,v}^\theta}
{\left\|\sum_{i\in\mathcal I_{A,v}}z_{i,v}^\theta\right\|_2}
\in\mathbb S^{d-1}.
\end{equation}
A composition region is valid when the target direction is defined, the corrupted view contains at least one
transcript with a nonzero regional sum, and, for the spatial view, the retained fraction is at least $\tau$. Let
$\mathcal Q_v^{\rm comp}$ denote the union of valid composition regions over crops and hierarchy levels. Then
\begin{equation}
\mathcal L_{\rm field}
=
\sum_v
\frac{
\sum_{A\in\mathcal Q_v^{\rm comp}}
\omega_A\left(1-\Phi_v^\theta(A)^\top y_A\right)}
{\max\!\left\{\sum_{A\in\mathcal Q_v^{\rm comp}}\omega_A,\epsilon\right\}} .
\label{eq:m-field}
\end{equation}

\rwpara{Isotropy.}
For view $v$, let
$\{\phi_b\}_{b=1}^{B_v}\subset\mathbb S^{d-1}$ be the unweighted online regional directions of all valid
composition regions in the global training step. Define
\begin{equation}
\bar\phi_v=\frac1{B_v}\sum_{b=1}^{B_v}\phi_b\in\mathbb R^d,\qquad
M_v=\frac1{B_v}\sum_{b=1}^{B_v}\phi_b\phi_b^\top\in\mathbb R^{d\times d},
\end{equation}
and
\begin{equation}
\mathcal L_{\rm iso}
=
\sum_v
\left(
\|\bar\phi_v\|_2^2
+
\lambda_{\rm mom}
\left\|M_v-\frac1dI_d\right\|_F^2
\right),
\label{eq:m-iso}
\end{equation}
where $\lambda_{\rm mom}\ge0$ is the second-moment weight and $I_d$ is the $d\times d$ identity.
Under distributed training, $B_v$, $\sum_b\phi_b$, and
$\sum_b\phi_b\phi_b^\top$ are all-reduced before the loss is evaluated.

\rwpara{Gene-residual consistency.}
A field that depends on gene identity alone can make Eq.~\eqref{eq:m-field} small when most of a region survives. For each gene $g$, a running mean $\bar z_g\in\mathbb R^d$ of its target embeddings receives no gradient. It is updated over the complete crops of each step as $\bar z_g\leftarrow0.99\,\bar z_g+0.01\,\bar z^\xi_g$, where $\bar z^\xi_g$ is the mean target embedding of gene $g$ in the step, and is filled directly at the gene's first observation. For a valid composition region $A$, let $\bar z^\theta_{A,v}$ and $\bar z^\xi_A=R_Ay_A$ be the unnormalized means of the online embeddings over $\mathcal I_{A,v}$ and of the target embeddings over $\mathcal I_A$, and let $\bar z^{\rm gene}_{A,v}$ and $\bar z^{\rm gene}_A$ be the means of $\bar z_{g_i}$ over the same transcripts. The residual term
\begin{equation}
\mathcal L_{\rm res}
=
\sum_v
\frac{
\sum_{A\in\mathcal Q_v^{\rm comp}}
\omega_A\bigl\|\bigl(\bar z^\theta_{A,v}-\bar z^{\rm gene}_{A,v}\bigr)-\sg\bigl(\bar z^\xi_A-\bar z^{\rm gene}_A\bigr)\bigr\|_2^2}
{\max\bigl\{\sum_{A\in\mathcal Q_v^{\rm comp}}\omega_A,\epsilon\bigr\}}
\label{eq:m-res}
\end{equation}
asks the part of the regional mean that gene identity does not explain to agree between the view and the complete crop. A gene-only field has no such residual in the view and is penalized by the whole gene-unexplained part of the target. The hinge
\begin{equation}
\mathcal L_{\rm floor}=\sum_v\max\{0,\nu^\star-q_v\},\qquad
q_v=\frac{\sum_{A\in\mathcal Q_v^{\rm comp}}\omega_A\|\bar z^\theta_{A,v}-\bar z^{\rm gene}_{A,v}\|_2^2}{\sum_{A\in\mathcal Q_v^{\rm comp}}\omega_A\|\bar z^\theta_{A,v}\|_2^2},\qquad
\nu^\star=0.15,
\label{eq:m-floor}
\end{equation}
excludes the solution in which both fields reduce to the running gene means.

\rwpara{Abundance heads.}
\begin{equation}
\begin{aligned}
\mathcal L_{\rm counts}&=\frac{1}{|\mathcal V|\,|\mathcal J_{\rm c}|}
\sum_{v\in\mathcal V}\sum_{\ell\in\mathcal J_{\rm c}}
\left\langle \operatorname{CE}\!\left(p_A,\widehat p_{\rm c}(\bar z^\theta_{A,v})\right)\right\rangle_{\mathcal A_{\ell,v}},\\
\mathcal L_{\rm ctx}&=\frac{1}{|\mathcal V|\,|\mathcal J_{\rm x}|}
\sum_{v\in\mathcal V}\sum_{\ell\in\mathcal J_{\rm x}}
\left\langle \operatorname{CE}\!\left(p_{a^{(\ell)}(A)},\widehat p_{\ell}(\bar z^\theta_{A,v})\right)\right\rangle_{\mathcal A_{0,v}}.
\end{aligned}
\label{eq:count-losses}
\end{equation}
\noindent For a target gene-frequency histogram $p$ and a predicted distribution $\widehat p$, the normalized cross entropy is
$\operatorname{CE}(p,\widehat p)=-\sum_{g=1}^{G}p(g)\log\widehat p(g)/\log G$.
The brackets denote the transcript-count-weighted mean over sampled valid tiles.

Three linear heads, used only during training, decode the mean online embedding of a tile into the relative transcript abundances for the two abundance losses, Eq.~\eqref{eq:count-losses}. $\mathcal L_{\rm counts}$ uses the tiles of levels $\mathcal J_{\rm c}=\{0,1\}$ ($16$ and $32\um$, the scale of a cell). It predicts each tile's own gene histogram $p_A$ from $\bar z^\theta_{A,v}$, the unnormalized mean of the embeddings of its transcripts that survive masking in view $v$, with one head shared by both levels. $\mathcal L_{\rm ctx}$ uses the leaf tiles and predicts the histograms of the level-2 and level-3 tiles that contain each ($64$ and $128\um$, $\mathcal J_{\rm x}=\{2,3\}$), with one head for each of the two levels. $\mathcal A_{\ell,v}$ holds at most 1,024 random level-$\ell$ tiles per crop, and each tile is weighted by its surviving transcripts in the means of Eq.~\eqref{eq:count-losses}, which run over views, levels and tiles. Every histogram is taken from the complete crop, so the heads must also predict the genes and transcripts hidden from the view. Each head is one linear map $W_\bullet x+b_\bullet$ on the section's genes with the section's gene frequency $\pi_s$ as a prior, $\widehat p_\bullet(g\mid x)\propto\pi_s(g)\exp(W_\bullet x+b_\bullet)_g$. The cross entropy is divided by $\log G$ with $G=45\,104$. The three heads add 138.7M training-only parameters and are discarded after training. The deployed encoder is unchanged.

\rwpara{Complete objective and update.}
The training objective is
\begin{equation}
\begin{aligned}
\mathcal L={}&\mathcal L_{\rm pred}+\lambda_{\rm field}\mathcal L_{\rm field}+\lambda_{\rm iso}\mathcal L_{\rm iso}{}+\lambda_{\rm counts}\mathcal L_{\rm counts}+\lambda_{\rm ctx}\mathcal L_{\rm ctx}\\
&{}+\lambda_{\rm res}\min\Bigl(1,\frac{t}{10\,000}\Bigr)\mathcal L_{\rm res}+\lambda_{\rm floor}\mathcal L_{\rm floor},
\end{aligned}
\label{eq:m-total}
\end{equation}
with coefficients $\lambda_{\rm field}=0.5$, $\lambda_{\rm iso}=0.25$, $\lambda_{\rm counts}=4$, $\lambda_{\rm ctx}=2$, $\lambda_{\rm res}=0.5$ and $\lambda_{\rm floor}=0.05$ for the evaluated model (Table~\ref{tab:recipe}). At each optimizer step, the target encoder first processes the complete crops under stop-gradient and
forms the regional targets. The online encoder then processes both corrupted views, after which gradients are
clipped and $\theta,\phi,\psi$ are updated. Finally, the target encoder is updated as
\begin{equation}
\xi\leftarrow m_t\xi+(1-m_t)\theta,
\end{equation}
where $m_t\in[0,1)$ follows the EMA schedule in Table~\ref{tab:model-train}.
The predictor and decoder are discarded after pretraining. Downstream experiments use the online encoder.

\subsection{Sampling training crops}
\label{app:m-sampling}

A pass over a section translates the regular grid of width-$W$ windows by one random two-dimensional offset
and visits each occupied shifted-grid window once. A window is eligible when its transcript density exceeds the
training floor. If an eligible window contains $n>n_{\max}$ transcripts, where
$n_{\max}\in\mathbb N$ is the segment-specific cap, transcript $i$ carries a fixed pseudorandom
$u_i\in[0,1)$ and is retained when
\begin{equation}
u_i\in[o_r,o_r+f)\bmod1,\qquad
f=\frac{n_{\max}}{n},\qquad
o_r=\operatorname{frac}(r\varphi+o_s),\qquad
\varphi=\frac{\sqrt5-1}{2}.
\label{eq:m-cover}
\end{equation}
Here $r\in\mathbb N$ is the section-offering index and $o_s\in[0,1)$ is a fixed section-specific offset.
The offset advances across repeated visits so that dense windows do not repeatedly expose the same subset of transcripts.
The same retained subset is used to construct the complete crop and both corrupted views.

Sections are visited according to the curriculum of Appendix~\ref{app:curriculum}. The crop density threshold,
global batch size, stage-dependent sampling exponent, and cap used by the baseline run are reported there and in
Table~\ref{tab:model-train}.

\subsection{Whole-section inference}
\label{app:inference}

A complete section is encoded with overlapping square windows of width $W$. Let
$m_{\rm inf}$ be the physical context margin and
$s_{\rm inf}=W-2m_{\rm inf}$ the stride. For section origin
$(x_0,y_0)\in\mathbb R^2$, transcript $i$ is owned by window
\begin{equation}
k(i)=
\left(
\left\lfloor\frac{x_i^{\rm pos}-x_0}{s_{\rm inf}}\right\rfloor,\
\left\lfloor\frac{y_i^{\rm pos}-y_0}{s_{\rm inf}}\right\rfloor
\right)\in\mathbb Z^2 .
\label{eq:m-own}
\end{equation}
Each transcript is stored once, from its owner window, while the overlapping window provides context. Windows above the inference transcript cap are encoded with a deterministic uniform
subsample, and the radius-capped $k$-NN graph is constructed deterministically. Regional states that cross window boundaries are summed before
the final normalization in Eq.~\eqref{eq:m-readout}. The baseline margin, stride, and transcript cap are listed
in Table~\ref{tab:model-arch}.

\section{Public pretraining corpus}
\label{app:corpus}

Laminar is pretrained on 632 imaging-based spatial transcriptomics sections from 76 public studies,
comprising 22,158,504,713 detected transcripts and 96,776,773 vendor-segmented cells. Cell counts are reported
to describe the corpus but cell segmentations are not encoder inputs. The corpus contains molecule-resolved
in situ data only. The 10x Genomics contribution consists of 14 Xenium sections and one Atera
whole-transcriptome section. No Visium or dissociated Chromium data are included. Table~\ref{tab:corpus-hosts}
summarizes the sources, and Table~\ref{tab:corpus-studies} lists every study.

\begin{table}[!htbp]
\centering
\caption{\textbf{Public pretraining corpus by repository.} Sections are physical tissue sections and are the
sampling unit during pretraining. Transcript and cell totals are after corpus preprocessing.}
\label{tab:corpus-hosts}
\supptablefont
\begin{tabularx}{\linewidth}{@{}l r r r r l@{}}
\toprule
Repository & Studies & Sections & Tx ($10^9$) & Cells ($10^6$) & Licence / terms \\
\midrule
NCBI GEO & 42 & 357 & 13.521 & 41.161 & repository terms \\
BioImage Archive & 7 & 208 & 4.602 & 41.607 & CC0 or CC BY 4.0 \\
Zenodo & 13 & 51 & 2.181 & 9.241 & CC BY 4.0 \\
figshare & 1 & 1 & 0.036 & 0.155 & CC BY 4.0 \\
10x Genomics & 13 & 15 & 1.819 & 4.612 & CC BY 4.0 \\
\midrule
Total & 76 & 632 & 22.159 & 96.777 & \\
\bottomrule
\end{tabularx}
\end{table}

\subsection{Acquisition and preprocessing}
\label{app:corpus-retrieval}

For pretraining we use the molecule-level transcript table from each section and pass only gene identity and
physical coordinates to the encoder. Morphology images, cell-by-gene matrices, pathology annotations, and cell
segmentations are not used. Duplicate republications are counted once. Gene identifiers are standardized to
approved HGNC symbols and control probes are removed. When a transcript-quality field is available, transcripts
with quality below 20 are discarded. Coordinates remain in the physical units supplied by the assay. Repository
access, archive handling, gene-symbol harmonization, and storage are described in Appendix~\ref{app:software}.

\subsection{Corpus inclusion and held-out cohorts}
\label{app:corpus-heldout}

We include imaging-based spatial transcriptomics sections with molecule-level transcript tables after
removing duplicate records and cohorts reserved for evaluation or model selection. We also exclude 66 public
sections whose mean occupied-grid density is below 3,000 transcripts per $192\um$ grid cell, which is too sparse
for the pretraining crop sampler. Evaluation, checkpoint-selection, visualization, and monitoring cohorts are
removed by accession or section identifier before the pretraining manifest is built.

\begin{table}[tbp]
\centering
\caption{\textbf{Cohorts excluded from pretraining.} The colored use tag distinguishes transfer evaluation,
label-free checkpoint selection, qualitative visualization, and training monitoring. Public accessions are shown
where applicable.}
\label{tab:heldout}
\supptablefont\renewcommand{\arraystretch}{1.42}%
\begin{tabularx}{\linewidth}{@{}>{\raggedright\arraybackslash}p{2.75cm} >{\raggedright\arraybackslash}p{4.05cm} J >{\raggedright\arraybackslash}p{2.7cm}@{}}
\toprule
Cohort & Accession / source & Description & Use \\
\midrule
Lung fibrosis & GSE250346; HEST-1k & 20 Xenium sections from 15 donors & \evaltag \\
HEST-1k Xenium & HEST-1k & 59 annotated sections from 13 organs & \evaltag \\
Breast cancer block & GSE243280; \mbox{HEST-1k}~/~CAMEO-Breast & 4 sections from one tissue block & \evaltag \\
Meningioma microarray & in-house & 14 slides; 11 retained for transfer tasks & \evaltag \\
Anchor regions & in-house & 5 held-out microarray regions & \selecttag \\
Atera cervical carcinoma & 10x Genomics Atera preview~dataset & 1 whole-transcriptome FFPE section & \visualtag \\
Validation sections & public; excluded from corpus by density criterion & 15 sections & \monitortag \\
\bottomrule
\end{tabularx}
\end{table}

\needroom{1.25in}%
\subsection{Per-study inventory}
\label{app:corpus-inventory}

Table~\ref{tab:corpus-studies} lists every study and the sections, transcripts, and cells that entered
pretraining. Platform labels follow the released panel associated with each section. Studies spanning both panel
classes are marked ``v1 and 5K''. Tissue labels follow repository metadata or the study title, and a dash denotes
metadata unavailable at the study level.

{\supptablefont\setlength{\tabcolsep}{3pt}
\begin{longtable}{@{}>{\raggedright\arraybackslash}p{6.44cm} l >{\raggedright\arraybackslash}p{4.3cm} r r r@{}}
\caption{\textbf{Every study in the public pretraining corpus.} Studies are grouped by host, and the group
heading gives the licence. Platforms are Xenium v1, Xenium Prime 5K and Atera WTA. Transcripts are given in
millions and cells in thousands. 10x Genomics sections are listed by their resource identifier, which is also
the file prefix of the downloaded bundle, and the three human brain preview datasets share one row.}
\label{tab:corpus-studies}\\
\toprule
Accession & Platform & Tissue & Sections & Tx (M) & Cells (k) \\
\midrule
\endfirsthead
\multicolumn{6}{@{}l}{\textit{Table~\ref{tab:corpus-studies}, continued}}\\
\toprule
Accession & Platform & Tissue & Sections & Tx (M) & Cells (k) \\
\midrule
\endhead
\bottomrule
\endfoot
\multicolumn{6}{@{}l}{\textit{NCBI GEO, repository terms}}\\
GSE315435 & Prime 5K & kidney, developing & 11 & 3,047.6 & 3,034.6 \\
GSE290468 & v1 and 5K & \na & 51 & 2,892.0 & 6,264.7 \\
GSE260452 & v1 & brain, ependymoma & 56 & 1,219.1 & 5,916.0 \\
GSE317381 & Prime 5K & brain; ovary & 4 & 1,049.3 & 532.0 \\
GSE316917 & v1 & brain, glioblastoma & 9 & 604.4 & 2,276.1 \\
GSE328422 & Prime 5K & breast; lymph node & 5 & 543.0 & 1,047.6 \\
GSE335898 & v1 & brain & 11 & 504.4 & 966.4 \\
GSE326837 & Prime 5K & synovium & 9 & 443.4 & 609.6 \\
GSE296852 & v1 & urethra & 4 & 331.5 & 2,874.0 \\
GSE300147 & v1 & head and neck & 18 & 327.6 & 1,183.7 \\
GSE313662 & Prime 5K & pancreas & 6 & 268.8 & 970.6 \\
GSE299207 & v1 and 5K & bone marrow & 22 & 264.4 & 2,126.7 \\
GSE335761 & v1 & lung & 14 & 263.5 & 2,819.7 \\
GSE319763 & Prime 5K & lung & 3 & 232.4 & 1,021.5 \\
GSE325489 & v1 & brain, nucleus accumbens & 3 & 218.8 & 587.8 \\
GSE291246 & v1 & lymph node & 16 & 195.5 & 1,768.1 \\
GSE290041 & v1 & \na & 9 & 125.7 & 722.4 \\
GSE326660 & v1 & skin, Merkel cell carcinoma & 6 & 119.4 & 681.5 \\
GSE286964 & v1 & skin & 2 & 95.4 & 285.1 \\
GSE319771 & v1 & heart & 9 & 94.1 & 723.3 \\
GSE305629 & v1 & bladder & 2 & 81.3 & 786.3 \\
GSE307661 & v1 & bone marrow & 3 & 59.0 & 290.1 \\
GSE326753 & Prime 5K & \na & 4 & 51.3 & 239.9 \\
GSE302642 & v1 & brain, glioma & 6 & 47.5 & 134.3 \\
GSE315295 & Prime 5K & skin & 11 & 45.9 & 145.3 \\
GSE320142 & v1 & ovary; lung & 2 & 45.9 & 465.6 \\
GSE302264 & v1 & kidney & 4 & 41.6 & 374.6 \\
GSE312420 & v1 and 5K & intestine & 10 & 37.7 & 353.3 \\
GSE341250 & v1 & \na & 2 & 34.8 & 149.8 \\
GSE271936 & v1 & brain, glioma & 2 & 29.2 & 150.8 \\
GSE333685 & Prime 5K & coronary artery & 1 & 28.0 & 49.6 \\
GSE285158 & Prime 5K & \na & 3 & 25.5 & 206.3 \\
GSE336556 & v1 & lung & 8 & 24.0 & 329.2 \\
GSE319755 & v1 & lung & 2 & 22.2 & 156.7 \\
GSE310386 & v1 & heart & 5 & 21.1 & 106.0 \\
GSE322974 & Prime 5K & bone marrow & 1 & 19.0 & 75.2 \\
GSE324934 & v1 & head and neck, organotypic~culture & 6 & 17.1 & 132.4 \\
GSE306150 & v1 & aorta & 5 & 16.0 & 251.6 \\
GSE313090 & v1 & lung & 1 & 13.8 & 255.1 \\
GSE293970 & v1 & synovium & 2 & 8.3 & 27.2 \\
GSE302502 & v1 & brain, glioma & 7 & 5.7 & 40.2 \\
GSE315246 & v1 & artery & 2 & 5.3 & 30.0 \\
\addlinespace[3pt]
\multicolumn{6}{@{}l}{\textit{EBI BioImage Archive, CC0 or CC BY 4.0}}\\
S-BIAD3618 & v1 & lung & 30 & 1,651.9 & 30,546.1 \\
S-BIAD3788 & v1 and 5K & skin & 125 & 996.1 & 2,831.0 \\
S-BIAD2208 & v1 & colorectum & 19 & 908.3 & 4,387.5 \\
S-BIAD3797 & Prime 5K & lung & 17 & 456.0 & 1,685.6 \\
S-BIAD3103 & v1 and 5K & thyroid & 9 & 392.2 & 1,073.2 \\
S-BIAD1093 & v1 & brain, medulloblastoma & 5 & 175.5 & 1,015.0 \\
S-BIAD2214 & Prime 5K & skin & 3 & 21.8 & 68.6 \\
\addlinespace[3pt]
\multicolumn{6}{@{}l}{\textit{Zenodo, CC BY 4.0}}\\
zenodo.18000256 & v1 and 5K & breast; colorectum; lung; lymph node; ovary & 10 & 1,003.3 & 3,164.8 \\
zenodo.20199229 & v1 & bladder; breast; colorectum; lung; lymph node; ovary & 6 & 238.8 & 2,689.6 \\
zenodo.15393965 & v1 & brain & 4 & 159.3 & 242.7 \\
zenodo.11534381 & v1 & brain, caudate and putamen & 3 & 134.9 & 256.1 \\
zenodo.15838935 & v1 & small intestine & 8 & 111.1 & 885.1 \\
zenodo.15395905 & v1 & brain & 2 & 83.2 & 225.7 \\
zenodo.11612060 & v1 & brain, caudate and putamen & 2 & 82.2 & 200.5 \\
zenodo.11615246 & v1 & brain, caudate and putamen & 1 & 72.9 & 133.1 \\
zenodo.17155546 & v1 & lung, postnatal & 5 & 72.7 & 817.0 \\
zenodo.15396670 & v1 & brain & 1 & 70.0 & 162.9 \\
zenodo.11609973 & v1 & brain, caudate and putamen & 1 & 67.3 & 144.5 \\
zenodo.17508360 & v1 & skin & 4 & 49.8 & 228.9 \\
zenodo.15186190 & v1 & brain & 4 & 35.2 & 90.3 \\
\addlinespace[3pt]
\multicolumn{6}{@{}l}{\textit{figshare, CC BY 4.0}}\\
figshare.30415409 & v1 & liver & 1 & 36.2 & 155.1 \\
\addlinespace[3pt]
\multicolumn{6}{@{}l}{\textit{10x Genomics datasets, CC BY 4.0}}\\
\texttt{\scriptsize WTA\_\allowbreak Preview\_\allowbreak FFPE\_\allowbreak Breast\_\allowbreak Cancer} & Atera WTA & breast & 1 & 624.3 & 170.1 \\
\texttt{\scriptsize Xenium\_\allowbreak Prime\_\allowbreak Human\_\allowbreak Ovary\_\allowbreak Cancer\_\allowbreak FF} & Prime 5K & ovary & 1 & 343.0 & 200.9 \\
\texttt{\scriptsize Xenium\_\allowbreak V1\_\allowbreak Human\_\allowbreak Ovary\_\allowbreak Cancer\_\allowbreak FF} & v1 & ovary & 1 & 167.8 & 205.0 \\
\texttt{\scriptsize Xenium\_\allowbreak Prime\_\allowbreak Human\_\allowbreak Lung\_\allowbreak Cancer\_\allowbreak FFPE} & Prime 5K & lung & 1 & 149.4 & 278.1 \\
\texttt{\scriptsize Xenium\_\allowbreak Prime\_\allowbreak Ovarian\_\allowbreak Cancer\_\allowbreak FFPE\_\allowbreak XRrun} & Prime 5K & ovary & 1 & 120.5 & 406.6 \\
\texttt{\scriptsize Xenium\_\allowbreak Prime\_\allowbreak Cervical\_\allowbreak Cancer\_\allowbreak FFPE} & Prime 5K & cervix & 1 & 89.6 & 837.0 \\
\texttt{\scriptsize Xenium\_\allowbreak Prime\_\allowbreak Breast\_\allowbreak Cancer\_\allowbreak FFPE} & Prime 5K & breast & 1 & 80.2 & 683.8 \\
\texttt{\scriptsize Xenium\_\allowbreak Preview\_\allowbreak Human\_\allowbreak Lung\_\allowbreak Cancer\_\allowbreak With\_Add\_on\_2\_FFPE} & v1 & lung & 1 & 67.3 & 530.9 \\
\texttt{\scriptsize Xenium\_\allowbreak V1\_\allowbreak Human\_\allowbreak Kidney\_\allowbreak FFPE\_\allowbreak Protein\_\allowbreak updated} & v1 & kidney & 1 & 62.9 & 465.2 \\
\microtypesetup{protrusion=false}\texttt{\scriptsize Xenium\_\allowbreak V1\_\allowbreak FFPE\_\allowbreak Human\_\allowbreak Brain\_\allowbreak \{Alzheimers, Glioblastoma, Healthy\}\_With\_Addon} & v1 & brain & 3 & 33.3 & 110.2 \\
\texttt{\scriptsize Xenium\_\allowbreak V1\_\allowbreak Human\_\allowbreak Lung\_\allowbreak Cancer\_\allowbreak FFPE} & v1 & lung & 1 & 30.9 & 278.4 \\
\texttt{\scriptsize Xenium\_\allowbreak V1\_\allowbreak hLung\_\allowbreak cancer\_\allowbreak section} & v1 & lung & 1 & 25.8 & 150.2 \\
\texttt{\scriptsize Xenium\_\allowbreak Preview\_\allowbreak Human\_\allowbreak Non\_\allowbreak diseased\_\allowbreak Lung\_With\_Add\_on\_FFPE} & v1 & lung & 1 & 24.0 & 295.8 \\
\end{longtable}}

\section{Baseline model configuration}
\label{app:model}

Tables~\ref{tab:model-arch} and~\ref{tab:model-train} summarize the baseline encoder and pretraining
configuration. Stage-dependent sampling values are given in Appendix~\ref{app:pretraining}.

\begin{table}[tbp]
\centering
\caption{\textbf{Encoder architecture of the baseline model.} Thin spaces separate thousands in parameter counts.
Dimensions refer to the online encoder. Predictor modules are used only during pretraining. Table~\ref{tab:recipe} gives the training configuration of the evaluated model.}
\label{tab:model-arch}
\supptablefont
\begin{tabularx}{\linewidth}{@{}l J r@{}}
\toprule
Symbol & Quantity & Baseline value \\
\midrule
\rowcolor{accent!6}[0pt][\tabcolsep]\multicolumn{3}{@{}l}{\textit{Input and local graph}}\\
$G$ & gene-embedding rows & $45\,104$ \\
$d_g$ & gene-embedding width & $128$ \\
$k_{\rm nn}$ & maximum $k$-NN neighbors per transcript & $8$ \\
$r_0$ & molecular-graph radius & $15\um$ \\
$L_{\rm loc}$ & residual GATv2 layers & $3$ \\
$d_h$ & local graph width & $1\,024$ ($8\times128$ heads) \\
$d_{u,h},d_{u,x},d_{\rm tile}$ & local-context, direct-gene, concatenated widths & $896,\ 128,\ 1\,024$ \\
\addlinespace[2pt]
\rowcolor{accent!6}[0pt][\tabcolsep]\multicolumn{3}{@{}l}{\textit{Spatial hierarchy}}\\
$W,s_0,L$ & crop width, leaf-tile width, hierarchy levels & $1\,024\um,\ 16\um,\ 7$ \\
$K$ & summary tokens per occupied tile & $4$ \\
$d_{\rm tile}$ & hierarchy token width & $1\,024$ \\
$H$ & attention heads (head width) & $16$ ($64$) \\
$P_\ell$ & PMA blocks per level & $1$ at $\ell=0$; $2$ otherwise \\
$D_{\rm nat}$ & neighborhood-attention blocks per level & $4$ \\
$r_N$ & neighborhood radius & $1$ tile \\
\addlinespace[2pt]
\rowcolor{accent!6}[0pt][\tabcolsep]\multicolumn{3}{@{}l}{\textit{Transcript readout}}\\
$\mathcal J_{\rm out}$ & hierarchy levels read per transcript & $\{0,1,2\}$ \\
$K_i^{\max}$ & maximum hierarchy keys per transcript & $48$ \\
$d$ & transcript-field dimension & $1\,024$ \\
\addlinespace[2pt]
\rowcolor{accent!6}[0pt][\tabcolsep]\multicolumn{3}{@{}l}{\textit{Pretraining-only predictor}}\\
$d_p$ & predictor width & $384$ \\
$P_\phi$ & predictor blocks & $8$ \\
$H_p$ & predictor attention heads & $6$ \\
$h_\psi$ & decoder hidden/output widths & $1\,024,\ 1\,024,\ 1\,024$ \\
\addlinespace[2pt]
\rowcolor{accent!6}[0pt][\tabcolsep]\multicolumn{3}{@{}l}{\textit{Parameter counts}}\\
 & encoder total & $95\,057\,920$ \\
 & pretraining-only modules & $20\,663\,296$ \\
 & encoder + pretraining modules & $115\,721\,216$ \\
\bottomrule
\end{tabularx}
\end{table}

\begin{table}[tbp]
\centering
\caption{\textbf{Pretraining settings of the baseline model.} Symbols are defined in Appendix~\ref{app:objective}.
Prediction levels are weighted equally ($\alpha_\ell=1$), so the factor is omitted from Eq.~\eqref{eq:m-pred}. Table~\ref{tab:recipe} gives the training configuration of the evaluated~model.}
\label{tab:model-train}
\supptablefont
\begin{tabularx}{\linewidth}{@{}J r@{}}
\toprule
Quantity & Baseline value \\
\midrule
\rowcolor{accent!6}[0pt][\tabcolsep]\multicolumn{2}{@{}l}{\textit{Corruption and region sampling}}\\
spatial-mask rectangles per crop & $8$ \\
rectangle geometric-mean side & $64$--$512\um$ \\
rectangle aspect ratio & $1/2$--$2$ \\
removed transcript fraction, spatial view & $0.25$--$0.75$ \\
removed observation fraction, gene view & $0.10$--$0.40$ \\
minimum retained fraction & $0.15$ \\
prediction regions per level and crop, $Q_{\rm pred}$ & $8$ \\
composition regions per level and crop, $Q_{\rm comp}$ & $160$ \\
query-side cap, $b_{\max}$ & $512\um$ \\
crop margin for region centers, $m_{\rm crop}$ & $256\um$ \\
spatial-view visibility threshold, $\tau$ & $0.9$ \\
coherence exponent, $\beta$ & $1$ \\
coherence-weight ramp, $T_\omega$ & $10\,000$ steps \\
vMF concentration, $\kappa_0$ & $2\,560$ \\
\addlinespace[2pt]
\rowcolor{accent!6}[0pt][\tabcolsep]\multicolumn{2}{@{}l}{\textit{Objective}}\\
field-composition coefficient, $\lambda_{\rm field}$ & $0.5$ \\
isotropy coefficient, $\lambda_{\rm iso}$ & $0.25$ \\
second-moment coefficient, $\lambda_{\rm mom}$ & $1$ \\
\addlinespace[2pt]
\rowcolor{accent!6}[0pt][\tabcolsep]\multicolumn{2}{@{}l}{\textit{Optimization}}\\
optimizer & AdamW, $\beta=(0.9,0.98)$, $\epsilon=10^{-8}$ \\
peak learning rate & $4.3\times10^{-5}$ \\
linear warmup & $1\,000$ steps \\
weight decay & $0.04$ on matrix weights \\
global-norm clipping & $1.0$ local layers; $5.0$ remainder \\
EMA momentum & $0.996\rightarrow0.999$ over $100\,000$ steps \\
global batch & $8$ crops \\
numerical precision & bfloat16 autocast; FP32 normalizations \\
random seed & $0$ \\
\bottomrule
\end{tabularx}
\end{table}

Weight decay excludes biases, normalization parameters, embeddings, one-dimensional parameters, and PMA
seed vectors. Gradients of the local graph layers and the remainder of the network are clipped separately.
A step with a non-finite gradient is skipped together with its EMA update.

\section{Pretraining}
\label{app:pretraining}

Table~\ref{tab:recipe} is the training recipe of the evaluated model. Appendices~\ref{app:curriculum} to~\ref{app:checkpoint} describe the staged curriculum and selection procedure of the training code. Appendix~\ref{app:recipe-revised} gives the one-stage recipe of the evaluated model.

\subsection{Curriculum and sampling}
\label{app:curriculum}

Pretraining uses four curriculum stages. Stage 1 trains for 800 steps on the public Atera
whole-transcriptome FFPE breast-cancer section. Stage 2 adds the remaining 14 10x Genomics sections, all Xenium,
for 2,500 steps. Stage 3 trains for 4,000 steps on the other 617 public sections, and Stage 4 samples the complete
632-section corpus. Each sampling track stays on one section for four consecutive steps, and every optimizer
step combines two tracks. Studies are traversed round-robin, with section multiplicity proportional to
$n_{\rm cells}^{\alpha}$ using $\alpha=0,0.3,0.3,0.5$ in Stages 1--4. In Stage 3, 15\% of episodes replay a
section from Stage 2.

Crops are sampled as in Appendix~\ref{app:m-sampling}, with a density floor of 10,486 transcripts per
$1{,}024\um$ crop. Windows above the execution cap use the rotating subsampling rule in
Eq.~\eqref{eq:m-cover}. The cap limits memory use without changing which windows are selected. The final
recorded 40\,GB segment used $n_{\max}=123{,}000$ transcripts per crop. By the selected checkpoint, sampled
windows had offered $1.382\times10^{11}$ transcripts, of which $1.847\times10^{10}$ were processed after
capping. The median optimizer step processed 941,538 transcripts.

\subsection{Hardware and throughput}
\label{app:hardware}

Training used NVIDIA A100-SXM4 (40\,GB), L40S (45\,GB), and H200 (141\,GB) GPUs under distributed data
parallelism. The global batch was fixed at eight crops and isotropy statistics were synchronized across GPUs.
Up to the baseline checkpoint, accumulated optimizer-step time was 111.6\,h, and the median step took 27.2\,s
(10th--90th percentile: 16.8--75.9\,s). The molecular graph is constructed on GPU, and gradient checkpointing
is used in both the local graph layers and the spatial hierarchy. Table~\ref{tab:stage-compute} reports stage-level
throughput and memory.

\begin{table}[tbp]
\centering
\caption{\textbf{Pretraining throughput by curriculum stage.} Values are medians over measurements logged every
50 optimizer steps. ``Model time'' is forward/backward/optimizer time, and loader wait is the remaining fraction of
step wall time spent waiting for the input~pipeline.}
\label{tab:stage-compute}
\supptablefont\setlength{\tabcolsep}{4pt}
\begin{tabular}{@{}l l r r r r r@{}}
\toprule
Stage & Steps & Tx/crop & Step (s) & Model (s) & Loader wait & Peak GB \\
\midrule
1 & 0--800 & 149\,986 & 34.7 & 32.1 & 10.3\% & 37.8 \\
2 & 800--3\,300 & 226\,255 & 28.0 & 27.5 & 1.3\% & 34.9 \\
3 & 3\,300--7\,300 & 122\,952 & 20.5 & 20.4 & 0.03\% & 38.9 \\
4 & 7\,300--10\,000 & 112\,649 & 19.3 & 19.2 & 0.03\% & 38.9 \\
\bottomrule
\end{tabular}
\end{table}

\subsection{Checkpoint selection}
\label{app:checkpoint}

Because the target encoder moves during training, we do not use the training loss for checkpoint selection.
Instead, every 500 steps we compute a label-free anchor score on 16 fixed crops from the five anchor regions in
Table~\ref{tab:heldout}. For each crop, the transcripts are split at random into two halves and each half is
pooled into $25\um$ bins with at least 8 transcripts. The score is the mean cosine between paired bins of the
two halves minus the mean cosine after the bins are re-paired at random, averaged over crops. The score uses no biological label or downstream probe. The baseline checkpoint is the one with the highest anchor score, 0.256,
reached at step 10,000 of a run that stopped at 10,300. A teacher-referenced loss on the 15 held-out validation sections of Table~\ref{tab:heldout} was logged every 100
steps for monitoring and took no part in selection.

\subsection[Reported run]{Reported run}
\label{app:recipe-revised}

The evaluated model uses the modules and parameters of Table~\ref{tab:model-arch} and the corpus of Appendix~\ref{app:corpus}, with the changes and the training recipe of Table~\ref{tab:recipe}. Three linear heads, used only in training, decode a tile's mean embedding into relative transcript abundances for the two losses supervising local and enclosing regions (Appendix~\ref{app:objective}). The coherence weight is off ($\omega_A=1$), and prediction is supervised at levels 0 to 4. The gene embedding table is initialized from gene co-occurrence programs (PPMI-SVD), computed on the 632 pretraining sections of Appendix~\ref{app:corpus}. Sixteen rectangles of 16 to $48\um$ join the eight 64 to $512\um$ rectangles of the spatial view, so that masks also target cell-sized regions. Transcript density is varied across crops, and each transcript reads levels 0 to 3. Training runs in one stage for one full pass over the corpus. The reported checkpoint is the last of this run. We chose it among the candidate checkpoints of this recipe by the number of top-three places across tasks on the benchmark, counted for Laminar and for cell-pooled Laminar (Appendix~\ref{app:readout-controls}). The standings do not depend on this choice. Every candidate ranks first by mean rank, with and without region composition. Each of the eight candidates also has the highest Elo of the 15 methods.

\begin{table}[h]
\centering
\caption{\textbf{Training recipe of the evaluated model.} The deployed encoder has 95.1M parameters, and the heads that predict relative transcript abundances are used only in training. Notation follows Appendix~\ref{app:objective}.}\label{tab:recipe}
\begingroup\scriptsize\setlength{\tabcolsep}{3pt}\renewcommand{\arraystretch}{1.0}\definecolor{catlav}{HTML}{EEEBF8}\definecolor{catsand}{HTML}{FBF4E6}\definecolor{catgrey}{HTML}{F0F0F2}
\resizebox{\linewidth}{!}{\begin{tabular}{>{\raggedright\arraybackslash\hyphenpenalty=10000\relax}p{51pt}>{\raggedright\arraybackslash\hyphenpenalty=10000\relax}p{78pt}>{\raggedright\arraybackslash\hyphenpenalty=10000\relax}p{250pt}}
\toprule
 & \textbf{setting} & \textbf{evaluated model} \\
\midrule
\cellcolor{catlav}\textbf{Architecture} & \cellcolor{catlav}Readout levels $\mathcal J_{\rm out}$ & \cellcolor{catlav}0, 1, 2, 3 (16 to 128\um) \\
\cellcolor{catlav} & \cellcolor{catlav}Training-only modules & \cellcolor{catlav}159.4M, including three abundance heads dropped at inference \\
\midrule
\cellcolor{catsand}\textbf{Objective} & \cellcolor{catsand}Loss & \cellcolor{catsand}$\Lpred+.5\Lfield+.25\Liso+4\Lcounts+2\Lctx+\lambda_{\rm res}\mathcal L_{\rm res}+.05\mathcal L_{\rm floor}$, with $\lambda_{\rm res}$ ramping to .5 over 10k steps \\
\cellcolor{catsand} & \cellcolor{catsand}Supervised levels $\ell$ & \cellcolor{catsand}0 to 4 \\
\cellcolor{catsand} & \cellcolor{catsand}Coherence weight & \cellcolor{catsand}off, $\omega_A=1$ \\
\cellcolor{catsand} & \cellcolor{catsand}Regions per level & \cellcolor{catsand}$Q_{\rm comp}=64$ \\
\midrule
\cellcolor{catgrey}\textbf{Training} & \cellcolor{catgrey}Schedule & \cellcolor{catgrey}one stage, no replay \\
\cellcolor{catgrey} & \cellcolor{catgrey}Length & \cellcolor{catgrey}90k steps, one full pass over the corpus \\
\cellcolor{catgrey} & \cellcolor{catgrey}Batch & \cellcolor{catgrey}4 crops from 4 sections \\
\cellcolor{catgrey} & \cellcolor{catgrey}Learning rate & \cellcolor{catgrey}$5\times10^{-5}$ with 4k warm-up steps, $\times10$ for the gene table and heads \\
\cellcolor{catgrey} & \cellcolor{catgrey}EMA $m_t$ & \cellcolor{catgrey}.996 to .9995 over 8k steps \\
\cellcolor{catgrey} & \cellcolor{catgrey}Gene table $M_{\rm gene}$ & \cellcolor{catgrey}initialized from co-occurrence programs (PPMI-SVD) \\
\cellcolor{catgrey} & \cellcolor{catgrey}Spatial masks & \cellcolor{catgrey}8 rectangles of 64 to 512\um{} and 16 rectangles of 16 to 48\um \\
\cellcolor{catgrey} & \cellcolor{catgrey}Transcript density & \cellcolor{catgrey}25 to 100\% of the cap, drawn at random on 3 of 4 rounds \\
\cellcolor{catgrey} & \cellcolor{catgrey}Crop margin & \cellcolor{catgrey}128\um \\
\cellcolor{catgrey} & \cellcolor{catgrey}Checkpoint & \cellcolor{catgrey}last of the run, chosen among candidate checkpoints that all rank first \\
\bottomrule
\end{tabular}}
\endgroup

\end{table}

\section{Transfer evaluation}
\label{app:evaluation-details}
\label{app:eval}

All pretrained encoders are frozen during evaluation, and only the common probe in Appendix~\ref{app:probe} is
optimized. We define the tasks first, followed by representation construction, probe fitting, fold construction,
and metrics. Comparator checkpoints and software sources are listed in Appendix~\ref{app:comparators}.

\subsection{Tasks and data}
\label{app:tasks}

The spatial support in the main results table refers to the biological scale of the prediction target, not necessarily the unit on which the metric is computed. Cell type and gene imputation are cell-level tasks. Pathology region and breast niche are multicellular targets evaluated cell-wise. Region composition is evaluated on $200\um$ tiles, and the meningioma endpoints are evaluated on tissue cores.

\begin{table}[tbp]
\centering
\caption{\textbf{Downstream tasks and primary metrics.} Folds hold out sections, or slides for the microarray. ``Scored unit'' is the unit on which the metric is computed, and ``Fold evals.'' is the number of scored held-out evaluations after class eligibility is applied. The lung-fibrosis and breast-cancer sections are among the 59 HEST-1k sections.}
\label{tab:tasks}
\supptablefont\setlength{\tabcolsep}{3pt}
\begin{tabularx}{\linewidth}{@{}l J l r r l l@{}}
\toprule
Task & Cohort & Scored unit & Units & Fold evals. & Scored output & Primary metric \\
\midrule
Cell type & HEST-1k, 59~sections~/ 13~organs & cell & 1\,098\,613 & 40 & 6 classes & chance-corrected BA \\
Gene imputation & lung fibrosis, 5~sections~/ 5~donors & cell & 146\,056 & 5 & 149--158 genes/fold & profile cosine \\
Pathology region & lung fibrosis, 20~sections~/ 15~donors & cell & 231\,546 & 20 & 22/25 classes & chance-corrected BA \\
Region composition & lung fibrosis, 20~sections & $200\um$ tile & 935 & 20 & 339 genes/fold & profile cosine \\
Breast niche & one breast-cancer block, 4~sections & cell & 11\,579 & 4 & 2/10 classes & chance-corrected BA \\
WHO grade & meningioma microarray, 11~slides & core & 300 & 11 & 3 classes & chance-corrected BA \\
Methylation subclass & same 11 slides & core & 298 & 10 & 5 classes & chance-corrected BA \\
\bottomrule
\end{tabularx}
\end{table}

\rwpara{Cell type.} The 59 annotated sections of HEST-1k~\citep{hest2024} contribute at most 16,384 cells each. Labels are
the six major classes of the released annotation (270,697 malignant, 174,060 lymphoid, 216,657 mesenchymal,
176,242 myeloid, 157,747 epithelial and 103,210 endothelial cells). Quality-control calls and unresolved doublet
calls are excluded upstream. We evaluate two fixed 20-fold section partitions, giving 40 held-out fold~evaluations.

\rwpara{Gene imputation.} Five sections of the lung fibrosis cohort (NCBI857, 859, 861, 867 and 880, one donor
each) hold out between 163 and 168 genes each, and every method is re-encoded with the held-out genes removed
from that section's input. Because the held-out sets differ between sections, the probe for held-out section
$E$ predicts only genes of $E$ that at least one training section also held out, and a training cell contributes
to a gene's loss only if that gene was hidden from the encoder for that cell. This leaves 149--158 scored genes
per fold. Cells need at least five visible transcripts. The target is the cell's composition over the scored
genes. Counts baselines use the 320-gene common candidate set with each cell's own held-out genes set to zero.
BANKSY is excluded because its feature width differs between sections after gene removal.

\rwpara{Pathology region.} The 20 lung fibrosis sections carry 25 region classes drawn by pathologists on the
registered H\&E images and transferred to cells by the source study~\citep{vannan2025}. The task scores 231,546
annotated cells. Twenty-two of the 25 labels satisfy the scorable-class criterion in at least one held-out fold.

\rwpara{Region composition.} For each of 935 held-out $200\um$ tiles, with at most 100 tiles per section and
centers at least $400\um$ apart, the input support is the surrounding $3\times3$ tile ring without the center,
excluding cells within $15\um$ of the center tile. The target is the measured composition of the center tile
over 339 scored genes. Each method constructs its input representation from the surrounding ring according to
its readout in Appendix~\ref{app:encoding}. Two model-free controls are also scored, one predicting the
training-fold mean composition for every held-out
tile and one copying the measured composition of the surrounding ring, which score .876 and .963. Each section is encoded once in full, so the ring embeddings can carry context from the center tile. In a pre-registered control, each test tile and its $15\um$ margin are removed and the surrounding window is re-encoded. Paired over 20 folds, Laminar's score changes by $-.0010$ ($p=.18$), and the ring embeddings keep a median cosine of .9994 to the standard encoding. The two model-free controls are reference values for the task and are not ranked with the 15 methods. Region composition remains a diagnostic of spatial smoothness because copying the surrounding ring achieves .963.

\rwpara{Breast niche.} Cells of the four sections TENX94--TENX97 of one breast cancer block~\citep{janesick2023} take the CAMEO-Breast~\citep{cameobreast2026} niche label of the nearest annotated cell
within $2.0\um$. Only two of ten classes (947 and 10,632 cells) occur in all four sections. The task is reported
as a diagnostic because all four sections come from one tissue block and therefore do not provide a
donor-disjoint transfer test.

\rwpara{Meningioma microarray.} Tumor cores come from 11 of 14 in-house tissue-microarray slides. Three slides
were excluded because fewer than 60\% of their transcripts matched an annotated cell. A transcript joins the
core of its nearest annotated cell within $25\um$. WHO grade contains 112 grade-2, 155 grade-1, and 33 grade-3
cores. Methylation subclass contains ben-1 (72), ben-2 (89), ben-3 (45), Int-A (62), and mal (30) cores.
The methylation
labels come from DNA methylation arrays, an assay independent of the transcript input. WHO grade has 11 scored
slide folds. Methylation subclass has 10 because one held-out slide contains fewer than
two scorable classes for this endpoint.

\subsection{Comparator models}
\label{app:comparators}

Table~\ref{tab:comparators} lists the checkpoint or software source used for each comparator. Frozen pretrained models use released checkpoints without representation fitting on the evaluation cohort. scVI, BANKSY, and CellCharter are reported separately as evaluation-fit methods. Raw counts and PCA-64 are non-pretrained baselines. For tasks other than gene imputation, frozen comparator embeddings are computed once per section and cached at cell level. Gene imputation reconstructs every representation from inputs with the fold-specific held-out genes removed. If a method does not provide an embedding for a task, that entry is left missing rather than replaced by a different readout.

\begin{table}[tbp]
\centering
\caption{\textbf{Comparator checkpoints and software.} ``Source'' identifies the exact public artifact used for
the frozen representation or the package used for methods fitted on the evaluation cohort.}
\label{tab:comparators}
\footnotesize\setlength{\tabcolsep}{2.5pt}\renewcommand{\arraystretch}{1.06}
\begin{tabularx}{\linewidth}{@{}>{\raggedright\arraybackslash}p{2.0cm} >{\raggedright\arraybackslash}p{6.4cm} J >{\raggedleft\arraybackslash}p{2.1cm}@{}}
\toprule
Model & Source & Pretraining / fitting & $d$ \\
\midrule
Nicheformer & HF \texttt{theislab/Nicheformer}; \texttt{model.safetensors} & SpatialCorpus-110M & 512 \\
scGPT-spatial & figshare 28356068; \texttt{best\_model.pt} & 30M profiles, 821 slides & 512 \\
TERRA-96 & HF \texttt{lotfollahi-lab/TERRA-96M}; \texttt{model\_checkpoint.pt} & HST-Corpus, 96M cells & 384 \\
TERRA-112 & HF \texttt{lotfollahi-lab/TERRA-112M} & HST-Corpus, 112M cells & 384 \\
UCE-4L & GitHub \texttt{snap-stanford/UCE}; Figshare file 42706576,~\texttt{4layer\_model.torch} & CELLxGENE, 36M cells & 1\,280 \\
Novae & HF \texttt{MICS-Lab/novae-human-0} & 30M cells, 18 tissues & 64 \\
SToFM & GitHub \texttt{PharMolix/SToFM}; checkpoint link in the official README & SToCorpus-88M & 256 \\
SToFM-CE & same release; cell-encoder module only & same & 256 \\
AnyGraph & released code and weights~\citep{xia2024anygraph} & graph foundation model, zero-shot & not stated \\
\addlinespace[2pt]
scVI & \texttt{scvi-tools} 1.3.3 & fitted on evaluation cohort & 30 \\
BANKSY & \texttt{prabhakarlab/}\allowbreak\texttt{Banksy\_py} & fitted per section & 1\,425--54\,090 \\
CellCharter & \texttt{cellcharter} 0.3.7 & fitted per section & 40 \\
\bottomrule
\end{tabularx}
\end{table}

The comparators are Nicheformer~\citep{nicheformer2025}, scGPT-spatial~\citep{scgptspatial2025}, TERRA~\citep{terra2026}, UCE~\citep{uce2026}, Novae~\citep{novae2025}, SToFM~\citep{stofm2025}, AnyGraph~\citep{xia2024anygraph}, scVI~\citep{lopez2018}, BANKSY~\citep{banksy2024} and CellCharter~\citep{cellcharter2024}. We use each model's released inference path and its own readout. Nicheformer uses the mean over the 1,497
last-layer token slots, scGPT-spatial uses the released gene-mean readout, UCE uses the released four-layer
checkpoint, and Novae uses the cell-neighborhood representation without its prototype head. AnyGraph, a zero-shot graph foundation model, is evaluated with the same probe on the benchmark's cell graphs with its own heads. scVI was fitted without task labels on the evaluation cells of each cohort. On HEST-1k, section was used as
the batch key and donor as a categorical covariate, with 7 training epochs. BANKSY concatenates a cell's
expression with its neighborhood mean and an azimuthal Gabor filter. On the 18,030-gene meningioma panel this
gives 54,090 columns. BANKSY and CellCharter were fitted inside each evaluation section and cannot cross a fold~boundary.

\subsection{Representation construction}
\label{app:encoding}

\rwpara{Laminar fields.} For all tasks except gene imputation, each section is encoded once with the frozen
online encoder using the windowed inference of Appendix~\ref{app:inference}. Gene imputation is the exception.
Each of its five sections is re-encoded after that section's held-out genes have been removed from the input.

\rwpara{Laminar and cell-level comparators.} A cell is the set of transcripts carrying one vendor cell
identifier. Laminar represents each cell by the regional embedding $\Phi(c)$ of its transcripts,
Eq.~\eqref{eq:m-readout}. Cells with fewer than three encoded transcripts are dropped. Laminar represents each task unit by its regional embedding $\Phi$ (Eq.~\ref{eq:regional-direction}). The stored transcript sums of the unit's cells are added and normalized once. The unit is the labeled cell for cell type, gene imputation and pathology region. For breast niche it is the $64\um$ niche around the labeled cell, formed by every encoded cell whose centroid lies within $32\um$ of it. This is the scale of the label, since a CAMEO-Breast niche is a $59\um$ box whose cells all inherit its class. For region composition the unit is the surrounding ring, and for WHO grade and methylation subclass it is the core. The cell-level comparison methods produce no transcript vectors to sum. They use the labeled cell's vector on the four tasks scored per cell and, on region composition and the tissue cores, the unweighted mean of the included
$\ell_2$-normalized cell vectors, with no second normalization. Region composition applies this rule to cells in
the surrounding ring defined in Appendix~\ref{app:tasks}. Segmentation enters Laminar only through this
evaluation readout and never through the encoder. Appendix~\ref{app:readout-controls} scores Laminar with the comparators' cell pooling and with a sum over every encoded transcript of the unit.

\subsection{Probe}
\label{app:probe}

Every method, baseline and control is scored with the same probe,
\begin{equation}
h(x)=W_2\,\mathrm{GELU}\bigl(W_1(x-\mu_{\rm tr})/\sigma_{\rm tr}+b_1\bigr)+b_2,\qquad W_1\in\mathbb R^{256\times d},
\label{eq:app-probe}
\end{equation}
where $\mu_{\rm tr}$ and $\sigma_{\rm tr}$ are the per-dimension mean and standard deviation of the training
fold, with $\sigma_{\rm tr}$ clipped below at $10^{-6}$ and frozen during fitting. Weights and biases start from
the uniform draw on $(-1/\sqrt{\text{fan-in}},\,1/\sqrt{\text{fan-in}})$ that PyTorch uses for linear layers. The
probe is trained for 2,000 steps with AdamW~\citep{loshchilov2019adamw} at learning rate $10^{-3}$ and weight
decay $10^{-4}$, a cosine schedule to zero, and gradient clipping at norm 1. It uses no dropout, no validation
split and no early stopping. Each step draws a batch with replacement from the training fold. The batch size
$B=\min(1024,\min_f n^{\rm tr}_f)$ is shared by all folds of a task, so every fold receives the same number of
gradient samples. For efficiency, folds of a task are fit in one batched module with a leading fold dimension. Parameters are
not shared across folds. Every fold is fit from three initializations with head seeds 0, 1, and 2.

Two further probes serve as controls in Appendices~\ref{app:benchmark-stats} and~\ref{app:global-test}. The linear probe~\citep{alain2017} is a single linear layer trained with the optimizer, step budget, batch size, class weights and loss of the probe above. The early-stopped MLP probe is the probe above with early stopping on held-out sections. For fold $f$, the sections of the next fold form a validation set that is scored every 100 steps, training stops after five scores without improvement, and the best-scoring state is used.

Classification uses cross-entropy with the class weights
\begin{equation}
w_c=\frac{n^{\rm tr}}{|\mathcal C^{\rm tr}|\,n^{\rm tr}_c}\quad\text{for }c\in\mathcal C^{\rm tr},\qquad w_c=0\ \text{otherwise},
\label{eq:app-cw}
\end{equation}
where $n^{\rm tr}_c$ counts the training units of class $c$, $n^{\rm tr}$ all training units, and
$\mathcal C^{\rm tr}$ the classes present in the training fold. The predicted class of a held-out unit is the
argmax of the softmax restricted to the scorable classes of its fold (Appendix~\ref{app:folds}), so prediction and
truth range over the same class set.

Regression targets are compositions. A unit $u$ with counts $c_{ug}$ over the genes $\mathcal G_u$ observed for
it has target $t_{ug}=c_{ug}/\sum_{g'\in\mathcal G_u}c_{ug'}$. The loss is the squared error averaged over the
scored (unit, gene) entries. For gene imputation these are the entries of genes hidden from the encoder for that
unit (Appendix~\ref{app:tasks}).

Inputs wider than 4,096 dimensions, which occur only for BANKSY and the raw-count baseline, first pass through
a fixed sparse Achlioptas projection to 4,096 dimensions~\citep{achlioptas2003database}. Projection entries are
$\sqrt3$, 0, and $-\sqrt3$ with probabilities $1/6$, $2/3$, and $1/6$, scaled by $1/\sqrt{4096}$. The random
seed is the input width, and the projection is independent of data, labels, and folds.

\subsection{Section-level folds and scorable classes}
\label{app:folds}

All splits hold out entire tissue sections, or entire slides for the meningioma microarray. They are therefore
section-disjoint rather than generally donor-disjoint. The breast-niche task is the clearest exception to a
specimen-level interpretation because its four sections come from one tissue block. For cell type, pathology region, region composition, and breast niche, 33\%, 42\%, 37\%, and 100\% of held-out section evaluations, respectively, have a donor represented in the corresponding training fold. Gene imputation uses five sections from five donors. For meningioma, 263 of 265 donors occur on only one slide, so holding out slides nearly separates patients.

When the requested number of folds is at least the number of sections, leave-one-section-out folds are used.
Otherwise, sections are assigned to folds while balancing the class distribution
\begin{equation}
\min \sum_{c}\operatorname{sd}_f\!\left(\frac{n_{c,f}}{n_c}\right),
\label{eq:app-foldcost}
\end{equation}
where $n_{c,f}$ is the number of units of class $c$ assigned to fold $f$ and $n_c$ is its total count.

For classification, a class is \emph{scorable} in fold $f$ if it contains at least 20 training units and at
least 5 held-out units. A fold is scored only when at least two classes are scorable. These thresholds avoid
class-balanced scores supported by essentially no examples on either side of the split. For the cell-type task,
two deterministic balanced 20-fold partitions are evaluated, giving 40 held-out fold evaluations. Pathology
region and region composition use 20 section-held-out evaluations, breast niche uses four, and gene imputation
uses five. WHO grade uses 11 slide-held-out folds. Methylation subclass has 10 scored
folds because one slide fold contains fewer than two scorable classes. Table~\ref{tab:tasks} summarizes the
resulting counts.

\subsection{Metrics and aggregation}
\label{app:metrics}

Metrics are computed separately in each held-out fold after restricting classification to the fold's scorable
class set $\mathcal C_f$. Classification tasks are imbalanced and the number of scorable classes can differ
between folds, so the primary score is chance-corrected balanced accuracy (the ``adjusted'' balanced accuracy
implemented by scikit-learn). Let
$C\in\mathbb N^{K\times K}$ be the confusion matrix for $K=|\mathcal C_f|$ classes, with rows denoting true
classes and columns predictions. For class $c$, recall and precision are
\begin{equation}
R_c=\frac{C_{cc}}{\sum_j C_{cj}},\qquad
P_c=\frac{C_{cc}}{\sum_i C_{ic}},
\end{equation}
with $F1_c=2P_cR_c/(P_c+R_c)$ when $P_c+R_c>0$. Balanced accuracy and its chance-corrected form are
\begin{equation}
\mathrm{BA}_f=\frac1K\sum_{c=1}^{K}R_c,\qquad
\mathrm{BA}^{\rm adj}_f=\frac{\mathrm{BA}_f-1/K}{1-1/K}.
\label{eq:app-adj}
\end{equation}
Uniform random guessing has expectation $0$ on this scale and perfect classification has value $1$. We also
report unadjusted balanced accuracy, macro F1
$\frac1K\sum_cF1_c$, ordinary accuracy $\sum_cC_{cc}/\sum_{ij}C_{ij}$, and the multiclass Matthews
correlation coefficient
\begin{equation}
\mathrm{MCC}
=\frac{cs-\sum_k p_kt_k}
{\sqrt{\left(s^2-\sum_kp_k^2\right)\left(s^2-\sum_kt_k^2\right)}},
\end{equation}
where $c=\sum_kC_{kk}$, $s=\sum_{ij}C_{ij}$, $t_k=\sum_jC_{kj}$, and $p_k=\sum_iC_{ik}$.
For probabilistic predictions we also report one-vs-rest average precision (AP). For class $c$,
$\mathrm{AP}_c=\sum_n(R_{c,n}-R_{c,n-1})P_{c,n}$ over successive score thresholds. Macro AP is
$K^{-1}\sum_c\mathrm{AP}_c$, while micro AP pools all held-out $(u,c)$ pairs before computing the same
quantity. Classification metrics use scikit-learn 1.9.1 (%
\texttt{balanced\_accuracy\_score(adjusted=True)}, \texttt{f1\_score(average="macro")},
\texttt{accuracy\_score}, \texttt{matthews\_corrcoef}, and
\texttt{average\_precision\_score}).

For composition regression, negative predictions are clipped and each prediction is renormalized,
\begin{equation}
p_{ug}=\frac{\max(\hat y_{ug},0)}{\sum_{g'}\max(\hat y_{ug'},0)}.
\end{equation}
The primary metric is the per-unit profile cosine
\begin{equation}
\operatorname{cos}_u=
\frac{\langle p_u,t_u\rangle}{\|p_u\|_2\|t_u\|_2},
\end{equation}
because the targets are nonnegative compositions and the evaluation concerns relative profile shape rather
than total mass. Within each fold, the primary regression statistic is the median $\operatorname{cos}_u$ over
held-out units. We also report per-unit Spearman correlation,
$\mathrm{RMSE}_u=[G^{-1}\sum_g(p_{ug}-t_{ug})^2]^{1/2}$, and
\begin{equation}
R^2_u=1-\frac{\sum_g(p_{ug}-t_{ug})^2}
{\sum_g(t_{ug}-\bar t^{\,\rm tr}_g)^2},
\label{eq:app-r2}
\end{equation}
where $\bar t^{\,\rm tr}$ is the training-fold mean composition. The analogous Pearson correlation, Spearman
correlation, RMSE, and $R^2$ are also computed per gene across held-out units. Genes with zero held-out
variance are omitted from correlation summaries. Correlations use SciPy 1.18.1 and RMSE uses scikit-learn 1.9.1. The out-of-sample $R^2$ in
Eq.~\eqref{eq:app-r2} is computed directly because its denominator is centered at the training-fold mean rather
than the held-out mean.

Each probe is fitted from three initialization seeds. Within a fold, metric values are averaged across the
three seeds. Across folds we report the median, which limits the influence of a single atypical tissue section,
together with the sample standard deviation across fold estimates, using denominator $n_f-1$ for $n_f$ scored
folds, as a descriptive measure of between-section heterogeneity. The evaluation output additionally stores the interquartile range, minimum, maximum, every
per-fold value, and every secondary metric above. Fold standard deviation is not interpreted as a standard
error because training sets overlap across folds. Mean rank is computed across the seven primary task columns,
with ties assigned their average rank. Lower mean rank is better.

\rwpara{Elo.} For each task and each pair of methods, every held-out fold scored for both methods is one game, won by the method with the higher fold score, and a tie counts as half a win for each. The games of a pair on one task have a total weight of one. On gene imputation and region composition, and for AnyGraph on every task, each pair plays one game on the task medians. A Bradley--Terry model~\citep{bradley1952} is fitted to all games with 0.05 pseudo-games per pair, and its strengths $\pi$ are expressed on the Elo scale~\citep{elo1978} as $1500+400\log_{10}(\pi_m/\pi_{\rm raw})$, which places raw counts at 1500.

\rwpara{Statistical tests.} All tests are two-sided and paired over held-out folds. On a task, two methods, or an ablation and its control, are compared by a Wilcoxon signed-rank test~\citep{wilcoxon1945}. Gene imputation and breast niche have only five and four folds and use a paired $t$ test. The size of a difference is reported as the Hodges--Lehmann shift~\citep{hodges1963}, the median of all pairwise averages of the paired fold differences. Across tasks, Laminar is compared with another method by the permutation test of Appendix~\ref{app:global-test}, and an ablation with its control by the Stouffer $Z$ of Appendix~\ref{app:ablation-reading}. Whenever several comparisons are made together, for example the 13 comparators on a task or the ten ablations, their $p$ values are adjusted by the Benjamini--Hochberg procedure~\citep{benjamini1995controlling}, and a result is called significant when its adjusted $p<.05$.

\subsection{Controls and baselines}
\label{app:controls}

Raw counts are library-size normalized to the median library size and log-transformed. On the tissue-core tasks they are summed over each core before normalization, so this baseline is itself a pooled readout. PCA-64 fits 64
components on the training fold and applies the fitted transform to the held-out fold. A label-permuted control fits each method's own features to labels permuted within
folds, with one initialization. Units whose features are not finite are dropped and counted. A method losing more
than 15\% of a task's units, or 5\% for gene imputation, is not scored on that task.

\subsection{Compute for encoding and scoring}
\label{app:eval-compute}

Encoding is performed independently by tissue section on a single GPU. For the 59 HEST-1k cell-typing
sections, Laminar encodes $1.75\times10^9$ transcripts in 12.92\,h of aggregate section wall time
(37,707 transcripts/s), and the median peak GPU allocation is 11.1\,GB. Probe fitting is inexpensive relative to
encoding. Across method--task pairs, wall time ranges from 63\,s to 7,831\,s. Table~\ref{tab:encode-compute}
summarizes the measured cohort-level~costs.

\begin{table}[!htbp]
\centering
\caption{\textbf{Measured Laminar encoding cost.} Dashes mark quantities not required for the reported throughput comparison.}
\label{tab:encode-compute}
\supptablefont\setlength{\tabcolsep}{4pt}
\begin{tabularx}{\linewidth}{@{}l J l r r@{}}
\toprule
Cohort & Encoded data & GPU & Wall time & Tx/s \\
\midrule
HEST-1k & 23 sections & A100 40\,GB & -- & 23\,280 \\
HEST-1k & 36 sections & L40S 45\,GB & -- & 43\,036 \\
HEST-1k, total & 59 sections; $1.75\times10^9$ transcripts & mixed & 12.92\,h & 37\,707 \\
Meningioma microarray & 11 slides & -- & 26--46\,min/slide & -- \\
Breast block & 4 sections & -- & 15\,min/section & -- \\
\bottomrule
\end{tabularx}
\end{table}

\subsection{Code, software, and data handling}
\label{app:software}

Training, encoding, and probe fitting use Python 3.10, PyTorch 2.5.1 with CUDA 12.1, and PyTorch Geometric
2.6.1. Classification metrics use scikit-learn 1.9.1
(\url{https://scikit-learn.org/stable/}), and correlation metrics use SciPy 1.18.1
(\url{https://docs.scipy.org/doc/scipy/}). Variational baselines use \texttt{scvi-tools} 1.3.3 and
CellCharter uses version 0.3.7.

Public transcript tables are resolved from NCBI GEO, the EBI BioImage Archive, Zenodo, figshare, and the 10x
Genomics dataset catalogue. When a repository provides both CSV and Parquet representations, the compact
molecule-level table is used. Archive members are retrieved directly when possible and checked against the
repository-provided byte count or archive checksum. Gene symbols are harmonized to approved HGNC symbols~\citep{seal2023hgnc} using
the HGNC alias and previous-symbol tables. Ambiguous aliases map to an unknown token. Three non-biological rows
(padding, mask, unknown) complete the $G=45\,104$ lookup table. Preprocessed sections are stored as
memory-mapped coordinate/gene arrays indexed by a coarse spatial grid for crop retrieval. These storage and
retrieval choices do not change the model input, which remains only $(p_i,g_i)$.

Public comparator artifacts are taken from the sources in Table~\ref{tab:comparators}. Nicheformer is loaded
from \texttt{theislab/Nicheformer} on Hugging Face, scGPT-spatial uses Figshare record 28356068
(\texttt{best\_model.pt}), TERRA uses the released Hugging Face bundles, UCE uses the four-layer checkpoint from
\texttt{snap-stanford/UCE} (Figshare file 42706576), and Novae uses \texttt{MICS-Lab/novae-human-0}. For SToFM
we use the two-module checkpoint (cell encoder and SE(2)-Transformer) linked from the official
\texttt{PharMolix/SToFM} README, and \texttt{get\_embeddings.py} defines the released loading path for both modules.
Each benchmark output stores the task definition, probe configuration, scoring configuration, and per-fold
metric values used to produce the~tables.

\section{Ablations}
\label{app:ablations}

\subsection[Protocol]{Protocol}
\label{app:ablation-protocol}

Each ablation changes one component of the reported model and is trained from scratch on the full public corpus with the recipe of Table~\ref{tab:recipe}. Its control is trained in exactly the same way, with the same seed (the control of the flat ViT also leaves out the one head that the flat ViT lacks, Table~\ref{tab:ablation-arms}). All models are evaluated at 10k steps with the probe, folds and metrics of Appendix~\ref{app:evaluation-details}, on all seven tasks (Table~\ref{tab:ablation-arms}). Three ablations (no hierarchy readout, graph only and no field-composition loss) were run with two seeds, and we report the mean over the two pairs of ablation and control.

\begin{table}[h]
\centering
\caption{\textbf{Ablations.} Each ablation applies the stated intervention to the reported model and is compared with a matched control (Appendix~\ref{app:ablation-protocol}). The ablations are listed in the order of the rows of Figure~\ref{fig:summary}a.}\label{tab:ablation-arms}
\supptablefont
\begin{tabularx}{\linewidth}{@{}l J@{}}
\toprule
Ablation & Intervention \\
\midrule
no hierarchy readout & transcripts read the molecular graph only, and the hierarchy is kept and trained by the prediction~branch \\
graph only, no hierarchy & the molecular graph is kept, the readout is $W_ru_i$, and the quadtree is neither read nor~supervised \\
flat ViT, no hierarchy & $128\um$ patches with four levels and full self-attention over all patch tokens at every level~\citep{dosovitskiy2021vit}, one register token~\citep{darcet2024registers}, no neighborhood attention, the molecular graph kept, compared with
the model without the head for the enclosing relative abundances, which it also lacks \\
tile tokens, no transcript readout & each transcript receives $W_o$ applied to the layer-normalized mean of the $K$ tokens of its $16\um$ tile $a_i^{(0)}$, so all transcripts of a tile share one embedding \\
gene identity only, no tissue context & per-transcript linear layers replace GATv2 and the readout is $W_ru_i$, so $z_i$ is a function
of gene identity alone \\
frozen random gene table & the gene embedding table is drawn at random and never updated \\
genes shuffled & gene labels are permuted among the transcripts of each training crop, which keeps positions and crop composition
and removes the spatial arrangement of genes \\
no field-composition loss & $\lambda_{\rm field}=0$ \\
no abundance heads & $\lambda_{\rm counts}=\lambda_{\rm ctx}=0$, so neither loss that predicts relative transcript abundances is used \\
no isotropy term & $\lambda_{\rm iso}=0$ \\
\bottomrule
\end{tabularx}
\end{table}

\subsection[Testing]{Testing}
\label{app:ablation-reading}

For each ablation and task, we pair the fold scores of the ablation with those of its control and test the difference as in Appendix~\ref{app:metrics}. Cell type has two fold partitions, which are combined by an intersection-union test~\citep{berger1982}, that is, by taking the larger of the two $p$ values. A change on a single task is called significant when its adjusted $p<.05$ and it is larger than the difference between two controls that differ only in their seed. These changes carry an asterisk in Figure~\ref{fig:summary}a. For the three ablations with two seed pairs, the test uses the pooled folds.

To summarize an ablation over the seven tasks, we combine its task tests into one Stouffer $Z$~\citep{stouffer1949}. The two-sided $p$ value of task $t$ becomes a signed normal score $z_t=\operatorname{sign}(\Delta_t)\,\Phi^{-1}(1-p_t/2)$, where $\Delta_t$ is the shift on that task and $\Phi$ the standard normal distribution function, and $Z=\sum_t w_t z_t/(\sum_t w_t^2)^{1/2}$, where $w_t$ is the square root of the number of paired folds. The $p$ value of $Z$ is adjusted over the ten ablations. The combined change is called significant when its adjusted $p<.05$ and $|Z|$ exceeds its value between two controls with different seeds (1.96). All ten ablations lower the combined score, and each significantly lowers at least one task (Figure~\ref{fig:summary}).

Two ablations were repeated with further seeds, which Figure~\ref{fig:summary} does not include. Pooled over three seed pairs, graph only lowers pathology region by .022 (16 of 20 folds lower, adjusted $p=.012$), and it is lower in each pair. With donors held out it is lower by .021 (13 of 15 folds). In the third pair it also lowers region composition by .025 on all 20 folds. Pooled over two seed pairs, gene identity only lowers pathology region by .044 (18 of 20 folds lower, adjusted $p=1.9\times10^{-5}$). Appendix~\ref{app:shuffle} tests the role of gene positions in the frozen reported model.

The losses hold with longer training. At 18k steps under the same protocol, the combined seven-task score is significantly lower without the abundance heads and with genes shuffled ($Z=-3.49$ and $-2.98$, adjusted $p=.002$ and $.006$), with WHO grade lower by .180 and .179. The cell-type loss with tile tokens ($-.109$) and the pathology-region loss with gene identity only ($-.042$, adjusted $p=.001$) persist as well.

\section[Readout controls]{Readout controls}
\label{app:readout-controls}

\rwpara{Cell pooling.} The comparators produce one embedding per cell. They use it directly on the four tasks scored per cell and average the cell embeddings of the unit on region composition and the tissue cores (Appendix~\ref{app:encoding}). To separate the field from the way it is read, we also score Laminar under the same protocol. Each cell is read from the field, and the cell vectors are aggregated as for the comparators. With $\mathcal C_U$ the cells the comparators use for a task unit $U$,
\begin{equation}
\bar\Phi(U)=\frac{1}{|\mathcal C_U|}\sum_{c\in\mathcal C_U}\Phi(c).
\label{eq:cell-pooled}
\end{equation}
We call this cell-pooled Laminar. On the tasks scored per cell it equals Laminar, except on breast niche, where it reads the labeled cell and Laminar reads the $64\um$ niche. Laminar has the higher median on the four tasks where the two differ, .897 against .891 on region composition, .708 against .706 on breast niche, .454 against .421 on WHO grade and .541 against .501 on methylation subclass.

Table~\ref{tab:cellpooled} ranks cell-pooled Laminar in place of Laminar among the 14 other methods of Table~\ref{tab:results}. It has the best mean rank of the 15 methods (2.86 against 5.43 for scGPT-spatial) and the highest Elo (1647 against 1630). In the combined test of Appendix~\ref{app:global-test} it is significantly above 12 of the 13 comparators, all but scGPT-spatial, and no comparator is significantly above it. It also keeps the best mean rank under the linear probe (4.57) and the early-stopped MLP probe (3.57), with donors held out (3.86 against 4.86) and without region composition (3.17). The ablations and the other architectures give the same picture under cell pooling. All ten ablations lower the combined seven-task score, and at 30k steps the cell-pooled Laminar control has the highest Elo of the four architectures of Appendix~\ref{app:backbones} (1690 against 1672 for PTv3), with all four rated above every published method. The same field therefore ranks first when it is pooled like a cell model, so the standing in Table~\ref{tab:results} does not come from the readout alone.

\begin{table}[tbp]
\centering
\caption{\textbf{Benchmark with cell-pooled Laminar.} Layout as in Table~\ref{tab:results}. Entries are the median over held-out folds $\pm$ the SD of fold scores. Cell-pooled Laminar (Eq.~\ref{eq:cell-pooled}) is ranked in place of Laminar among the 14 other methods, with its rank as a superscript and its Elo fitted in that ranking.}\label{tab:cellpooled}
\begingroup\scriptsize\setlength{\tabcolsep}{2.35pt}\renewcommand{\arraystretch}{1.0}\definecolor{rankfirst}{HTML}{8FB9FF}\definecolor{ranksecond}{HTML}{C7DCFF}\definecolor{rankthird}{HTML}{E6EEFF}\definecolor{lam}{HTML}{0072B2}\definecolor{catlav}{HTML}{EEEBF8}\definecolor{catsand}{HTML}{FBF4E6}\definecolor{catgrey}{HTML}{F0F0F2}
\resizebox{\linewidth}{!}{\begin{tabular}{@{}ll@{\hspace{5pt}}ccccccc@{\hspace{7pt}}c@{\hspace{5pt}}c}
\toprule
 &  & HEST-1k, 13 organs & \multicolumn{3}{c}{lung fibrosis} & breast cancer & \multicolumn{2}{c}{meningioma TMA} &  &  \\
\addlinespace[-1pt]
 &  & {\tiny\color{black!62}59 sections} & \multicolumn{3}{c}{{\tiny\color{black!62}20 sections}} & {\tiny\color{black!62}4 sections} & \multicolumn{2}{c}{{\tiny\color{black!62}11 slides}} &  &  \\
\cmidrule(lr){3-3}\cmidrule(lr){4-6}\cmidrule(lr){7-7}\cmidrule(lr){8-9}
\textbf{method} & \textbf{unit} & \textbf{cell} & \textbf{gene} & \textbf{pathology} & \textbf{region} & \textbf{breast} & \textbf{WHO} & \textbf{methylation} & \textbf{mean} & \textbf{Elo} \\
\addlinespace[-1pt]
 &  & \textbf{type} & \textbf{imputation} & \textbf{region} & \textbf{composition} & \textbf{niche} & \textbf{grade} & \textbf{subclass} & \textbf{rank {\tiny\color{black!62}$\downarrow$}} & {\tiny\color{black!62}$\uparrow$} \\
\midrule
\multicolumn{11}{@{}l}{\textit{pretrained on a tissue embedding field}}\\
\textcolor{lam}{\textbf{Cell-pooled Laminar}} & transcript & \cellcolor{ranksecond}\textbf{.701}\textsuperscript{2}{\tiny\color{black!62}$\pm$.09} & \cellcolor{rankthird}\textbf{.684}\textsuperscript{3}{\tiny\color{black!62}$\pm$.08} & \cellcolor{ranksecond}\textbf{.405}\textsuperscript{2}{\tiny\color{black!62}$\pm$.21} & \cellcolor{rankfirst}\textbf{.891}\textsuperscript{1}{\tiny\color{black!62}$\pm$.03} & \cellcolor{rankthird}\textbf{.706}\textsuperscript{3}{\tiny\color{black!62}$\pm$.22} & \cellcolor{rankthird}\textbf{.421}\textsuperscript{3}{\tiny\color{black!62}$\pm$.22} & .501\textsuperscript{6}{\tiny\color{black!62}$\pm$.24} & \cellcolor{rankfirst}\textbf{2.86}\textsuperscript{1} & \cellcolor{rankfirst}\textbf{1647}\textsuperscript{1} \\
\multicolumn{11}{@{}l}{\textit{pretrained on cells}}\\
scGPT-spatial & \textcolor{black!62}{cell} & \cellcolor{rankfirst}\textbf{.733}{\tiny\color{black!62}$\pm$.09} & \cellcolor{rankfirst}\textbf{.721}{\tiny\color{black!62}$\pm$.07} & .369{\tiny\color{black!62}$\pm$.20} & .824{\tiny\color{black!62}$\pm$.08} & .696{\tiny\color{black!62}$\pm$.19} & .314{\tiny\color{black!62}$\pm$.22} & .431{\tiny\color{black!62}$\pm$.23} & \cellcolor{ranksecond}\textbf{5.43} & \cellcolor{ranksecond}\textbf{1630} \\
SToFM-CE & \textcolor{black!62}{cell} & .697{\tiny\color{black!62}$\pm$.09} & .669{\tiny\color{black!62}$\pm$.09} & .392{\tiny\color{black!62}$\pm$.19} & .821{\tiny\color{black!62}$\pm$.06} & .566{\tiny\color{black!62}$\pm$.18} & .193{\tiny\color{black!62}$\pm$.16} & .477{\tiny\color{black!62}$\pm$.22} & 7.14 & 1508 \\
Nicheformer & \textcolor{black!62}{cell} & .688{\tiny\color{black!62}$\pm$.08} & .664{\tiny\color{black!62}$\pm$.08} & .373{\tiny\color{black!62}$\pm$.19} & .811{\tiny\color{black!62}$\pm$.05} & .660{\tiny\color{black!62}$\pm$.21} & .133{\tiny\color{black!62}$\pm$.20} & .507{\tiny\color{black!62}$\pm$.21} & 7.93 & 1514 \\
UCE-4L & \textcolor{black!62}{cell} & .694{\tiny\color{black!62}$\pm$.09} & \cellcolor{ranksecond}\textbf{.686}{\tiny\color{black!62}$\pm$.07} & .350{\tiny\color{black!62}$\pm$.19} & .802{\tiny\color{black!62}$\pm$.05} & .609{\tiny\color{black!62}$\pm$.19} & .308{\tiny\color{black!62}$\pm$.22} & .391{\tiny\color{black!62}$\pm$.20} & 8.43 & 1486 \\
\multicolumn{11}{@{}l}{\textit{pretrained on cell neighborhoods}}\\
TERRA-96 & \textcolor{black!62}{cell + neighbors} & .679{\tiny\color{black!62}$\pm$.11} & .632{\tiny\color{black!62}$\pm$.08} & .343{\tiny\color{black!62}$\pm$.21} & .810{\tiny\color{black!62}$\pm$.06} & \cellcolor{ranksecond}\textbf{.729}{\tiny\color{black!62}$\pm$.29} & .248{\tiny\color{black!62}$\pm$.21} & .438{\tiny\color{black!62}$\pm$.23} & 8.00 & 1508 \\
TERRA-112 & \textcolor{black!62}{cell + neighbors} & .677{\tiny\color{black!62}$\pm$.10} & .606{\tiny\color{black!62}$\pm$.08} & .384{\tiny\color{black!62}$\pm$.21} & \cellcolor{rankthird}\textbf{.834}{\tiny\color{black!62}$\pm$.05} & .703{\tiny\color{black!62}$\pm$.23} & .128{\tiny\color{black!62}$\pm$.27} & .460{\tiny\color{black!62}$\pm$.23} & 8.07 & \cellcolor{rankthird}\textbf{1525} \\
Novae & \textcolor{black!62}{cell graph} & .373{\tiny\color{black!62}$\pm$.08} & .611{\tiny\color{black!62}$\pm$.09} & .305{\tiny\color{black!62}$\pm$.22} & \cellcolor{ranksecond}\textbf{.862}{\tiny\color{black!62}$\pm$.04} & \cellcolor{rankfirst}\textbf{.794}{\tiny\color{black!62}$\pm$.13} & .154{\tiny\color{black!62}$\pm$.24} & .460{\tiny\color{black!62}$\pm$.15} & 8.79 & 1472 \\
SToFM & \textcolor{black!62}{cell + context} & .640{\tiny\color{black!62}$\pm$.10} & .658{\tiny\color{black!62}$\pm$.09} & .316{\tiny\color{black!62}$\pm$.22} & .801{\tiny\color{black!62}$\pm$.04} & .542{\tiny\color{black!62}$\pm$.19} & .194{\tiny\color{black!62}$\pm$.14} & .471{\tiny\color{black!62}$\pm$.22} & 10.43 & 1433 \\
\multicolumn{11}{@{}l}{\textit{graph foundation model, zero-shot}}\\
AnyGraph & \textcolor{black!62}{graph} & .390{\tiny\color{black!62}$\pm$.10} & .591{\tiny\color{black!62}$\pm$.10} & .320{\tiny\color{black!62}$\pm$.21} & .766{\tiny\color{black!62}$\pm$.06} & .669{\tiny\color{black!62}$\pm$.17} & .350{\tiny\color{black!62}$\pm$.16} & \cellcolor{rankfirst}\textbf{.540}{\tiny\color{black!62}$\pm$.18} & 8.79 & 1443 \\
\multicolumn{11}{@{}l}{\textit{fitted on the evaluation sections}}\\
scVI & \textcolor{black!62}{all cells} & .674{\tiny\color{black!62}$\pm$.09} & .521{\tiny\color{black!62}$\pm$.11} & \cellcolor{rankfirst}\textbf{.432}{\tiny\color{black!62}$\pm$.20} & .779{\tiny\color{black!62}$\pm$.05} & .694{\tiny\color{black!62}$\pm$.13} & .327{\tiny\color{black!62}$\pm$.19} & .518{\tiny\color{black!62}$\pm$.20} & 7.29 & 1474 \\
BANKSY & \textcolor{black!62}{per section} & .688{\tiny\color{black!62}$\pm$.12} & {\color{soft}--} & .299{\tiny\color{black!62}$\pm$.23} & .733{\tiny\color{black!62}$\pm$.05} & .686{\tiny\color{black!62}$\pm$.12} & .239{\tiny\color{black!62}$\pm$.17} & \cellcolor{rankthird}\textbf{.529}{\tiny\color{black!62}$\pm$.21} & 9.25 & 1462 \\
CellCharter & \textcolor{black!62}{per section} & .152{\tiny\color{black!62}$\pm$.07} & .509{\tiny\color{black!62}$\pm$.11} & .105{\tiny\color{black!62}$\pm$.26} & .820{\tiny\color{black!62}$\pm$.05} & .029{\tiny\color{black!62}$\pm$.05} & .165{\tiny\color{black!62}$\pm$.16} & .300{\tiny\color{black!62}$\pm$.19} & 12.86 & 1230 \\
\multicolumn{11}{@{}l}{\textit{no model}}\\
Raw counts & \textcolor{black!62}{none} & \cellcolor{rankthird}\textbf{.698}{\tiny\color{black!62}$\pm$.10} & .208{\tiny\color{black!62}$\pm$.04} & .371{\tiny\color{black!62}$\pm$.19} & .780{\tiny\color{black!62}$\pm$.07} & .663{\tiny\color{black!62}$\pm$.20} & \cellcolor{rankfirst}\textbf{.450}{\tiny\color{black!62}$\pm$.19} & \cellcolor{rankfirst}\textbf{.540}{\tiny\color{black!62}$\pm$.23} & \cellcolor{rankthird}\textbf{6.86} & 1500 \\
Counts PCA-64 & \textcolor{black!62}{none} & \cellcolor{rankthird}\textbf{.698}{\tiny\color{black!62}$\pm$.10} & .208{\tiny\color{black!62}$\pm$.04} & \cellcolor{rankthird}\textbf{.398}{\tiny\color{black!62}$\pm$.19} & .780{\tiny\color{black!62}$\pm$.07} & .665{\tiny\color{black!62}$\pm$.19} & \cellcolor{ranksecond}\textbf{.448}{\tiny\color{black!62}$\pm$.16} & .480{\tiny\color{black!62}$\pm$.20} & 7.07 & 1465 \\
\bottomrule
\end{tabular}}
\endgroup

\end{table}

\rwpara{Regions that cross cell boundaries.} In the benchmark, the embedding of a unit is built from the cells inside it, so transcripts that fall outside any segmented cell are left out. As a check on the four tasks whose units span several cells, we summed every transcript whose position falls inside the unit, whether or not it is assigned to a cell. The scores change by $-.006$ on region composition, $+.002$ on WHO grade and $+.001$ on methylation subclass, none of them significantly ($p\geq.33$), and by $+.004$ on breast niche (mean over four folds). Reading a region by position alone therefore gives the same scores to within .006, without any cell~segmentation.

\section[Benchmark statistics]{Benchmark statistics}
\label{app:benchmark-stats}

\begin{figure}[tbp]
\centering
\includegraphics[width=\linewidth]{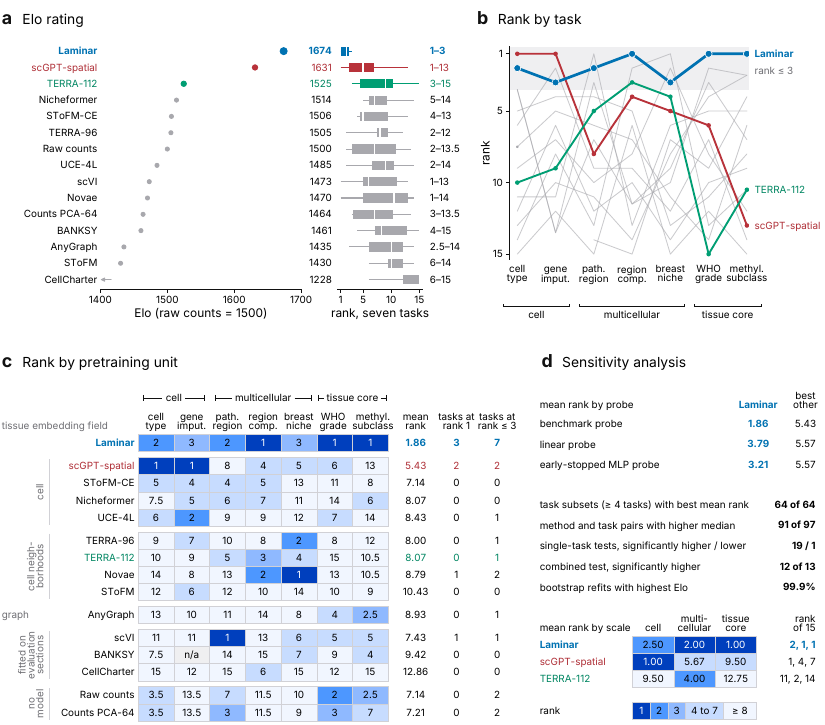}\par
\caption{\textbf{Laminar has the best mean rank across tasks, probes and task subsets.} Laminar is the blue circle, \mbox{scGPT-spatial} red, TERRA-112 green, and other methods gray. \textbf{(a)} Elo fit of the 15 methods.
Arrows mark ratings below 1400. In 2,000 bootstrap refits that resample the folds of each pair and task, Laminar has the highest rating in 99.9\%. AnyGraph contributes one game per method and task. The
adjacent rank distributions show the seven-task range (line), interquartile range (box), median (tick) and numerical range. BANKSY
is evaluated on six tasks. \textbf{(b)} Rank by task. The red line identifies scGPT-spatial, the gray band marks ranks 1 to 3, and the rules under the task names give the scale (the mean rank per scale is in Figure~\ref{fig:benchmark-main}b). \textbf{(c)} Task ranks
grouped by the units used in pretraining. Seven of the eight models pretrained on cells or cell neighborhoods rank best at their pretraining scale and fall to 12th or
lower on another task. This grouping is descriptive. \textbf{(d)} Laminar's mean rank and the best mean rank of another method under the benchmark probe (15 methods) and under the linear and early-stopped MLP probes (14 methods, AnyGraph not ranked). Below are the number of subsets of four or more tasks in which Laminar has the best mean rank, the number of method and task pairs in which its median is higher, the paired tests on the five classification tasks in which it is significantly higher or lower (adjusted within each task, 13 comparisons per task), the comparators it is significantly above in the combined test of Appendix~\ref{app:global-test}, and the share of bootstrap refits in which it has the highest Elo. The last block gives the mean rank at each scale and the rank of that mean among the 15 methods.}\label{fig:benchmark-stats}
\end{figure}

Figure~\ref{fig:benchmark-stats} gives the statistics behind Table~\ref{tab:results}. On a given task, Laminar's median exceeds another method's in 91 of 97 cases (14 other methods on seven tasks, BANKSY on six), and no published method outranks Laminar on more than two tasks. Laminar keeps the best mean rank under a linear probe (3.79) and under an early-stopped MLP probe (3.21). Without region composition, Laminar keeps the best mean rank over the remaining six tasks (2.00 against 5.67 for scGPT-spatial) and the highest Elo.

The paired tests cover 13 comparators. AnyGraph is ranked in Table~\ref{tab:results} and is not part of these tests. With Benjamini--Hochberg correction within each task, Laminar is significantly above six comparators on pathology region (adjusted $p\leq.020$), raw counts among them, and above nine on WHO grade, scGPT-spatial among them. Across the five classification tasks, scGPT-spatial on cell type is the only method significantly above it. On pathology region, the paired shift of Laminar over raw counts is $+.045$ (adjusted $p=.020$), and against scVI, which is fitted on the evaluation sections, it is $-.003$. On WHO grade and methylation subclass Laminar has the highest median of the 15 methods, and no comparator is significantly above it. Appendix~\ref{app:global-test} combines the seven tasks in one test per comparator.

By the three scales of Figure~\ref{fig:benchmark-main}b, Laminar's mean rank is 2.50, 2.00 and 1.00, and scGPT-spatial's is 1.00, 5.67 and 9.50. By these scales Laminar places second, first and first of the 15 methods, and every other method places seventh or lower at one of them. At the multicellular scale Laminar is significantly above scGPT-spatial (adjusted $p<.01$), and no comparator is significantly above it there or on the tissue cores.

\section[Robustness to rotations, reflection and grid shifts]{Robustness to rotations, reflection and grid shifts}
\label{app:robustness}

\begin{figure}[tbp]
\centering
\includegraphics[width=\linewidth]{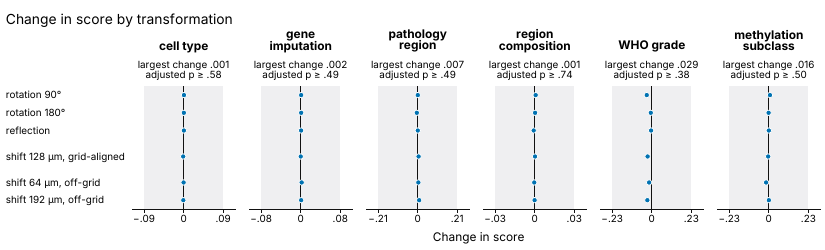}\par
\caption{\textbf{Input rotations, reflection and grid shifts produce no significant change in downstream scores.} Every benchmark
section was re-encoded with the frozen encoder under six pre-registered transformations. Probes were refitted for each encoding. Dots give the change in Laminar's score against the benchmark encoding on six tasks, paired over folds (Hodges--Lehmann shift). The gray band spans one between-fold SD of the scores on either side of zero. Above each panel are the largest change and the smallest adjusted $p$ value of the task's six paired tests. No change is significant (all 36 adjusted $p\geq.38$).}\label{fig:robust}
\end{figure}

We re-encoded every benchmark section with the frozen encoder after each of six transformations of the input (rotations by $90^\circ$ and $180^\circ$, a reflection, and shifts of 64, 128 and $192\um$ against the tile grid) and refitted the probe for each. None of the 36 paired score changes on six tasks is significant (all adjusted $p\geq.38$, adjusted over the six tasks of a transformation, Figure~\ref{fig:robust}). The largest change on a task lies between .001 (cell type, region composition) and .029 (WHO grade), which is 1\% to 13\% of the between-fold SD of that task. Breast niche has only four folds, and no transformation lowers its score.

\needroom{1.3in}%
\section[Donor-held-out evaluation]{Donor-held-out evaluation}
\label{app:donor}

For cell type and pathology region the benchmark also defines folds that hold out whole donors (two partitions of 20 donor-grouped folds for cell type and one fold per donor for pathology region), and every method has scores on them. The two tissue-core tasks already hold out donors, because 263 of 265 donors have all their cores on one slide (Appendix~\ref{app:folds}).

When these donor-held-out folds replace the standard folds of the two tasks, Laminar keeps the best mean rank of the 15 methods (2.86 against 4.86 for scGPT-spatial) and the highest Elo, and in the combined test of Appendix~\ref{app:global-test} it stays significantly above 12 of the 13 comparators. On pathology region Laminar stays in the top three (median .358), behind scVI (.371), which is fitted on the evaluation sections, and TERRA-112 (.366). No method is significantly above it, and it is significantly above SToFM and CellCharter (adjusted $p=.006$ and $p<.001$). On cell type, scGPT-spatial remains the only method significantly above Laminar, as with the standard folds. Graph only still lowers pathology region in 13 of 15 donors (Appendix~\ref{app:ablation-reading}).

\section[Tissue embedding fields with other architectures]{Tissue embedding fields with other architectures}
\label{app:backbones}

\begin{figure}[tbp]
\centering
\includegraphics[width=\linewidth]{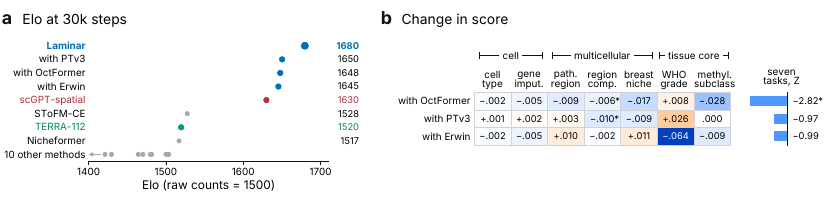}\par
\caption{\textbf{At 30k steps Laminar has the highest Elo of the four architectures.} Laminar, OctFormer, PTv3 and Erwin share the tissue-field objective, input graph, data and 30k-step training budget. \textbf{(a)} Estimated Elo ratings of the four architectures and the 14 other methods of Table~\ref{tab:results} in one fit (the four architectures blue, scGPT-spatial red, TERRA-112 green, the ten lowest-rated methods in one row, and an arrow for a rating below 1400). \textbf{(b)} Paired task-score differences of each replacement minus the Laminar control~(Hodges--Lehmann shift over folds, which can differ from the difference of the medians in Table~\ref{tab:field}), shaded on one scale, blue for a lower score with the replacement and orange for a higher one, with the combined Stouffer $Z$. An asterisk marks a significant difference. This analysis uses checkpoints at the same training step for all architectures.}\label{fig:backbones}
\end{figure}

To test tissue embedding fields independently of our architecture, we replace the neighborhood attention inside the spatial hierarchy with OctFormer~\citep{wang2023octformer}, PTv3~\citep{wu2024ptv3} or Erwin~\citep{zhdanov2025}. The molecular graph, the rest of the hierarchy, the transcript readout, the objectives and the training data are unchanged. The replacement blocks use the authors' implementations, treat $16\um$ tiles as points and match Laminar's parameter count within 3\%. Each model is evaluated after the same 30k training steps as a separately trained Laminar control. All four architectures are rated above every published method by Elo, and the Laminar control has the highest Elo of the four (Table~\ref{tab:field}). Over the seven tasks combined, each replacement scores below the Laminar control, significantly so for OctFormer ($Z=-2.82$, Figure~\ref{fig:backbones}b).

\begin{table}[H]
\centering
\caption{\textbf{OctFormer, PTv3 or Erwin in place of the neighborhood attention of the hierarchy.} The Laminar control and every replacement rank above every published method by Elo. The four architectures are ranked together with the 14 other methods of Table~\ref{tab:results}, and Elo is one fit. Entries, superscripts and shading follow Table~\ref{tab:results}, with ranks among these 18~methods.}\label{tab:field}
\begingroup\scriptsize\setlength{\tabcolsep}{2.35pt}\renewcommand{\arraystretch}{1.0}\definecolor{rankfirst}{HTML}{8FB9FF}\definecolor{ranksecond}{HTML}{C7DCFF}\definecolor{rankthird}{HTML}{E6EEFF}\definecolor{lam}{HTML}{0072B2}\definecolor{catlav}{HTML}{EEEBF8}\definecolor{catsand}{HTML}{FBF4E6}\definecolor{catgrey}{HTML}{F0F0F2}
\resizebox{\linewidth}{!}{\begin{tabular}{@{}lccccccc@{\hspace{7pt}}c}
\toprule
 & \textbf{cell} & \textbf{gene} & \textbf{pathology} & \textbf{region} & \textbf{breast} & \textbf{WHO} & \textbf{methylation} & \textbf{Elo} \\
\addlinespace[-1pt]
 & \textbf{type} & \textbf{imputation} & \textbf{region} & \textbf{composition} & \textbf{niche} & \textbf{grade} & \textbf{subclass} & \textbf{{\tiny\color{soft}$\uparrow$}} \\
\midrule
\Lam{} control & \cellcolor{rankthird}\textbf{.703}\textsuperscript{3}{\tiny\color{soft}$\pm$.09} & .667\textsuperscript{5}{\tiny\color{soft}$\pm$.08} & \cellcolor{rankfirst}\textbf{.432}\textsuperscript{1.5}{\tiny\color{soft}$\pm$.21} & \cellcolor{rankfirst}\textbf{.891}\textsuperscript{1}{\tiny\color{soft}$\pm$.03} & .727\textsuperscript{4}{\tiny\color{soft}$\pm$.21} & .400\textsuperscript{5}{\tiny\color{soft}$\pm$.24} & .525\textsuperscript{6.5}{\tiny\color{soft}$\pm$.28} & \cellcolor{rankfirst}\textbf{1680}\textsuperscript{1} \\
OctFormer & .679\textsuperscript{11.5}{\tiny\color{soft}$\pm$.09} & .667\textsuperscript{5}{\tiny\color{soft}$\pm$.09} & .400\textsuperscript{5}{\tiny\color{soft}$\pm$.21} & \cellcolor{rankthird}\textbf{.886}\textsuperscript{3}{\tiny\color{soft}$\pm$.03} & .707\textsuperscript{6}{\tiny\color{soft}$\pm$.21} & \cellcolor{rankfirst}\textbf{.452}\textsuperscript{1}{\tiny\color{soft}$\pm$.26} & \cellcolor{rankfirst}\textbf{.590}\textsuperscript{1}{\tiny\color{soft}$\pm$.29} & \cellcolor{rankthird}\textbf{1648}\textsuperscript{3} \\
PTv3 & \cellcolor{ranksecond}\textbf{.706}\textsuperscript{2}{\tiny\color{soft}$\pm$.09} & .667\textsuperscript{5}{\tiny\color{soft}$\pm$.08} & \cellcolor{rankthird}\textbf{.424}\textsuperscript{3.5}{\tiny\color{soft}$\pm$.21} & .878\textsuperscript{4}{\tiny\color{soft}$\pm$.03} & .716\textsuperscript{5}{\tiny\color{soft}$\pm$.20} & .417\textsuperscript{4}{\tiny\color{soft}$\pm$.28} & \cellcolor{ranksecond}\textbf{.559}\textsuperscript{2}{\tiny\color{soft}$\pm$.28} & \cellcolor{ranksecond}\textbf{1650}\textsuperscript{2} \\
Erwin & .681\textsuperscript{10}{\tiny\color{soft}$\pm$.09} & .666\textsuperscript{7}{\tiny\color{soft}$\pm$.08} & \cellcolor{rankthird}\textbf{.424}\textsuperscript{3.5}{\tiny\color{soft}$\pm$.21} & \cellcolor{ranksecond}\textbf{.889}\textsuperscript{2}{\tiny\color{soft}$\pm$.03} & \cellcolor{ranksecond}\textbf{.757}\textsuperscript{2}{\tiny\color{soft}$\pm$.22} & .383\textsuperscript{6}{\tiny\color{soft}$\pm$.35} & .525\textsuperscript{6.5}{\tiny\color{soft}$\pm$.28} & 1645\textsuperscript{4} \\
scGPT-spatial, highest-ranked published method & \cellcolor{rankfirst}\textbf{.733}\textsuperscript{1}{\tiny\color{soft}$\pm$.09} & \cellcolor{rankfirst}\textbf{.721}\textsuperscript{1}{\tiny\color{soft}$\pm$.07} & .369\textsuperscript{11}{\tiny\color{soft}$\pm$.20} & .824\textsuperscript{7}{\tiny\color{soft}$\pm$.08} & .696\textsuperscript{8}{\tiny\color{soft}$\pm$.19} & .314\textsuperscript{9}{\tiny\color{soft}$\pm$.22} & .431\textsuperscript{16}{\tiny\color{soft}$\pm$.23} & 1630\textsuperscript{5} \\
\bottomrule
\end{tabular}}
\endgroup

\end{table}

\section[Pretraining data and the benchmark standing]{Pretraining data and the benchmark standing}
\label{app:data}

To see how the standing depends on the amount of pretraining, we scored nine checkpoints of four control runs of the recipe of Table~\ref{tab:recipe}. Each run was trained from scratch on the public corpus of Appendix~\ref{app:corpus}, with two seeds on each of two GPU types, and its checkpoints stop at 6k, 10k, 18k, 30k and 60k steps, that is, after .07 to .67 passes over the corpus. Each checkpoint is ranked in place of Laminar among the 13 comparators of Table~\ref{tab:results} other than AnyGraph, by mean rank over the seven tasks (Table~\ref{tab:data-curve}, which reports every scored checkpoint of these runs). From 10k steps on, about a ninth of one pass, every checkpoint ranks first. A further run of the same recipe on a random quarter of the corpus sections (158 of 632, 31M cells) also ranks first of the 15 methods of Table~\ref{tab:results} at 10k steps, by mean rank (3.86) and by Elo (1652). None of these checkpoints was a candidate for the reported checkpoint (Appendix~\ref{app:recipe-revised}).

Table~\ref{tab:comparators} gives the pretraining corpus of each comparator as its authors describe it. The published checkpoints pretrained on the largest corpora, 88M to 112M cells as their authors report, are Nicheformer on \mbox{SpatialCorpus-110M}~\citep{nicheformer2025}, TERRA-96 and TERRA-112 on HST-Corpus~\citep{terra2026}, and SToFM and its cell encoder SToFM-CE on SToCorpus-88M~\citep{stofm2025}. All five rank below scGPT-spatial, which was pretrained on 30M profiles, by mean rank in Table~\ref{tab:results} (8.07, 8.00, 8.07, 10.43 and 7.14 against 5.43) and by Elo.

Laminar's pretraining corpus contains none of the 70 evaluation sections. These are the 59 HEST-1k sections, which include the 20 lung-fibrosis and the 4 breast sections, and the 11 meningioma slides. We checked every section of the corpus against every evaluation section by accession, by sample identifier and by per-gene transcript counts. The published pretraining lists of several comparators, in contrast, name evaluation sections (Table~\ref{tab:overlap}). scGPT-spatial's list names at least 45 of the 59 HEST-1k sections, among them at least 19 of the 20 lung-fibrosis sections, and TERRA-112's list names 36. No list contains the meningioma slides, which are unpublished. We report these counts as a property of the benchmark and draw no conclusion from them about the scores of any model.

The baseline checkpoint had processed 18.5 billion transcripts, in larger batches over fewer steps, and the reported checkpoint processed 22.4 billion, 1.2 times as many. At 10k steps the recipe of Table~\ref{tab:recipe} has processed 2.5 billion transcripts, and each of the four 10k control checkpoints ranks first (Table~\ref{tab:data-curve}). With the corpus and the 10k steps fixed, the matched controls of Figure~\ref{fig:summary} rank first of the 15 methods by mean rank, and removing or replacing any one of the ten components lowers the combined score (Appendix~\ref{app:ablations}).

\begin{table}[h]
\centering
\caption{\textbf{Control runs by amount of pretraining.} Nine checkpoints of four control runs of the recipe of Table~\ref{tab:recipe}, each run trained from scratch on the public corpus. Rows with the same seed and GPU type descend from one run. Passes are the transcripts seen in training divided by the 22.2 billion transcripts of the corpus. Each checkpoint is ranked in place of Laminar among the 13 comparators of Table~\ref{tab:results} other than AnyGraph, and its place among these 14 methods by mean rank over the seven tasks is given.}\label{tab:data-curve}
\supptablefont
\begin{tabular}{@{}l l r r c@{}}
\toprule
Seed & GPU & Steps & Passes & Place \\
\midrule
1 & L40S & 6k & .07 & 1st \\
2 & L40S & 6k & .07 & 2nd \\
1 & H200 & 10k & .11 & 1st \\
2 & H200 & 10k & .11 & 1st \\
1 & L40S & 10k & .11 & 1st \\
2 & L40S & 10k & .11 & 1st \\
1 & L40S & 18k & .20 & 1st \\
1 & H200 & 30k & .34 & 1st \\
1 & H200 & 60k & .67 & 1st \\
\bottomrule
\end{tabular}
\end{table}

\begin{table}[H]
\centering
\caption{\textbf{Evaluation sections named in each model's published pretraining list.} Counts of the benchmark's evaluation sections that each model's authors list among its pretraining data, retrieved in November 2026. For scGPT-spatial, TERRA and Novae a section is counted when the list names it by 10x dataset name or GEO sample. $^{a}$The training subset follows the authors' held-out split, and the count depends on whether one pancreas section is held out. $^{b}$The list covers all released Novae models. $^{c}$Identified by exact cell count in the released corpus files, a lower bound. UCE-4L is pretrained on dissociated cells only.}\label{tab:overlap}
\supptablefont
\begin{tabular}{@{}l c c c@{}}
\toprule
Model & HEST-1k sections (of 59) & of which lung fibrosis (of 20) & Meningioma slides (of 11) \\
\midrule
Laminar & 0 & 0 & 0 \\
scGPT-spatial & $\geq$45 & $\geq$19 & 0 \\
TERRA-112 & 36 & 0 & 0 \\
TERRA-96$^{a}$ & 32 or 33 & 0 & 0 \\
Novae$^{b}$ & 32 & 0 & 0 \\
Nicheformer$^{c}$ & $\geq$11 & 0 & 0 \\
SToFM, SToFM-CE$^{c}$ & $\geq$5 & 0 & 0 \\
\bottomrule
\end{tabular}
\end{table}

\section[Shuffling gene positions at test time]{Shuffling gene positions at test time}
\label{app:shuffle}

We permuted gene identities among the transcripts inside each $r\times r\um$ square of every encoding window. This keeps the number of transcripts of each gene in every square and destroys the arrangement of genes inside it. We re-encoded the benchmark sections with the frozen reported model and scored pathology region as in the benchmark over 20 folds. Each value of $r$ is paired over folds against an encoding with $r=.01\um$, which resamples the transcript graph in the same way and leaves the labels essentially unchanged. The test was pre-registered.

At $r=16\um$, about one cell, the score changes by $-.0006$ and is lower in 11 of 20 folds (adjusted $p=.84$, Wilcoxon signed-rank). At $64\um$ it changes by $-.024$ and is lower in 16 of 20 folds (adjusted $p=.012$). At $256\um$ it changes by $-.111$ and is lower in 19 of 20 folds (adjusted $p<.001$). Resampling the transcript graph alone changes the score by $-.0007$ ($p=.47$). The pathology-region score of the frozen field therefore depends on where genes sit relative to each other above the scale of one cell, with the gene counts of every square held fixed.
\section[Combined test over the seven tasks]{Combined test over the seven tasks}
\label{app:global-test}

To compare two methods over all seven tasks at once, we standardize the Wilcoxon signed-rank statistic of their paired fold differences within each task and add these statistics with equal weight per task, $S=T^{-1/2}\sum_{t=1}^{T}z_t$ for $T$ tasks. The reference distribution of $S$ comes from 100,000 random sign flips of the fold differences within tasks, which is what $S$ would look like if the two methods were exchangeable on every fold. With $b$ the number of flips whose $|S|$ is at least the observed one, the two-sided $p$ value is $(1+b)/100{,}001$, adjusted over the 13 comparators. Laminar is significantly above 12 of the 13 comparators (adjusted $p<.01$), all but scGPT-spatial, and no comparator is significantly above it (Table~\ref{tab:global-test}). A two-sided sign test on the number of paired folds in which Laminar has the higher score gives the same 12 comparators (adjusted $p\leq.003$), also under the linear probe and the early-stopped MLP probe. scGPT-spatial is pretrained on cells, and its published pretraining list names at least 45 of the 59 HEST-1k evaluation sections, while Laminar's corpus contains none (Table~\ref{tab:overlap}). Over the five tasks at the multicellular and tissue-core scales, the same test gives $S=+3.49$ for Laminar against scGPT-spatial (adjusted $p<.001$).

\begin{table}[H]
\centering
\caption{\textbf{Combined paired test over the seven tasks.} $S$ is the sum over tasks of the standardized signed-rank statistic of Laminar minus the comparator, divided by the square root of the number of tasks, so that each task has equal weight whatever its number of folds. The $p$ value is two-sided, from 100,000 sign flips within tasks, and adjusted over the 13 comparators. $^{a}$BANKSY has no gene-imputation score, and its test combines the other six tasks. AnyGraph is ranked in Table~\ref{tab:results} and is not part of this test.}\label{tab:global-test}
\supptablefont
\begin{tabular}{@{}l rr@{}}
\toprule
Comparator & $S$ & Adjusted $p$ \\
\midrule
CellCharter & $+$8.35 & $<$.001 \\
SToFM & $+$6.53 & $<$.001 \\
Novae & $+$5.98 & $<$.001 \\
UCE-4L & $+$4.63 & $<$.001 \\
TERRA-112 & $+$4.47 & $<$.001 \\
SToFM-CE & $+$4.43 & $<$.001 \\
TERRA-96 & $+$4.28 & $<$.001 \\
Counts PCA-64 & $+$4.00 & $<$.001 \\
BANKSY$^{a}$ & $+$3.99 & $<$.001 \\
Nicheformer & $+$3.84 & $<$.001 \\
scVI & $+$3.70 & $<$.001 \\
Raw counts & $+$2.67 & .008 \\
scGPT-spatial & $+$0.72 & .48 \\
\bottomrule
\end{tabular}
\end{table}

\end{document}